\documentclass[10pt,twocolumn,letterpaper]{article}

\usepackage[pagenumbers]{cvpr}      % To produce the REVIEW version
\usepackage{cuted} %< for strip environment
\makeatletter
\ExplSyntaxOn
\tl_set:No \l_tmpa_tl { \the\output }
\tl_replace_once:Nnn \l_tmpa_tl { \if@twocolumn \if@firstcolumn \else \@emptycol \fi \fi } { }
\output \exp_after:wN { \l_tmpa_tl }
\ExplSyntaxOff
\makeatother

\usepackage{currfile} %< for \currfilebase macro

\usepackage{caption} %< for "\captionof" commands (teaser)
\renewcommand{\paragraph}[1]{\par\addvspace{6pt}\noindent\textbf{#1}\quad}

\usepackage{graphicx} % Required for inserting images
\usepackage{float} % Required for [H] figure placement
\usepackage[british]{babel}
\usepackage{amsmath,amssymb,textcomp,latexsym,csquotes,xcolor,mathtools}
\usepackage{appendix}
\usepackage{booktabs}
\usepackage{algorithm}
\usepackage{algpseudocode}

\newenvironment{proof}{\noindent\textbf{Proof\ }}{\hspace*{\fill}$\Box$\medskip}
\newtheorem{theorem}{Theorem}[section]

\newtheorem{corollary}[theorem]{Corollary}
\newtheorem{proposition}[theorem]{Proposition}

\numberwithin{equation}{section}

\newcommand{\vv}[0]{\mathbf{v}}
\newcommand{\xx}[0]{\mathbf{x}}
\newcommand{\yy}[0]{\mathbf{y}}
\newcommand{\zz}[0]{\mathbf{z}}

\newcommand{\A}[0]{\mathbf{A}}
\newcommand{\eps}[0]{\boldsymbol{\varepsilon}}
\newcommand{\mmu}[0]{\boldsymbol{\mu}}
\newcommand{\cov}[0]{\mathrm{Cov}}

\makeatletter
\ExplSyntaxOn
\tl_new:N \l__appbib_bbl_tl
\tl_new:N \l__appbib_head_tl
\seq_new:N \l__appbib_items_seq
\cs_new_protected:Npn \__appbib_record:n #1
  {
    \clist_map_inline:nn {#1}
      {
        \cs_gset:cpn { appbib@used@##1 } { }
        \cs_if_exist:cT { b@##1 } { \cs_gset_eq:cc { b@##1@app } { b@##1 } }
        \cs_if_exist_use:NT \Hy@backout { {##1} }
      }
  }
\NewDocumentCommand \startappendixcitations { }
  {
    \cs_gset_eq:NN \__appbib_citex:w \@citex
    \cs_gset_protected:Npn \@citex [##1] [##2] ##3
      { \__appbib_record:n {##3} \__appbib_citex:w [##1] [##2] {##3} }
    \tl_gset:Nn \@extra@b@citeb { @app }
  }
\cs_new_protected:Npn \__appbib_item:nw #1 [#2] #3 #4 \q_stop
  {
    \cs_if_exist:cTF { appbib@used@#3 }
      { \bibitem [#2] {#3} #4 }
      { \int_compare:nNnT {#1} = { \seq_count:N \l__appbib_items_seq } { \end{thebibliography} } }
  }
\NewDocumentCommand \appendixbibliography { o }
  {
    \file_get:nnNTF { \c_sys_jobname_str .bbl } { } \l__appbib_bbl_tl
      {
        \group_begin:
          \@fileswfalse
          \tl_set:Nn \@extra@b@citeb { @app }
          \IfValueT {#1} { \renewcommand \refname {#1} }
          \seq_set_split:NnV \l__appbib_items_seq { \bibitem } \l__appbib_bbl_tl
          \seq_pop_left:NN \l__appbib_items_seq \l__appbib_head_tl
          \small
          \tl_use:N \l__appbib_head_tl
          \seq_map_indexed_inline:Nn \l__appbib_items_seq
            { \__appbib_item:nw {##1} ##2 \q_stop }
        \group_end:
      }
      { \PackageWarningNoLine { appendixbibliography } { No~ \c_sys_jobname_str .bbl~ yet;~ rerun~ BibTeX } }
  }
\ExplSyntaxOff
\makeatother

\definecolor{cvprblue}{rgb}{0.21,0.49,0.74}
\usepackage[pagebackref,breaklinks,colorlinks,allcolors=cvprblue]{hyperref}

\RequirePackage[capitalize]{cleveref}
\crefname{assumption}{Assumption}{Assumptions}
\crefname{corollary}{Corollary}{Corollaries}
\crefname{lemma}{Lemma}{Lemmas}
\crefname{proposition}{Proposition}{Propositions}
\crefformat{ineq}{(#2#1#3)}
\def\confName{CVPR}
\def\confYear{2027} 

\title{Plug-in Posteriors: From Point Estimates to Structured and Interpretable Uncertainty}

\author{Teo Deveney\\
University of Bath\\
\and
Ivor Simpson\\
University of Sussex%\\
\and
Neill Campbell\\
University College London%\\
}

\begin{document}
\maketitle
\begin{strip}
\vspace{-1.5cm}
\centering
\includegraphics[width=\linewidth]{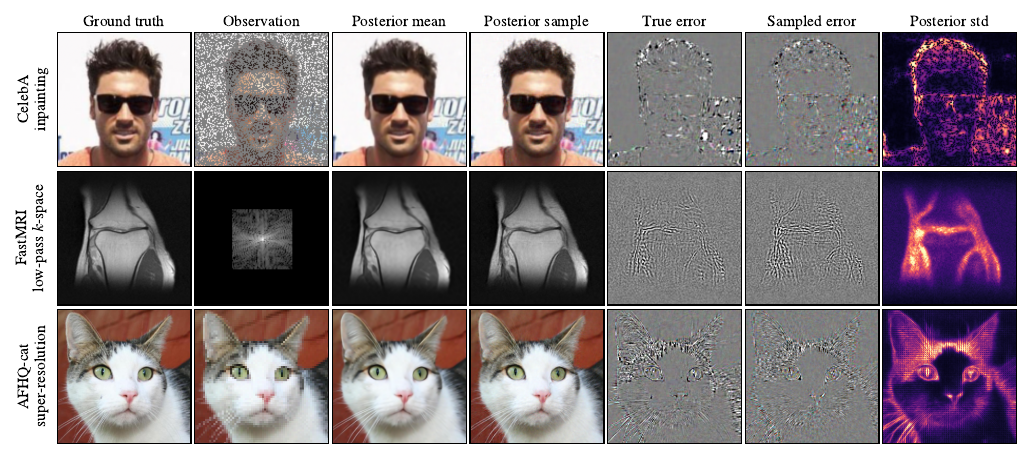}
\captionsetup{hypcap=false}
\captionof{figure}{The plug-in posterior added to point estimates produced by existing reconstruction methods. Without access to ground truth, the posterior increases pointwise accuracy, and its sampled errors (posterior samples minus means) accurately reproduce spatial correlation structure of the true error. The method applies unchanged regardless of the observation process or how the point estimate is produced.}
\captionsetup{hypcap=true}
\label{fig:results-headline}
\end{strip}

\begin{abstract}
Reconstructions from imaging inverse-problem solvers typically come with little or no usable notion of uncertainty. In this work we propose plug-in posteriors, a lightweight postprocessing method that can be added to any baseline reconstruction method to provide accurately structured and interpretable uncertainty quantification. Our method defines a local prior distribution, that is specified around an existing reconstruction and endows it with a learned, data-geometry-aware Gaussian trained to directly capture the local, second-order geometry of the data distribution. Conditioning this on the observations gives the plug-in posterior in closed form, an analytic and interpretable approximation with sufficient expressivity to visually describe the structure of the reconstruction error without requiring ground truth. The posterior mean improves on the baseline reconstruction in terms of accuracy in most cases, often by significant margins. The posterior covariance balances the local data distribution against the likelihood in a probabilistically consistent manner, giving posteriors that are calibrated in terms of pixelwise uncertainty and, more distinctively, spatial correlation lengthscales. This allows us to precisely understand how large (in pixels) a coherent yet uncertain correlated structure can be, as well as the amplitude and location of these structures, potentially giving greater insight into hallucinations. Across a range of image restoration and MRI reconstruction tasks, several datasets and a wide range of baseline estimation methods, one configuration used out of the box consistently improves pixelwise accuracy over the unaugmented baselines, while providing analytically tractable and spatially resolved uncertainty that existing methods cannot produce. Computationally our approach is fast and scalable, providing full posteriors from a point estimate in a fraction of a second.
\end{abstract}

\section{Introduction}

\subsection{Inverse problems with learned priors}
We aim to recover an image $\xx$ from measurements
\begin{align} \label{eq:lik_model}
    \yy = \A \xx + \eps.
\end{align}
Here $\A$ is a known operator and $\eps \sim \mathcal{N}(0,\sigma_y^2I)$, giving the Gaussian likelihood $p(\yy\ |\ \xx)=\mathcal{N}(\yy\ |\ \A\xx,\sigma_y^2I)$. Given a prior $p(\xx)$, we seek the posterior $p(\xx\ |\ \yy)\propto p(\yy\ |\ \xx)p(\xx)$.

This posterior represents the region of image space where both the prior and the likelihood are probable, which imposes a strict structure since (up to the noise) the likelihood fixes $\xx$ within the range of $\A$, leaving only the null space to be strongly informed by the prior. Respecting this structure while producing high-fidelity samples remains a challenge. Generative models give realistic samples but can break consistency with the data in subtle ways (e.g. see the error before and after analytic conditioning in \Cref{fig:workflow-schematic}), and non-generative approaches can be data consistent but typically sacrifice realistic structure. Our method is designed to do both, providing uncertainty structure that visibly and measureably captures the true reconstruction error.

\subsection{What existing reconstructions target}
\label{sec:background}
Existing reconstruction methods can be organised by which property of the posterior $p(\xx\mid\yy)$ they provide: deterministic methods target a point estimate, and probabilistic methods target samples or a distribution. 

\paragraph{Deterministic average estimators}
Deterministic approaches produce a single estimate rather than a distribution. Supervised methods maximise the likelihood on pairs drawn from the data distribution and the forward model \eqref{eq:lik_model}, this estimates the posterior mean $\mathbb{E}[\xx\mid\yy]$ directly. On the other hand, optimisation methods require no per-problem training, and instead minimise the negative log-likelihood plus a regulariser $R(\xx)$. This implicitly defines a prior $p_R(\xx)\propto\exp(-R(\xx))$, and so these methods target the induced posterior mode $\hat\xx_{\text{MAP}}=\operatorname*{arg\,max}_\xx \log p(\yy\mid\xx)+\log p_R(\xx)$. Regularisers range from smoothness and sparsity~\cite{rudin1992nonlinear,donoho2006compressed} to adversarial and generative~\cite{arridge2019solving} which target the true posterior mode. 

\paragraph{Posterior samplers/approximations}
Ensemble/sample-based methods instead aim to characterise $p(\xx\mid\yy)$ as a whole. Deep ensembles~\cite{lakshminarayanan2017simple} train several end-to-end models with different seeds, whose predictions can capture several posterior modes. 
Conditional generative models are also trained on paired data, and sample $p(\xx\mid\yy)$ directly~\cite{adler2018deep,saharia2023image,saharia2022palette}. Conversely, Zero-shot methods only learn an unconditional prior, and pair this with an approximate posterior-sampling procedure at inference~\cite{chung2023diffusion,song2023pseudoinverse,mardani2024variational,pokle2024training,benhamu2024dflow,martin2025pnpflow}. These usually lack convergence guarantees, and sometimes converge to the wrong distribution~\cite{cardoso2024monte,xu2025rethinking}, but they can achieve high pixelwise accuracy and are often used.

Other methods, such as Bayesian neural networks~\cite{blundell2015weight,kendall2017uncertainties}, Gaussian last layers~\cite{harrison2024variational} and heteroscedastic deep ensembles~\cite{lakshminarayanan2017simple}, estimate the uncertainty without samples. They have largely been limited to end-to-end training, and assume independent or low-rank uncertainty, which cannot capture the fine-scale correlations of the posterior.

\subsection{Contribution}
These paradigms are capable of producing convincing reconstructions, but lack a precise, tractable account of the structure that remains uncertain. Pixelwise variance estimation implicitly assumes independence, however a single correlated hallucinated feature can have the same variance as a region of uncorrelated errors, whilst being statistically less informative. We propose a plug-in augmentation, constructed to endow \emph{any} reconstruction method with calibrated and accurately structured uncertainty. Our contributions are:

\begin{itemize}
    \item \textbf{Plug-in posteriors.} A novel method producing closed-form spatially correlated posteriors based on the output of any reconstruction method, with improved accuracy and accurately structured and calibrated uncertainty. Our method provides this posterior in closed form in exchange for just one network forward pass and an optimised linear solve, taking $\approx 0.23$ seconds at $256\times 256 \times 3$.
    \item \textbf{Learning the local data structure.} We propose a conditional flow-likelihood (CFL) objective that learns a localised covariance directly, guaranteeing valid covariance matrices and fast Jacobian-free inference.
    \item \textbf{Theoretical connection to data geometry.} We prove that the CFL target is the nearest uniformly positive-semidefinite approximation to the Hessian of the noised log-density, thus is the canonical Gaussian approximation capturing the local geometry of the data distribution.
    \item \textbf{Improved-calibrated, structured uncertainty.} Across 88 experiments, spanning 3 datasets, 8 baseline reconstruction methods, and 7 inverse problems, our method improves the probabilistic forecast of both point and sample-based baselines in several calibration metrics. The posterior spatial structure accurately reflects the actual prediction error, both visually and in measured spatial autocorrelation, without requiring ground truth.
    \item \textbf{More accurate reconstructions.} The plug-in posterior matches or improves PSNR in 72 and LPIPS in 86 of the 88 settings and never degrades performance significantly.
    \item \textbf{A few samples is enough.} A single sample from a zero shot posterior sampler combined with the plug-in posterior is better calibrated than 100 raw posterior samples in 19 of 22 cases. Using 5 samples from the baseline, the plug-in posterior is better calibrated than 100 baseline samples in all 22 cases, and typically improves accuracy even over 100 baseline samples.
\end{itemize}

\begin{figure*}[t]
\centering
\includegraphics[width=0.96\linewidth]{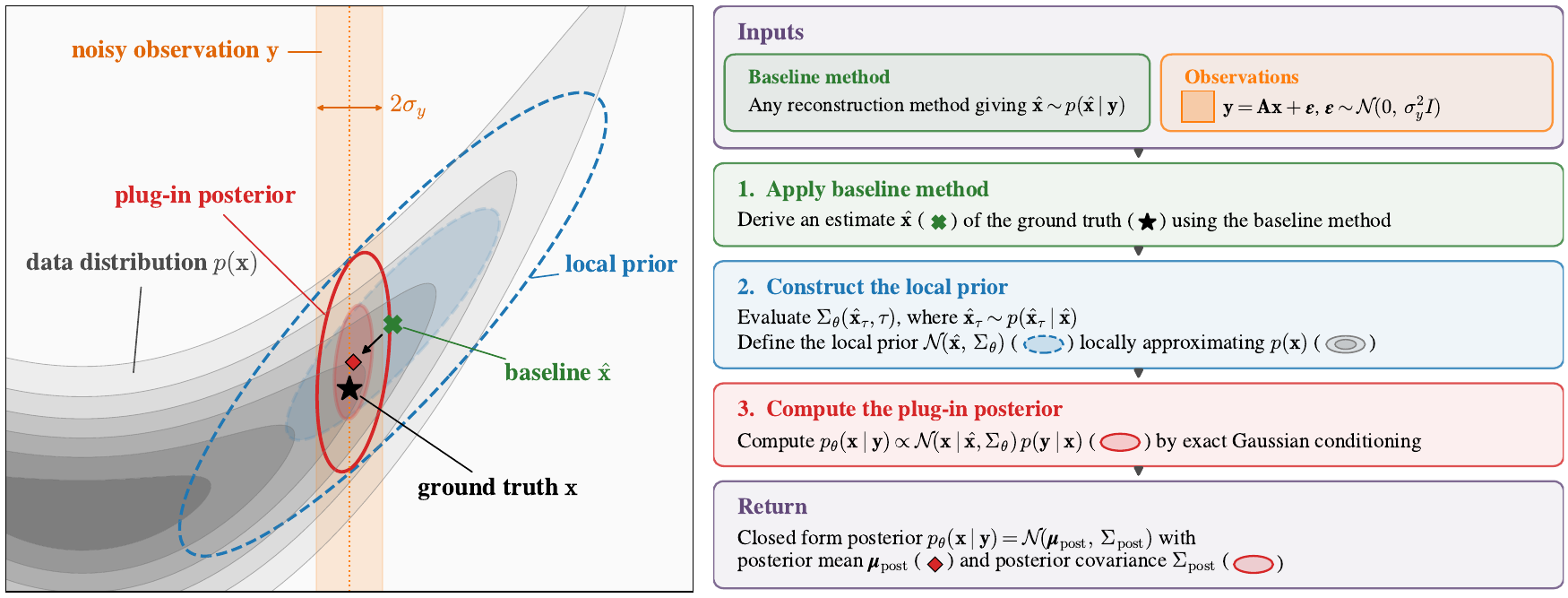}
\caption{Toy two-dimensional illustration of the methodology in \eqref{eq:post_marginal}--\eqref{eq:post_discrete}. Given a point estimate $\hat{\xx}$ we contruct a local prior and analytically condition this on the observations, to produce a posterior mean and covariance. The posterior mean is typically closer to the ground truth than $\hat\xx$, and the covariance stretches across the remaining uncertainty, consistent with both the prior and the observation.}
\label{fig:toy-schematic}
\end{figure*}

\section{Methodology} \label{sec:methodology}
We are motivated by the fact that a good posterior approximation only requires the prior to be accurate in regions where the likelihood is high. Existing reconstruction methods find these regions by design, and are generally capable of providing reasonable point estimates or samples, but lack a precise representation of the structure and scale of the remaining uncertainty. As illustrated in \Cref{fig:toy-schematic}, our method overcomes this by placing an expressive yet analytically tractable Gaussian \emph{local prior} around an existing reconstruction. This is then conditioned on the observations, providing a precise closed-form posterior approximation spanning the remaining uncertainty. Our proposed model is capable of capturing the fine-scale correlation structure of the data distribution over the required high-likelihood region, and admits closed-form posteriors which simultaneously improve point accuracy and provide a rich and interpretable understanding of the uncertainty.  
\subsection{Method outline}
\begin{figure}[t]
\centering
\includegraphics[width=\linewidth]{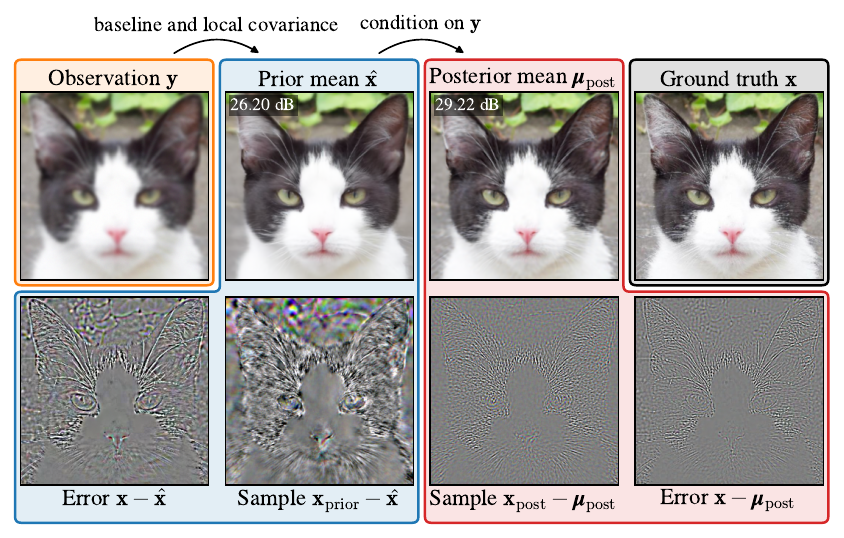}
\caption{A step-by-step example on an AFHQ-cat test deblurring example. A single DPS sample defines the local prior mean $\hat\xx$ (Column 2 upper), and the covariance model gives a prior capturing the local data geometry (sample shown below). Conditioning on $\yy$ (Column 3) gives a posterior mean $\mmu_{\text{post}}$ with improved accuracy, and covariance capturing the posterior geometry.}
\label{fig:workflow-schematic}
\end{figure}

To derive our approach we begin by highlighting that for any latent variable $\hat\xx$, the true posterior can be written
\begin{align} \label{eq:post_marginal}
    p(\xx\mid\yy) &= \int p(\xx\mid\hat\xx,\yy)\,p(\hat\xx\mid\yy)\,d\hat\xx, \\
    p(\xx\mid\hat\xx,\yy) &\propto p(\yy\mid\xx)\,p(\xx\mid\hat\xx). \nonumber
\end{align}
We proceed by letting $p(\hat\xx\mid\yy)$ denote the estimate returned by any existing baseline reconstruction method, which can be a point mass for deterministic methods, and so $p(\xx\mid\hat\xx)$ is the (generally intractable and problem specific) distribution over plausible ground truths $\xx$ that could result in the reconstruction $\hat\xx$. Our method approximates $p(\xx\mid\hat\xx)$ by a learned Gaussian $p_\theta(\xx\mid\hat\xx, \hat{\xx}_\tau)$ and defines the \emph{plug-in posterior} as:
\begin{align} \label{eq:post_discrete}
    p_\theta(\xx\mid\yy) &= \frac{1}{N}\sum_{n=1}^N p_\theta(\xx\mid\hat\xx_n,\yy), \\
    p_\theta(\xx\mid\hat\xx_n,\yy) &\propto p(\yy\mid\xx)\,p_\theta(\xx\mid\hat\xx_n,\hat\xx_{\tau,n}). \nonumber
\end{align}
This is a Monte Carlo estimate of \eqref{eq:post_marginal} with the true $p(\xx\mid\hat\xx)$ replaced by a Gaussian model $p_\theta(\xx\mid\hat\xx, \hat\xx_\tau)$ (where the auxiliary variable $\hat\xx_\tau$ is defined in \S\ref{sec:hierarchical-prior}). In practice $p(\xx\mid\hat\xx)$ acts as a prior that multiplies the likelihood in \eqref{eq:post_marginal}, and so we refer to $p_\theta(\xx\mid\hat\xx, \hat\xx_\tau)$ as the \emph{local prior model}, whose Gaussian form enables $p_\theta(\xx\mid\hat\xx_n,\yy)$ to be written in closed form as $\mathcal{N}(\mmu_{\text{post}},\Sigma_{\text{post}})$. Full specifications of $\mmu_{\text{post}}$ and $\Sigma_{\text{post}}$, and an outline of an efficient conjugate gradient-based implementation is in \Cref{app:conditioning_computation}. \Cref{fig:workflow-schematic} illustrates the method on an image. 

\paragraph{The local prior model.}
The utility of this method hinges heavily on what the local prior $p_\theta(\xx\mid\hat\xx, \hat{\xx}_\tau)$ captures. To be generally applicable as a plug-in it must be sufficiently broad to cover $p(\xx\mid\hat\xx)$ for any baseline method. However, not be so unspecialised that it suffers worse posterior accuracy and uncertainty (see e.g. \Cref{sec:results-correlations}). 

Our solution is to learn a correlated Gaussian approximation to the data distribution within a local neighbourhood centred around the baseline estimate, thus covering any baseline estimate that is a plausible and sufficiently close image to the ground truth, whilst adapting to the local data geometry and image structure. To achieve this, we define a localised version of the data distribution learnable directly through denoising (\S\ref{sec:hierarchical-prior}), which serves as the target to learn the local correlation structure using a sparse Gaussian local prior model (\S\ref{sec:covariance-learning}). 

\subsection{Isolating local structure through denoising} \label{sec:hierarchical-prior}
To localise the data distribution $p(\xx)$ to a neighbourhood around a centre $\mathbf{c}$, we can weight $p(\xx)$ by distance, giving
\begin{align} \label{eq:local_target}
    p(\xx\mid\mathbf{c}) \propto \exp\bigl(-\|\xx-\mathbf{c}\|^2/2\ell^2\bigr)\,p(\xx),
\end{align}
with radius $\ell$ setting the neighbourhood size. Notably, this coincides exactly with a denoising distribution. To see this, let's consider the noised state $\xx_\tau$ of the noising process
\begin{align} \label{eq:forward}
    \xx_t = \alpha_t \xx_0 + \sigma_t \xx_1, \qquad \xx_1\sim\mathcal{N}(0,I),
\end{align}
with $\xx_0=\xx$ the clean image. By Bayes' rule, $p(\xx\mid\xx_\tau)\propto\mathcal{N}(\xx_\tau;\alpha_\tau\xx,\sigma_\tau^2I)\,p(\xx)$, which is \eqref{eq:local_target} with $\mathbf{c}=\xx_\tau/\alpha_\tau$ and $\ell=\sigma_\tau/\alpha_\tau$. Here $t$ denotes a general noise level and $\tau$ the fixed level used for the local prior.  
Given samples from $p(\xx)$ we can therefore train a Gaussian model $\mathcal{N}\bigl(\xx;\mmu_\lambda(\xx_\tau,\tau),\Sigma_\theta(\xx_\tau,\tau)\bigr)$ to model the local neighbourhood $p(\xx\mid\xx_\tau)$ directly, with $\tau$ controlling its locality. 

Subsequently, we define the local prior as the Gaussian centred at the baseline estimate $\hat\xx$ with covariance estimated by denoising a noised copy $\hat\xx_\tau\sim p(\hat\xx_\tau\mid\hat\xx)$, giving
\begin{align} \label{eq:local_prior}
    p_\theta(\xx\mid\hat\xx,\hat\xx_\tau) := \mathcal{N}\bigl(\xx;\hat\xx,\Sigma_\theta(\hat\xx_\tau,\tau)\bigr).
\end{align}
The plug-in posterior \eqref{eq:post_discrete} is therefore a Monte Carlo estimate of \eqref{eq:post_marginal} where $p(\xx\mid\hat\xx)$ is approximated by $p_\theta(\xx\mid\hat\xx)$ obtained by marginalising the noisy state $p_\theta(\xx\mid\hat\xx) = \int p_\theta(\xx\mid\hat\xx,\hat\xx_\tau)\,p(\hat\xx_\tau\mid\hat\xx)\,d\hat\xx_\tau$.

\subsection{Constructing and training the local Gaussian}
\label{sec:covariance-learning}
The parameterisation of $\Sigma_\theta(\hat\xx_\tau,\tau)$ is a key aspect, as it must capture the structure of the data distribution whilst enabling exact posterior inference at full resolution. We parameterise it through a sparse Cholesky factor of its precision, $\Sigma_\theta^{-1}=L_\theta L_\theta^\top$~\cite{dorta2018structured}, predicted by a network with parameters $\theta$. This makes the local prior a Gaussian Markov random field over the pixels with correlations predicted by the network, thus producing a dense covariance that is uniquely skilled at capturing fine-scale correlations, while keeping its density, sampling and conditioning tractable (\Cref{app:supn}).

We learn the covariance $\cov(\xx_0\mid\xx_t)$ by maximum likelihood, working within the flow-matching formulation with independent coupling. In standard flow matching~\cite{lipman2023flow,liu2023flow,albergo2023building}, samples $\xx_0\sim p(\xx)$, $\xx_1\sim\mathcal{N}(0,I)$ and $t\sim \mathcal{U}[0,1]$ are drawn and a network is trained to regress the velocity
\begin{align} \label{eq:velocity}
\vv_t(\xx_0,\xx_1) = \alpha_t'\xx_0 + \sigma_t'\xx_1
\end{align}
by minimising the conditional flow-matching objective
\begin{align}
    \mathcal{L}_{\text{CFM}}(\lambda) := \mathbb{E}_{t,\, \xx_0,\, \xx_1} \left[ \| \vv_\lambda(\xx_t, t) - \vv_t(\xx_0,\xx_1) \|^2 \right].
\end{align}
This yields an averaged velocity estimate $\vv_\lambda(\xx_t,t)\approx\mathbb{E}[\vv_t\mid\xx_t]$. Since $\xx_t$, \eqref{eq:forward} and \eqref{eq:velocity} make $\xx_0$ an affine function of $\vv_t$, a well known calculation (\Cref{app:velocity-moments}) shows that the velocity $\vv_\lambda$ implicitly defines the denoising mean $\mmu_\lambda = \mathbb{E}[\xx_0\mid\xx_t]$. A further step (\Cref{app:velocity-moments}) reveals that the denoising error is the velocity error up to a known scale. That is $\cov(\xx_0\mid\xx_t)=\gamma_t\cov(\vv_t\mid\xx_t)$, with $\gamma_t=\sigma_t^2/(\alpha_t\sigma_t'-\sigma_t\alpha_t')^2$. 
This lets us define a \emph{conditional flow likelihood} objective directly in velocity space,
\begin{equation}
\begin{split}
    \mathcal{L}_{\text{CFL}}(\theta) := {}&\mathbb{E}_{t \sim \mathcal{U}(0,1),\, \xx_0 \sim p(\xx),\, \xx_1 \sim \mathcal{N}(0, I)} \\
    &\Bigl[ -\log\mathcal{N}\bigl(\vv_t\mid\vv_\lambda(\xx_t,t),\,S_\theta(\xx_t,t)\bigr) \Bigr],
\end{split}
\end{equation}
from which $S_\theta(\xx_t,t)\approx\cov(\vv_t\mid\xx_t)$, giving $\Sigma_\theta=\gamma_t S_\theta$ in closed form. The resulting distribution explicitly models variability unaccounted for by first-order methods alone. The training procedure is summarised in Algorithm \ref{alg:training}.

\begin{algorithm}[t]
\caption{Training the covariance network}

\label{alg:training}
\begin{algorithmic}[1]
\Require samples from the data distribution $p(\xx)$, noise schedule $(\alpha_t,\sigma_t)$, network $S_\theta$, network $\vv_\lambda$
\State \textbf{if} $\vv_\lambda$ not pretrained \textbf{then} train $\vv_\lambda$ by standard conditional flow matching
\Repeat
    \State sample $t\sim\mathcal{U}(0,1)$, $\xx_0\sim p(\xx)$, $\xx_1\sim\mathcal{N}(0,I)$
    \State $\xx_t \gets \alpha_t\xx_0+\sigma_t\xx_1$, \quad $\vv_t \gets \alpha_t'\xx_0+\sigma_t'\xx_1$
    \State $\mathcal{L}_{\text{CFL}}(\theta) \gets -\log\mathcal{N}\bigl(\vv_t\mid\vv_\lambda(\xx_t,t),\,S_\theta(\xx_t,t)\bigr)$
    \State update $\theta$ by descending $\nabla_\theta\mathcal{L}_{\text{CFL}}(\theta)$
\Until{converged}
\State \Return trained $S_\theta$, giving $\Sigma_\theta = \gamma_t\,S_\theta(\xx_t,t)$
\end{algorithmic}
\end{algorithm}

\subsection{Relation to local geometry} \label{sec:geometry}

In Algorithm \ref{alg:training}, we approximate the covariance of the denoising distribution \eqref{eq:local_target} directly. This can be interpreted as capturing the geometry of the data distribution in the neighbourhood of $\xx_\tau$ set by $\tau$ as explained in \S\ref{sec:hierarchical-prior}. More explicitly, Tweedie's second order formula~\cite{robbins1956empirical,efron2011tweedie} states that for any data distribution $p_0$ and $\tau>0$,
\begin{align} \label{eq:eigdec_cov}
    \cov(\xx\mid\xx_\tau) = \frac{\sigma_\tau^4}{\alpha_\tau^2}\left(\nabla^2\log p_\tau(\xx_\tau) + \frac{1}{\sigma_\tau^2}I\right),
\end{align}
where $p_\tau$ denotes the marginal of $\xx_\tau$ under \eqref{eq:forward}. The structure of the weighted region of \eqref{eq:local_target} is averaged into a point by the convolution that defines $p_\tau$, so a single evaluation of $\nabla^2\log p_\tau$ at $\xx_\tau$ carries equivalent information to the local covariance. 
The geometric structure $\Sigma_\theta$ targets is therefore exactly this shifted Hessian, obtained directly from denoising. We prove in \Cref{app:hessian_bound} that this $1/\sigma_\tau^2$ shift results in the nearest positive-semidefinite matrix to $\nabla^2\log p_\tau(\xx_\tau)$ achievable uniformly over every $p_0$, and is therefore the canonical choice for a local Gaussian approximation of the data distribution. There we also show that the target covariance and Hessian share an eigenbasis and spectrum ordering, further justifying that the covariance has concrete geometric meaning. \Cref{fig:manifold-geometry} in \Cref{app:hessian_bound} demonstrates this, with uncertain features such as hair, texture and anatomical edges captured at spatial scales that grow with $\tau$.

\section{Experiments}
\label{sec:experiments}

We add the plug-in posterior to 8 reconstruction methods on 3 datasets and 7 problems, with one configuration for all of them and nothing tuned, so the results represent performance out-of-the-box. Qualitative results are shown in \Cref{fig:results-qualitative}. With $N=1$ its mean improves on the reconstruction it is built from (\Cref{sec:results-accuracy}). Its uncertainty is well calibrated (\Cref{sec:results-uncertainty}) and, more distinctively, captures posterior spatial structure (\Cref{sec:results-correlations}). With $N>1$ it further improves both accuracy and calibration (\Cref{sec:results-mixture}).

\subsection{Experimental setup}
\label{sec:setup}

\paragraph{Data and priors.}
We use CelebA faces~\cite{liu2015deep} at $128\times128$, AFHQ-cat~\cite{choi2020stargan} at $256\times256$, and complex-valued FastMRI knee slices~\cite{zbontar2018fastmri,knoll2020fastmri} at $128\times128$. On each dataset, $\vv_\lambda$ and $S_\theta$ are trained with \Cref{alg:training} on the training split only, and $\Sigma_\theta$ is a Gaussian Markov random field with $5\times5$ local connectivity and cross-channel terms (\Cref{app:supn}).

\paragraph{Inverse problems.}
On CelebA and AFHQ-cat we consider deblurring with a $9\times9$ Gaussian kernel, random inpainting from $30\%$ of the pixels, inpainting of a centred box and $4\times$ super-resolution. On FastMRI we apply Cartesian, radial and low-pass sampling. All images are mapped to $[-1,1]$ and the noise is $\sigma_y=0.01$. We also explore denoising with $\sigma_y=0.1$, but treat it separately in \Cref{app:denoising}, since the denoising-based training of the local prior gives a posterior estimator directly. This achieves slightly better accuracy and calibration but shows differences in covariance structure that warrant a more targeted comparison.

\paragraph{Baselines.}
We apply three zero-shot flow-based methods using the same network: DPS~\cite{chung2023diffusion}, D-Flow~\cite{benhamu2024dflow} and $\beta$-Flow~\cite{deveney2026spanning}. The pretrained foundation model RAM~\cite{terris2026reconstruct} for linear inverse problems is tested, both out-of-the-box and fine-tuned once for each problem (RAM-FT). We also apply supervised methods trained for each problem on paired data, including end-to-end U-Net~\cite{ronneberger2015unet} (E2E), a deep ensemble of five~\cite{lakshminarayanan2017simple}, and a supervised conditional flow-matching sampler (CFM)~\cite{lipman2023flow}. DPS, $\beta$-Flow and CFM return posterior samples and the deep ensemble returns its five members; the others return a point estimate.

\paragraph{Protocol and metrics.}
We evaluate on 100 test images of CelebA and FastMRI and 50 of AFHQ-cat, each with one observation shared by all methods. The local prior is independent of any problem or baseline and uses $\tau=0.5$ and $N=1$ unless stated otherwise. Accuracy is measured by PSNR, SSIM~\cite{wang2004image} and LPIPS~\cite{zhang2018unreasonable}; the uncertainty by the Continuous Ranked Probability Score (CRPS)~\cite{gneiting2007strictly}, posterior coverage, and squared standardised error $\tilde z^2$. We assess the value of modelling correlations by comparing the log-likelihood and accuracy of the plug-in posteriors attained with correlated and IID priors of matched variance. Timings of the plug-in posterior step on an RTX 4090 are reported in \Cref{tab:results-timing}, taking $<0.3$s in all cases.

\subsection{Reconstruction accuracy}
\label{sec:results-accuracy}

\begin{table*}[t]
\centering
\caption{Mean test PSNR of each baseline reconstruction and, after the arrow, its plug-in posterior mean. Bold: the plug-in posterior mean's PSNR is equal or higher. Full results (PSNR, SSIM, LPIPS, the proportion that improve) and their standard errors are included in \Cref{tab:results-full,tab:results-full-mri}. The method improves performance by up to 5.11dB and never degrades it by more than 0.28dB.}
\label{tab:results-psnr}
\footnotesize
\setlength{\tabcolsep}{2.5pt}
\begin{tabular}{llcccccccc}
\toprule
Dataset & Problem & DPS & $\beta$-Flow & D-Flow & RAM & RAM-FT & E2E & Ensemble & CFM \\
\midrule
CelebA & Deblurring & \textbf{27.89$\to$30.80} & \textbf{31.24$\to$33.08} & \textbf{31.72$\to$32.98} & \textbf{32.73$\to$33.12} & 33.98$\to$33.91 & 34.51$\to$34.26 & 34.56$\to$34.28 & \textbf{31.68$\to$32.06} \\
CelebA & Inpainting (70\%) & \textbf{30.87$\to$32.83} & \textbf{32.96$\to$33.18} & \textbf{34.03$\to$34.24} & \textbf{30.49$\to$33.05} & \textbf{34.50$\to$34.70} & \textbf{35.28$\to$35.34} & \textbf{35.41$\to$35.44} & \textbf{32.39$\to$32.77} \\
CelebA & Box inpainting & \textbf{30.35$\to$30.74} & 32.32$\to$32.30 & \textbf{32.56$\to$32.87} & \textbf{19.89$\to$19.96} & \textbf{32.24$\to$32.27} & 35.08$\to$34.99 & 35.31$\to$35.20 & 32.19$\to$32.18 \\
CelebA & Super-res.\ $4\times$ & \textbf{25.33$\to$26.64} & \textbf{28.31$\to$28.31} & \textbf{27.61$\to$27.61} & \textbf{26.10$\to$26.78} & \textbf{28.86$\to$28.86} & \textbf{29.81$\to$29.81} & 29.97$\to$29.95 & \textbf{27.05$\to$27.08} \\
AFHQ-cat & Deblurring & \textbf{27.71$\to$31.10} & \textbf{30.96$\to$32.41} & \textbf{30.50$\to$32.04} & \textbf{32.30$\to$32.41} & 32.98$\to$32.86 & 32.91$\to$32.80 & 33.20$\to$33.00 & \textbf{30.21$\to$30.57} \\
AFHQ-cat & Inpainting (70\%) & \textbf{27.44$\to$32.55} & \textbf{32.38$\to$32.55} & \textbf{32.59$\to$32.94} & \textbf{30.47$\to$32.82} & \textbf{33.97$\to$34.07} & \textbf{33.70$\to$33.97} & \textbf{33.79$\to$33.98} & \textbf{30.68$\to$31.41} \\
AFHQ-cat & Box inpainting & \textbf{23.98$\to$24.96} & 27.78$\to$27.77 & \textbf{27.73$\to$27.94} & \textbf{18.53$\to$18.54} & \textbf{28.00$\to$28.01} & 29.50$\to$29.48 & 30.21$\to$30.18 & \textbf{28.73$\to$28.73} \\
AFHQ-cat & Super-res.\ $4\times$ & \textbf{23.34$\to$27.50} & \textbf{28.99$\to$28.99} & 27.66$\to$27.65 & \textbf{27.07$\to$28.00} & \textbf{29.46$\to$29.46} & \textbf{29.29$\to$29.30} & 29.88$\to$29.87 & \textbf{27.27$\to$27.29} \\
FastMRI & Cartesian (44\%) & \textbf{39.67$\to$41.70} & \textbf{40.84$\to$41.19} & \textbf{39.69$\to$41.37} & \textbf{32.73$\to$32.83} & \textbf{41.50$\to$41.67} & \textbf{39.64$\to$41.97} & \textbf{40.06$\to$42.21} & \textbf{37.58$\to$41.00} \\
FastMRI & Radial (26\%) & \textbf{38.99$\to$40.46} & \textbf{39.84$\to$40.22} & \textbf{39.10$\to$40.30} & \textbf{34.05$\to$34.40} & \textbf{40.97$\to$41.08} & \textbf{39.72$\to$41.07} & \textbf{40.12$\to$41.24} & \textbf{37.69$\to$39.87} \\
FastMRI & Low-pass (20\%) & \textbf{37.02$\to$37.18} & \textbf{37.88$\to$37.91} & \textbf{37.20$\to$37.60} & \textbf{35.89$\to$36.03} & \textbf{38.47$\to$38.50} & \textbf{38.91$\to$39.02} & \textbf{39.51$\to$39.55} & \textbf{37.15$\to$37.32} \\
\bottomrule
\end{tabular}
\end{table*}

\Cref{tab:results-psnr} compares each baseline with the plug-in posterior mean built on it, 
and \Cref{fig:results-overview} in \Cref{app:results-full} shows the results visually, every setting's PSNR gain against its change in CRPS. 
The plug-in mean matches or improves PSNR (bold) in 72 of the 88 settings and never degrades by more than $0.28$\,dB. If we exclude RAM-FT, E2E and the ensemble, which supervised to regress MSE directly, it matches or improves PSNR in 51 of the 55 settings and is within $0.02$\,dB in the remaining four. It matches or lowers LPIPS in 86 settings and raises it only with RAM on box inpainting, by $0.001$ (\Cref{tab:results-full}). For SSIM these numbers are 67 are equal or improved out of 88 with a maximum loss of 0.004.

\paragraph{Where it helps.}
The method is particularly strong on MRI, improving on every baseline, suggesting that the closed form conditioning step is enforcing structure that is missed by guidance or regression-based methods. On cartesian sampling the plug-in mean improves DPS by $2.0$\,dB, E2E by $2.3$\,dB, the ensemble by $2.1$\,dB and CFM by $3.4$\,dB. Similar improvements are seen for SSIM and it reduces LPIPS subtantially (Cartesian E2E: $0.040\to0.014$) on nearly 100\% of the test images (\Cref{tab:results-full-mri}). On the natural images it improves DPS by $0.4$--$5.1$\,dB, RAM by $2.6$\,dB on CelebA random inpainting, and CFM by $0.4$--$0.7$\,dB on deblurring and random inpainting. $\beta$-Flow and D-Flow, which fit the data during sampling, leave less to correct, gaining at most $1.8$\,dB across problems.  

\paragraph{Where it helps less.}
On the natural images, supervised deterministic methods (RAM-FT, E2E and the ensemble) change little since they are already accurate mean estimators. Here the impact of the plug-in mean is only $-0.28 - 0.27$ across all settings.
In the case of inpainting nothing is observed in the masked region, so the update can only correct data consistency (which strong baselines already achieve), or act through correlations with the observed pixels. In random inpainting these correlations are impactful, as inpainted pixels are always near observed pixels (up to 5.11\,dB improvement), whereas with box inpainting most inpainted pixels are far from observed ones so the plug-in mean changes PSNR less (-0.11-0.98\,dB). Finally, without fine tuning RAM on FastMRI introduces artefacts unrepresentative of the training data and outside the local data geometry the covariance network has learned. The plug-in posterior cannot correct this structure since it isn't covered by the prior, and gains only $0.1$--$0.4$\,dB.

\begin{figure*}[t]
    \centering
    \includegraphics[width=\linewidth]{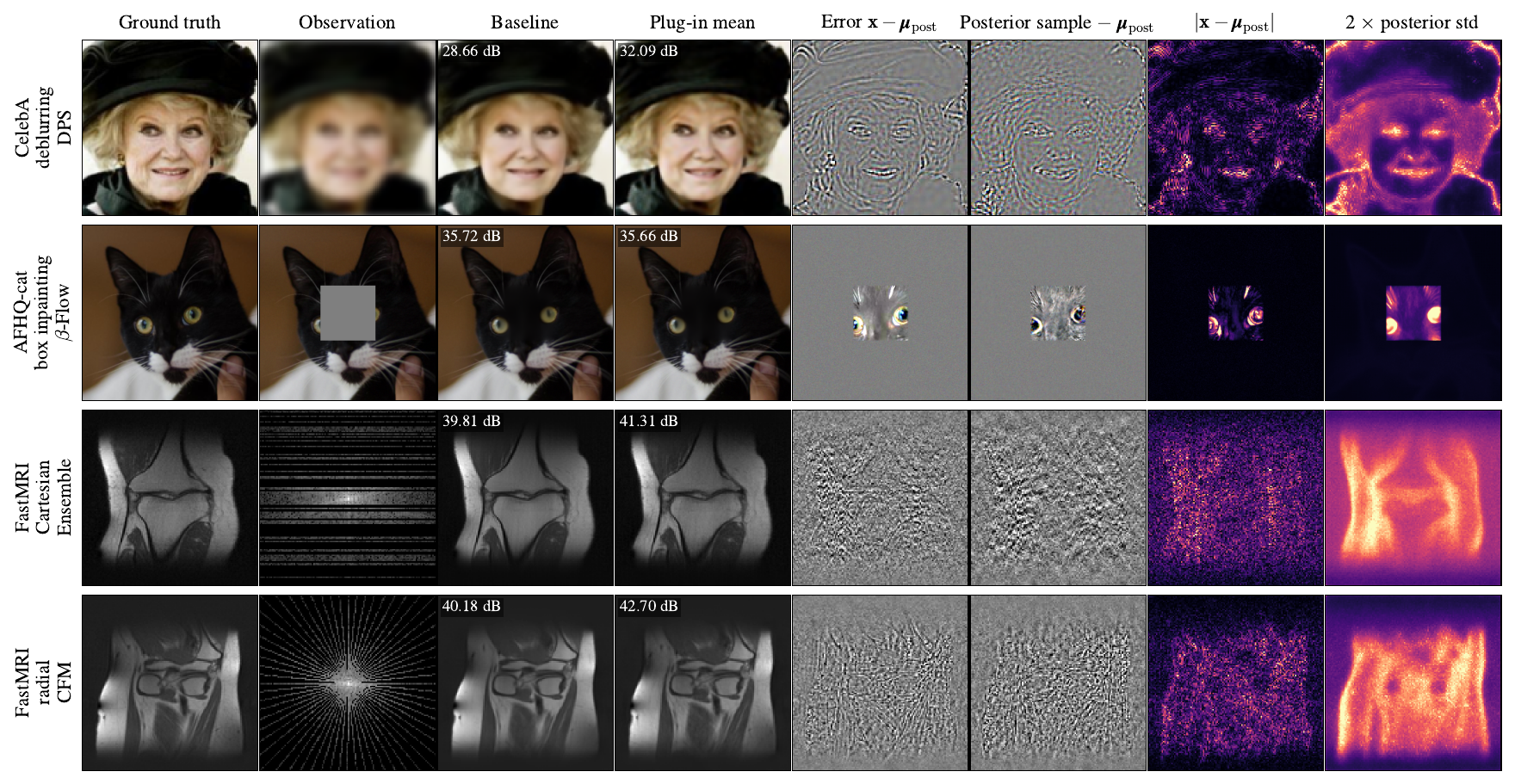}
    \caption{Test-set examples. The plug-in mean noticeably improves upon the accuracy of the baseline estimates, except for box-inpainting which remains essentially unchanged. In all cases the posterior produces samples whose deviation from the mean capture the true error structure, and the standard deviation maps accurately capture the location and scale of these errors. \Cref{fig:results-qualitative-appendix} shows more examples.}
    \label{fig:results-qualitative}
\end{figure*}

\subsection{Uncertainty quantification}
\label{sec:results-uncertainty}

\begin{figure}[t]
    \centering
    \includegraphics[width=\linewidth]{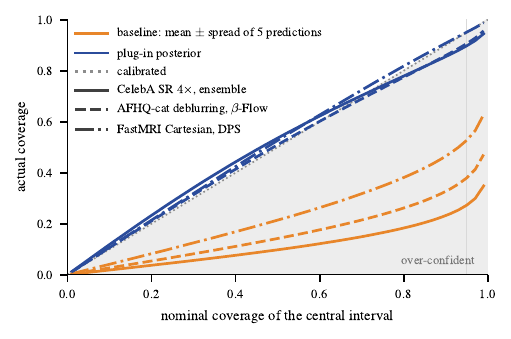}
    \caption{Actual vs modelled coverage for three baselines. The coverage of the baseline method (orange) is predicted based on a Gaussian with the empirical means and variances of five predictions from each. Ours (blue) is the plug-in Gaussian constructed based on one prediction ($N=1$) from each baseline.}
    \label{fig:results-coverage}
\end{figure}

\begin{figure*}[t]
    \centering
    \includegraphics[width=\linewidth]{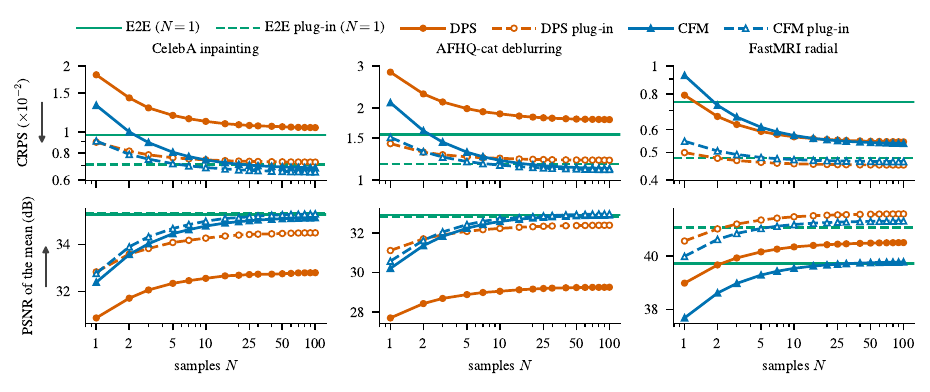}
    \caption{DPS (orange) and CFM (blue) performance using $N$ samples. E2E (green) is $N=1$. Solid: the CRPS of the baseline samples and the PSNR of their mean. Dashed: the plug-in posterior built on the same $N$ samples. Arrows indicate which direction is better.}
    \label{fig:results-sample-count}
\end{figure*}

\paragraph{Calibration and CRPS.}
For three sample-based baselines \Cref{fig:results-coverage} shows the proportion of ground truths that lie within central posterior intervals using the plug-in posterior built with $N=1$ sample. The plug-in posterior's coverage stays close to the actual coverage at all levels, while the baselines' own spread (estimated using the empirical std of 5 samples) is far too narrow. Across all settings (\Cref{tab:results-uncertainty} in \Cref{app:results-full}), the posterior is close to calibrated on FastMRI, with $\pm2\sigma$ coverage $0.942$--$0.964$ with E2E, the ensemble and RAM-FT, (a perfectly calibrated Gaussian gives $0.954$). On the natural images it is slightly over-confident at the $\pm2\sigma$ and under confident of $\pm1\sigma$ or lower, indicating slight non-Gaussianity of the of the true residuals. This is an inherent limitation of the single Gaussian posterior using $N=1$ but can be closed using more samples. Within an image, the posterior standard deviation capably predicts the expected error (\Cref{fig:results-reliability}), 
and the plug-in posterior also has a lower CRPS than its baseline in all 88 settings, including those where its mean is less accurate. 
The plug-in posterior's uncertainty performs best when the baseline is already an accurate mean approximation, since a higher quality mean centres the structured Gaussian better, enabling improved posterior approximation, and thus calibration. It becomes less useful if the baseline model is far from this. In such cases the plug-in posterior still improves significantly upon the baseline's own samples (e.g. in \Cref{fig:results-sample-count} the plug in posterior with $N=1$ outperforms 100 raw DPS sample), but tends to be overcertain compared to the true uncertainty.
\subsection{What correlations add}
\label{sec:results-correlations}
We investigate the effect of the local prior's correlations by comparing the full posterior with one built from an IID prior with identical pixelwise variances, as well as by its autocorrelation compared against the ground truth. We demonstrate improved accuracy and likelihoods, and in addition to measurable metrics we highlight visual interpretability of errors. 

\begin{figure}[t]
    \centering
    \includegraphics[width=\linewidth]{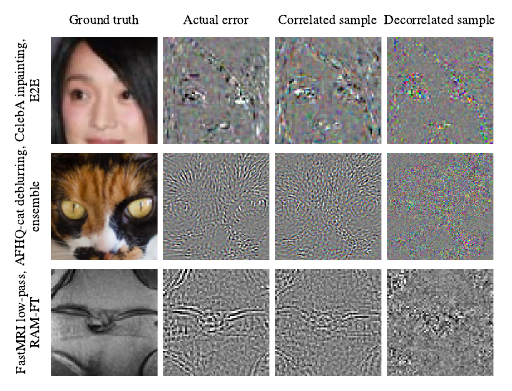}
    \caption{The structure of the error, on central crops of three test images. The correlated sample (a posterior sample minus its mean) predicts meaningful error structure visually without ground truth, whilst the decorrelated sample (with the same pixelwise standard deviation) only indicates scale.}
    \label{fig:results-error-structure}
\end{figure}

\paragraph{Visualises the spatial structure of the error.}
\Cref{fig:results-error-structure} shows how the plug-in posterior captures the spatial structure of actual error in a zero shot manner, highlighting the structure of the uncertainty around hair and fur, the eyes, and the edges of anatomy. Whereas the decorrelated sample is unstructured noise capturing only the amplitude of the posterior standard deviation. 

\paragraph{Improved accuracy and likelihoods.}
In terms of measurable improvements, the full posterior is more accurate in 79 of the 88 settings and for $91\%$ of the test images. The remaining nine are all super-resolution where neither moves the baseline by more than $0.02$\,dB (\Cref{tab:results-full,tab:results-full-mri}). 
The ground truth is also more probable under the full posterior than under the decorrelated one in all 88 settings with $N=1$ and $N=5$, showing that the correlations concentrate the posterior mass along the true error patterns. 

\paragraph{Captures the size of uncertain structures.}
We also assess the correlation range by evaluating the spatial extent of the correlations (measured using distance averaged autocorrelation) as measurements coarsen. This is motivated by the fact that, for example, the size (in pixels) of coherent but uncertain structures that can arise in reconstructions is larger for a $6\times$ superresolution problem than a $2\times$ one. \Cref{app:correlation-range} shows that the spatial range of the correlations scales appropriately under 3 such examples. These track the     autocorrelation functions of true errors, showing that the method offers a true indication of the size of hallucinated structures. 

\subsection{Mixtures of baseline samples (N>1)}
\label{sec:results-mixture}

\paragraph{Improved accuracy and calibration.}
With $N=5$ the plug-in mean is at least as accurate as $N=1$ in every setting. The stochastic samplers benefit most from the additional samples, gaining a further $0.1$--$2.4$\,dB on their $N=1$ counterparts. In 34 of the 44 settings the plug-in mean improves on the average of the baseline mean, and all exceptions are within $0.07$\,dB. For the deterministic methods there is little accuracy gain, partly due to the high accuracy of these baselines, and partly since five components are all derived by different noising of the same point estimate, thus have little variation. Averaging the component means also smooths the mixture mean, so with the samplers LPIPS worsens in 40 of the 44 settings. In terms of calibration, $N=5$ raises $\pm2\sigma$ coverage and improves the CRPS in every setting, including deterministic baselines. This brings DPS, $\beta$-Flow and D-Flow on the natural images closer to calibration ($\pm2\sigma$ coverage $0.74$--$0.93\to0.85$--$0.97$). 

\paragraph{Comparison to generative posterior sampling.}
Posterior samples from a generative model can also estimate the uncertainty. In \Cref{fig:results-sample-count}, for 3 examples, we compare the accuracy and calibration of the raw samples and plug-in posterior built on DPS, which is known not to converge to the true posterior, and CFM, which theoretically targets the true posterior. We draw 100 samples for each problem and compare them with the plug-in posterior. In this experiment $\tau$ is reduced as $N$ increases to account for the sampler's own spread. It is chosen per method and $N$ between $\tau = 0.05$ and $\tau = 0.5$ to give the best CRPS. At all $N$ the plug-in posterior performs better in PSNR and CRPS. Notably, the plug-in posterior achieves most of the calibration gains with just $N=5$, significantly outperforming DPS at $N=100$ and CFM (which required per-problem supervised training) on MRI. In terms of accuracy, the DPS samples are corrected to the extent of outperforming the CFM model at low $N$, and remaining competitive at all levels.  More strikingly, the plug-in posterior for the E2E estimate applied with $N=1$ recovers almost all of the calibration and accuracy of the generative samplers up to $N=100$. On natural images the CFM model draws close with sufficient samples.

\section{Conclusion}

We introduced plug-in posteriors, which add structured uncertainty to any reconstruction method for linear inverse problems. A learned Gaussian, localises around a baseline estimate, and is conditioned on the observation in a fraction of a second at $256\times256$. A single configuration with no tuning is a better probabilistic forecast than the baseline in every case across 88 settings of dataset, problem and baseline. Its mean is more accurate in most, and its posterior intervals are closer to their nominal coverage than sample-based baselines'. Moreover, we produce a closed-form distribution whose fluctuations around the mean reproduce the spatial structure of the actual error; features which cannot be reproduced by generative samplers or pixelwise probabilistic models. Our work represents a lightweight and robust addition, allowing any existing reconstruction pipeline to return genuinely insightful uncertainty and improve accuracy without requiring users to change workflows.

{
    \small
    \bibliographystyle{ieeenat_fullname}
    \bibliography{main}
}
\maketitlesupplementary
\startappendixcitations
\appendix
\makeatletter
\newcommand{\flushfloats}{\clearpage\global\@colroom\@colht\global\vsize\@colht}
\makeatother

\section{Image moments from the velocity} \label{app:velocity-moments}
We derive the relation between the image and velocity moments, which is applied in \Cref{sec:covariance-learning} to define the local prior covariance from velocity regression. By \eqref{eq:forward} and \eqref{eq:velocity}, $(\xx_t,\vv_t)$ is a linear function of $(\xx_0,\xx_1)$,
\begin{align}
    \begin{pmatrix}\xx_t\\ \vv_t\end{pmatrix} = \begin{pmatrix}\alpha_t & \sigma_t\\ \alpha_t' & \sigma_t'\end{pmatrix}\begin{pmatrix}\xx_0\\ \xx_1\end{pmatrix},
\end{align}
and inverting it gives
\begin{align}
    \xx_0 = \frac{\sigma_t'\xx_t-\sigma_t\vv_t}{\alpha_t\sigma_t'-\sigma_t\alpha_t'}.
\end{align}
Given $\xx_t$, $\xx_0$ is therefore an affine function of $\vv_t$. Taking expectations conditional on $\xx_t$ gives a velocity-space form of Tweedie's estimate,
\begin{align}
    \mathbb{E}[\xx_0\mid\xx_t] = \frac{\sigma_t'\xx_t-\sigma_t\mathbb{E}[\vv_t\mid\xx_t]}{\alpha_t\sigma_t'-\sigma_t\alpha_t'}.
\end{align}
This equation also defines $\mmu_\lambda$, as the RHS attained by substituting $\vv_\lambda$ in place of $\mathbb{E}[\vv_t\mid\xx_t]$. Subtracting,
\begin{align}
    \xx_0-\mathbb{E}[\xx_0\mid\xx_t] = -\gamma_t\bigl(\vv_t-\mathbb{E}[\vv_t\mid\xx_t]\bigr),
\end{align}
where $\gamma_t=\sigma_t/(\alpha_t\sigma_t'-\sigma_t\alpha_t')$. So the image residual is the velocity residual scaled by a constant that depends only on $t$. Applying the definition $\cov(\zz\mid\xx_t)=\mathbb{E}[(\zz-\mathbb{E}[\zz\mid\xx_t])(\zz-\mathbb{E}[\zz\mid\xx_t])^\top\mid\xx_t]$ to this residual, the scalar factor pulls out of the outer product (and out of the expectation, since it depends only on $t$) and appears squared,
\begin{align}
    \cov(\xx_0\mid\xx_t)
    &= \mathbb{E}\bigl[(\xx_0-\mathbb{E}[\xx_0\mid\xx_t])(\xx_0-\mathbb{E}[\xx_0\mid\xx_t])^\top\mid\xx_t\bigr] \nonumber\\
    &= \gamma_t^2\,\mathbb{E}\bigl[(\vv_t-\mathbb{E}[\vv_t\mid\xx_t])(\vv_t-\mathbb{E}[\vv_t\mid\xx_t])^\top\mid\xx_t\bigr] \nonumber\\
    &= \gamma_t^2\cov(\vv_t\mid\xx_t).
\end{align}
For the linear path $\alpha_t=1-t$, $\sigma_t=t$, these are $\mmu_\lambda=\xx_t-t\vv_\lambda$ and $\gamma_t=t^2$.

\section{The denoising covariance as the nearest positive-semidefinite approximation to the Hessian} \label{app:hessian_bound}

In this section we state and prove the nearest-positive-semidefinite-matrix claim made in \S\ref{sec:geometry}. That is, the shifted, rescaled Hessian appearing in the Tweedie identity \eqref{eq:eigdec_cov} is the nearest positive-semidefinite matrix to the Hessian itself, uniformly over every data distribution. And further outline the shared eigenstructure of the Hessian and the denoising covariance.

\begin{proposition} \label[proposition]{prop:hessian_bound}
Let $p_0$ be the distribution of $\xx_0$. Fix a noise schedule $(\alpha_t,\sigma_t)_{t>0}$ for the forward process $\xx_t=\alpha_t\xx_0+\sigma_t\xx_1$, $\xx_1\sim\mathcal{N}(0,I)$, and fix $t>0$. Let
\begin{equation}
\begin{split}
    c^\star(t) := \inf\Bigl\{\, c\ge0 \;:\;& \nabla^2\log p_t(\xx_t) + cI \succeq 0 \\
    & \text{for all } p_0 \text{ and every } \xx_t \,\Bigr\}
\end{split}
\end{equation}
be the smallest uniform shift that makes the Hessian positive-semidefinite for any data distribution. Then $c^\star(t)=1/\sigma_t^2$, independently of $\alpha_t$. Moreover, for every $p_0$ and $\xx_t$, writing $H:=\nabla^2\log p_t(\xx_t)$, the matrix $H+c^\star(t)I$ is the closest to $H$ among all shifts $H+cI$ that are positive-semidefinite for every data distribution, in any norm for which $c\mapsto\|cI\|$ is strictly increasing on $c\ge0$ (e.g.\ the Frobenius norm or any operator norm), since $\|(H+cI)-H\|=\|cI\|$.
\end{proposition}

\begin{proof}
We will call $c\ge0$ admissible if $\nabla^2\log p_t(\xx_t)+cI$  is guaranteed to be a valid covariance matrix, that is a positive-semidefinite matrix for every $p_0$ and every $\xx_t$. So $c^\star(t)$ is the smallest admissible $c$. We show (i) $c=1/\sigma_t^2$ is admissible (sufficiency) and (ii) no $c<1/\sigma_t^2$ is (minimality), which together give $c^\star(t)=1/\sigma_t^2$; the closest-matrix statement then follows.

\paragraph{(i) Sufficiency.} Recall the (factored) second-order Tweedie identity relating the denoising covariance to the shifted Hessian, \eqref{eq:eigdec_cov}, which holds for \emph{any} $p_0$. Since $\cov(\xx_0\mid\xx_t)$ is a covariance matrix, it is by definition positive semi-definite for every $p_0$, and since $\sigma_t^4/\alpha_t^2>0$, \eqref{eq:eigdec_cov} gives
\begin{align}
    \nabla^2\log p_t(\xx_t) + \frac{1}{\sigma_t^2}I = \frac{\alpha_t^2}{\sigma_t^4}\cov(\xx_0\mid\xx_t) \;\succeq\; 0
\end{align}
for every $p_0$ and every $\xx_t$ (a positive scalar multiple of a positive-semidefinite matrix is positive semi-definite). Hence $c=1/\sigma_t^2$ is an admissible shift and therefore is an upper bound on $c^\star(t)$. Notably, although $\alpha_t$ appears in \eqref{eq:eigdec_cov}, it enters only through the overall positive scalar $\sigma_t^4/\alpha_t^2$, which cannot affect whether the bracket is positive semi-definite, so the resulting bound depends on the schedule only through $\sigma_t$.

\paragraph{(ii) Minimality.} Fix any $c<1/\sigma_t^2$. We will demonstrate minimality by providing an example $p_0$ and $\xx_t$ for which $\nabla^2\log p_t(\xx_t)+cI \not\succeq0$, so no such $c$ is admissible and $c^\star(t)\ge1/\sigma_t^2$. Consider the one-parameter family of Gaussian data distributions $p_0=p_{0,s}:=\mathcal{N}(0,s^2I)$, $s>0$. Since the forward process is linear-Gaussian, $\xx_t$ is then exactly Gaussian,
\begin{align}
    p_t(\xx_t) = \mathcal{N}\bigl(0,\,(\alpha_t^2s^2+\sigma_t^2)I\bigr),
\end{align}
so its log-density is an exact quadratic form and its Hessian is the constant matrix
\begin{align}
    \nabla^2\log p_t(\xx_t) = -\frac{1}{\alpha_t^2s^2+\sigma_t^2}I \qquad \text{for every } \xx_t.
\end{align}
As $s\to0$ (i.e.\ $p_{0,s}$ collapses to a point mass at the origin), $-1/(\alpha_t^2s^2+\sigma_t^2) \to -1/\sigma_t^2 < -c$, so for all sufficiently small $s$,
\begin{align}
    \nabla^2\log p_t(\xx_t) + cI = \Bigl(c - \frac{1}{\alpha_t^2s^2+\sigma_t^2}\Bigr)I \;\prec\; 0.
\end{align}
Thus $c$ fails to be admissible, proving $c^\star(t)\ge1/\sigma_t^2$. Combined with (i), $c^\star(t)=1/\sigma_t^2$.

Finally, $\|(H+cI)-H\|=\|cI\|$ is strictly increasing in $c\ge0$ by assumption, so among the admissible shifts $H+cI$ the closest to $H$ is the one with the smallest admissible $c$, namely $H+c^\star(t)I$.
\end{proof}

\begin{corollary} \label{cor:exact_eigs}
Write $\nabla^2\log p_t(\xx_t) = Q\,\mathrm{diag}(\lambda_i)\,Q^\top$ for its eigendecomposition. By \eqref{eq:eigdec_cov}, $\cov(\xx_0\mid\xx_t)$ shares the eigenvectors $Q$, with eigenvalues $\tfrac{\sigma_t^4}{\alpha_t^2}\bigl(\lambda_i+\tfrac{1}{\sigma_t^2}\bigr)$.
\end{corollary}

By \Cref{prop:hessian_bound}, $\lambda_i\ge-1/\sigma_t^2$ for every $i$, so these eigenvalues of $\cov(\xx_0\mid\xx_t)$ are small off the data manifold, where $\lambda_i$ sits near this lower bound, and reduce to $\sigma_t^2/\alpha_t^2$ where $p_t$ is locally flat ($\lambda_i\approx0$), i.e.\ along the manifold.

\paragraph{Consequence.}
Equation \eqref{eq:eigdec_cov} shows that $\cov(\xx_0\mid\xx_t)$ is a positive rescaling of the nearest positive-semidefinite approximation of $\nabla^2\log p_t(\xx_t)$. By \Cref{prop:hessian_bound}, this is the schedule's own canonical completion. In practice, real datasets are often assumed to concentrate around a lower-dimensional manifold. Applying the reasoning of part (ii) in the eigenbasis, we find that along a direction in which the data has variance $s^2$, $\lambda_i=-1/(\alpha_t^2s^2+\sigma_t^2)$ and the corresponding eigenvalue of $\cov(\xx_0\mid\xx_t)$ is $\sigma_t^2s^2/(\alpha_t^2s^2+\sigma_t^2)$. Directions pointing orthogonally to the manifold behave like $s\to0$ and this eigenvalue vanishes, whilst tangential directions behave like a constant $s>0$, so this eigenvalue stays strictly positive, increasing with $s$ towards $\sigma_t^2/\alpha_t^2$. As a result, a Gaussian approximation will automatically represent low variability along these off-manifold directions, while simultaneously representing higher variability along on-manifold axes. Since \Cref{prop:hessian_bound} shows no closer uniform completion exists across the full class of data distributions, $\cov(\xx_0\mid\xx_t)$ is in this sense the canonical, geometry-consistent target for a learned second-order model, rather than an arbitrary choice of positive-definite covariance parameterisation.

\begin{figure*}[t]
\centering
\includegraphics[width=0.9\linewidth]{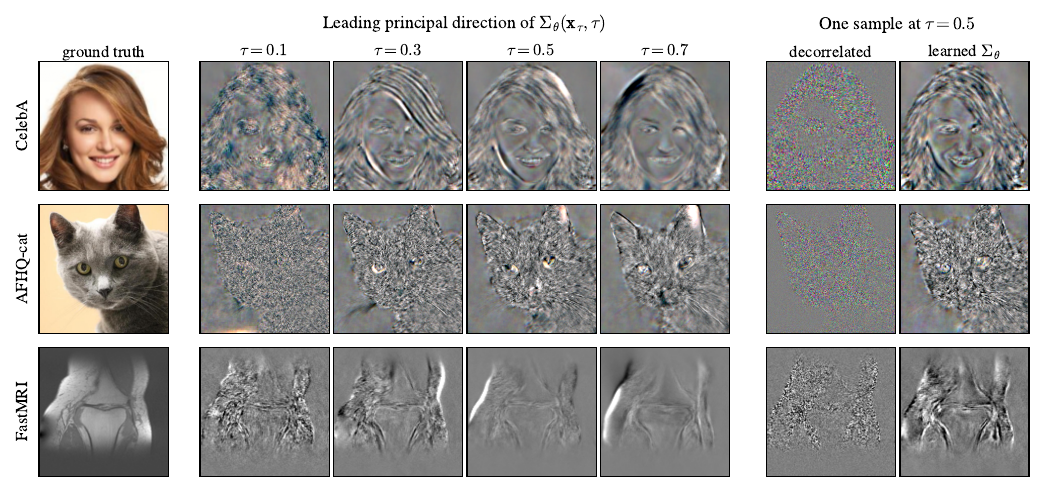}
\caption{Geometry learned by the covariance network $\Sigma_\theta(\xx_\tau,\tau)$, on one test image of each dataset (left). Middle: the leading principal direction of 128 samples from $\Sigma_\theta$ at four noise levels; the scale of the resolved features grows with $\tau$. Right, at $\tau=0.5$: a sample of Gaussian noise with the same pixelwise standard deviations but no correlation between pixels (decorrelated), and a sample from $\Sigma_\theta$ itself (learned). It is the correlation between pixels captured by $\Sigma_\theta$ that recovers the sharp, coherent structure.}
\label{fig:manifold-geometry}
\end{figure*}

\paragraph{The learned geometry.}
\Cref{fig:manifold-geometry} shows $\Sigma_\theta(\xx_\tau,\tau)$ on one test image of each dataset. Its leading principal direction is displayed by performing PCA on 128 samples, as well as a single random sample at $\tau=0.5$ (the default $\tau$ used in our experiments) and a decorrelated sample with the same pixelwise standard deviations. We can see how the choice of $\tau$ dictates the scale of the structure captured by the model, with finer structure, such as strands of hair and fur, captured with lower $\tau$, as we would expect of the covariance over an increasingly localised neighbourhood \eqref{eq:local_target}. A sample from $\Sigma_\theta$ reproduces this structure, whilst a sample from a diagonal Gaussian, with the same pixelwise standard deviations but no correlations between pixels, does not.

\section{Structured uncertainty: the covariance as a Gaussian Markov random field} \label{app:supn}
The covariance network parameterises $\Sigma_\theta(\xx_\tau,\tau)$ through a sparse precision matrix, following structured uncertainty prediction networks ~\cite{dorta2018structured}. The resulting distribution over images is a Gaussian Markov random field (GMRF)~\cite{rue2005gaussian} on the $C\times H\times W$ grid, in which pixels are connected nodes of a graph and the network predicts the correlations between connected pixels. This appendix describes that structure and how it allows tractable dense covariance computation.

\begin{figure}[t]
    \centering
    \includegraphics[width=0.49\linewidth]{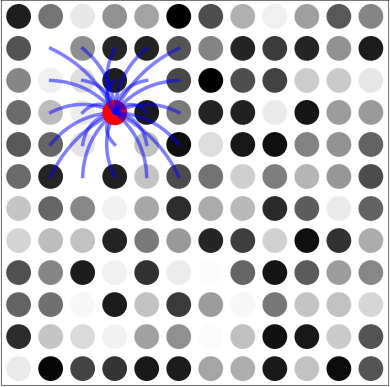}\hfill
    \includegraphics[width=0.49\linewidth]{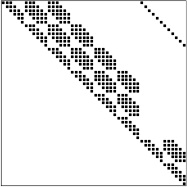}
    \caption{Structure of the Gaussian Markov random field. Left: the connectivity graph for a single-channel image. Each node is a pixel, shaded by its value, and the edges join one pixel (red) to the neighbours with which its conditional correlation is parameterised. Right: a zoomed-in view of the sparsity pattern of the induced Cholesky factor, whose non-zero entries are restricted to connected pairs of nodes. The network predicts these entries.}
    \label{fig:gmrf-structure}
\end{figure}

\paragraph{The graph.}
We model images as graphs where each node represents a pixel and channel. Let $x_{r,c,k}$ be the node for pixel $(r,c)$ and channel $k$. Two distinct nodes $x_{r_1,c_1,k_1}$ and $x_{r_2,c_2,k_2}$ are connected if they belong to the same pixel, $(r_1,c_1)=(r_2,c_2)$, so that all channels of a pixel are connected; or if they lie in the same channel, $k_1=k_2$, within a local neighbourhood, $\max(|r_1-r_2|,|c_1-c_2|)\le D$. We use $D=2$, resulting in a $5\times5$ neighbourhood (\Cref{fig:gmrf-structure}).

\paragraph{Learned relations between pixels.}
Write $\Lambda_\theta:=\Sigma_\theta^{-1}$ for the precision. Below, we enumerate the nodes as $x_1,\dots,x_N$ and let $i,j\in\{1,\dots,N\}$ denote these node indices. A negative subscript corresponds to the complement of the indices it precedes. So $\xx_{-a}$ is the set of all nodes except $x_a$, and $\xx_{-ab}$ is the set of nodes other than $x_a$ and $x_b$.
In a GMRF, two nodes that are not connected are conditionally independent given all other node values, and the corresponding entry of $\Lambda_\theta$ is zero, giving a sparse representation. For connected nodes the entry is non-zero and sets the strength of their relation \cite{rue2005gaussian}: for a Gaussian with mean $\mmu$ (for the local prior, $\mmu=\hat\xx$), the diagonal entry $(\Lambda_\theta)_{ii}$ is the precision of node $i$ given all others, and
\begin{align}
\mathbb{E}[x_i\mid\xx_{-i}] &= \mu_i - \frac{1}{(\Lambda_\theta)_{ii}}\sum_{j\ne i}(\Lambda_\theta)_{ij}\,(x_j-\mu_j), \\
\operatorname{Corr}(x_i,x_j\mid\xx_{-ij}) &= -\frac{(\Lambda_\theta)_{ij}}{\sqrt{(\Lambda_\theta)_{ii}(\Lambda_\theta)_{jj}}}.
\end{align}
The network therefore predicts, at every node, how a deviation from the mean at that node is predicted by deviations at its neighbours, and how confident that prediction is. It represents fine-scale, localised correlation structures that define the texture of hair, or the negative correlation between pixels at edges. These local conditional correlations are parameterised directly, and longer-range unconditional correlations arise from chains of local interactions in a Markovian manner. A sparse precision can therefore give a dense covariance, whose correlations extend well beyond the neighbourhood (\Cref{fig:manifold-geometry}).

\paragraph{Cholesky parameterisation.}
Rather than the precision itself, the network predicts its sparse Cholesky factor $L_\theta=L_\theta(\xx_\tau,\tau)$, with $\Lambda_\theta=L_\theta L_\theta^\top$, which guarantees a symmetric positive-definite precision for any network output. Only the entries of $L_\theta$ that correspond to connected nodes are predicted, which leads to a tractable sparse parameterisation (\Cref{fig:gmrf-structure}, right), of the dense covariance. For each pixel and channel these are a positive diagonal entry, the exponential of a network output, and 12 off-diagonal entries that link the pixel to the neighbours on one side of its $5\times5$ neighbourhood. For each pixel there are also $C(C-1)/2$ cross-channel entries. By symmetry, the product $L_\theta L_\theta^\top$ couples each pixel to its whole neighbourhood, and the precision stays sparse and local. The network outputs the factor $\sqrt{\gamma_t}\,L_\theta$ of $S_\theta^{-1}$, for the velocity covariance $S_\theta$ of \Cref{alg:training}, which $\Sigma_\theta=\gamma_t S_\theta$ only rescales.

\paragraph{Tractability.}
The factorisation makes the density cheap to evaluate. The log-determinant is $\log\det\Lambda_\theta = 2\sum_i\log(L_\theta)_{ii}$. The quadratic form $(\xx-\mmu)^\top L_\theta L_\theta^\top(\xx-\mmu)=\lVert L_\theta^\top(\xx-\mmu)\rVert^2$ needs a single sparse matrix-vector product, which is a local convolution. The training objective $\mathcal{L}_{\text{CFL}}$ therefore costs little beyond the network pass. A sample is $\mmu+L_\theta^{-\top}\zz$ with $\zz\sim\mathcal{N}(0,I)$, which needs one sparse triangular solve which has complexity that grows linearly with pixels. Conditioning on an observation adds $\A^\top\A/\sigma_y^2$ to the precision, which no longer has this triangular factorisation; \Cref{app:conditioning_computation} shows how the posterior is handled with matrix-vector products alone.

\section{Analytic posterior given the local prior and a linear-Gaussian observation model} \label{app:conditioning_computation}
This appendix gives the posterior of one component of the plug-in posterior \eqref{eq:post_discrete}, and shows that a linear solve against its precision suffice to obtain the posterior mean, posterior samples or columns of the posterior covariance. The prior is the Gaussian $p_\theta(\xx\mid\hat\xx,\hat\xx_\tau)$ of \eqref{eq:local_prior}. Its mean is the estimate $\hat\xx$, and its precision $\Sigma_\theta^{-1}(\hat\xx_\tau,\tau)=L_\theta L_\theta^\top$ comes from the covariance network through the sparse Cholesky factor $L_\theta=L_\theta(\hat\xx_\tau,\tau)$ of \Cref{app:supn}. Both are fixed once the estimate $\hat\xx$ and its noised copy $\hat\xx_\tau$ are given, so we drop their arguments below. 

\paragraph{Model and posterior.}
The prior and the likelihood \eqref{eq:lik_model} are
\begin{align}
\xx \sim \mathcal{N}\bigl(\hat\xx, (L_\theta L_\theta^\top)^{-1}\bigr),
\qquad
\yy \mid \xx \sim \mathcal{N}(\A\xx, \sigma_y^2 I).
\end{align}
The Gaussian prior is conjugate to this likelihood, so the posterior is Gaussian~\cite[\S2.3.3]{bishop2006pattern}, \cite[\S4.4.1]{murphy2012machine}; collecting the quadratic and linear terms in $\xx$ of $\log p_\theta(\xx\mid\hat\xx,\hat\xx_\tau) + \log p(\yy \mid \xx)$ gives the posterior mean and covariance explicitly:
\begin{align}
\xx \mid \hat\xx, \hat\xx_\tau, \yy &\sim \mathcal{N}(\mmu_{\text{post}}, \Sigma_{\text{post}}), \\
\Sigma_{\text{post}}^{-1} &= L_\theta L_\theta^\top + \frac{1}{\sigma_y^2} \A^\top \A, \\
\mmu_{\text{post}} &= \Sigma_{\text{post}} \Bigl[ L_\theta L_\theta^\top \hat\xx + \frac{1}{\sigma_y^2} \A^\top \yy \Bigr].
\end{align}
In order to practically work with this posterior we consider three tasks: computing the posterior mean, drawing posterior samples, and evaluating columns of the posterior covariance. Below we will show that each reduces to solving a linear system $\Sigma_{\text{post}}^{-1}\mathbf{u} = \mathbf{b}$, so we first outline our strategy for this, and follow this by outlining the linear system associated with each task.

\paragraph{Operator form of the precision.}
Define the posterior precision
\begin{align} \label{eq:prec_op}
Q := \Sigma_{\text{post}}^{-1} = L_\theta L_\theta^\top + \frac{1}{\sigma_y^2} \A^\top \A.
\end{align}
Direct inversion of $Q$ is impractical. Whilst $L_\theta$ is sparse and $A$ is likely structured or low rank, the sum in \eqref{eq:prec_op} does not inherit either property. Instead we access $Q$ only through matrix-vector products,
\begin{align}
Q\mathbf{u} = L_\theta(L_\theta^\top \mathbf{u}) + \frac{1}{\sigma_y^2} \A^\top(\A \mathbf{u}).
\end{align}
This requires only fast sparse matrix multiplies for $L_\theta\mathbf{u}$ and forward operator applications for $\A \mathbf{u}$, and since
$Q$ is a covariance matrix it is symmetric positive-definite, so we solve $Q\mathbf{u}=\mathbf{b}$ by conjugate gradient~\cite{hestenes1952methods}, which requires only these products. In practice we apply diagonal preconditioning using the diagonal of $Q$ to generate our results.

\paragraph{Posterior mean.}
The posterior mean solves $Q\,\mmu_{\text{post}} = \mathbf{b}_\mu$, with the right-hand side
\begin{align}
\mathbf{b}_\mu := L_\theta(L_\theta^\top \hat\xx) + \frac{1}{\sigma_y^2} \A^\top \yy
\end{align}
formed directly from the available operators.

\paragraph{Sampling via the square root.}
Posterior samples are $\mmu_{\text{post}}+\boldsymbol{\xi}$ with $\boldsymbol{\xi}\sim\mathcal{N}(0,Q^{-1})$. To draw $\boldsymbol{\xi}$ we avoid forming $Q^{1/2}$ and instead exploit the sum-of-squares structure
\begin{align}
Q = B^\top B, \qquad
B =
\begin{bmatrix}
L_\theta^\top \\
\frac{1}{\sigma_y} \A
\end{bmatrix}.
\end{align}
Drawing independent $\zz_1\sim\mathcal{N}(0,I)$ in image space and $\zz_2\sim\mathcal{N}(0,I)$ in measurement space, and setting
\begin{align}
\mathbf{b} := B^\top
\begin{bmatrix}
\zz_1 \\
\zz_2
\end{bmatrix}
= L_\theta \zz_1 + \frac{1}{\sigma_y} \A^\top \zz_2,
\end{align}
gives $\mathbf{b}\sim\mathcal{N}(0,Q)$, so solving $Q\boldsymbol{\xi}=\mathbf{b}$ gives exactly $\boldsymbol{\xi}\sim\mathcal{N}(0,Q^{-1})$. This uses only applications of $L_\theta$, $L_\theta^\top$, $\A$ and $\A^\top$.

\paragraph{Covariance probing.}
Columns of the posterior covariance are obtained by solving
\begin{align} \label{eq:cov_probe}
Q \mathbf{c}_i = \mathbf{e}_i
\end{align}
for the $i$-th standard basis vector $\mathbf{e}_i$. The solution $\mathbf{c}_i=Q^{-1}\mathbf{e}_i$ is the $i$-th column of $\Sigma_{\text{post}}$: the posterior covariance between pixel $i$ and every other pixel.

\paragraph{Combining mixture components.}
With $N$ estimates $\hat\xx_1,\dots,\hat\xx_N$ and their noised copies $\hat\xx_{\tau,n}$ (\Cref{sec:hierarchical-prior}), each has prior mean $\hat\xx_n$ and factor $L_{\theta,n}=L_\theta(\hat\xx_{\tau,n},\tau)$, and is conditioned independently as above, giving components $\mathcal{N}(\mmu_{\text{post},n},\Sigma_{\text{post},n})$. The plug-in posterior \eqref{eq:post_discrete} is their mixture, and a sample from it is a sample from a component chosen uniformly at random. Its mean and covariance follow from the law of total variance,
\begin{align}
\mmu_{\text{post}} &= \frac1N\sum_{n=1}^N \mmu_{\text{post},n}, \\
\Sigma_{\text{post}} &= \frac1N\sum_{n=1}^N \bigl(\Sigma_{\text{post},n} + \mathbf{d}_n\mathbf{d}_n^\top\bigr),
\end{align}
with $\mathbf{d}_n=\mmu_{\text{post},n}-\mmu_{\text{post}}$. The between-component term has rank at most $N-1$ regardless of image size. We use $\mmu_{\text{post}}$ and $\Sigma_{\text{post}}$, which for $N=1$ are those of the single component, wherever a single posterior summary is required, and sample from the full mixture for $N>1$.

\paragraph{Summary.}
Computing the posterior mean, sampling and covariance probing therefore all reduce to solving linear systems against the single operator
\begin{align}
Q\mathbf{u} = L_\theta(L_\theta^\top \mathbf{u}) + \frac{1}{\sigma_y^2} \A^\top(\A \mathbf{u}),
\end{align}
combined with Gaussian draws and applications of $L_\theta$ and $\A^\top$. In practice we find conjugate gradient sufficient for all three tasks.

\section{Experimental details} \label{app:exp-details}

\paragraph{Code implementation.} 
We provide anonymised python code for training the local prior, applying it to compute the plug-in posterior and visualising the results. It includes test images and pretrained weights for CelebA, as well as operators covering all of the problems of this paper, using DPS as the default baseline solver. Functionality to implement different forward problems and test it with reconstruction from other methods is also included.

\paragraph{Datasets.}
CelebA uses the official partition (162{,}770/19{,}867/19{,}962 images); images are centre-cropped to $178\times178$ and resized to $3\times128\times128$. AFHQ-cat images are $3\times256\times256$ (5{,}153/32/399 images). FastMRI uses complex-valued knee slices at $128\times128$, stored as two real-valued channels for the real and imaginary parts (9{,}044/200/100 slices). All images are scaled to $[-1,1]$. For MRI we visualise only the real channel, though both real and complex are estimated.

\paragraph{Priors.}
On each dataset, the velocity network $\vv_\lambda$ and the covariance network $S_\theta$ are U-Nets of the same architecture, trained with \Cref{alg:training} on the training split only, with the linear path $\alpha_t=1-t$, $\sigma_t=t$. The flow is trained first, and the covariance network is then trained on the frozen flow. The precision of $\Sigma_\theta$ is parameterised by a sparse Cholesky factor with a $5\times5$ neighbourhood per channel plus cross-channel terms (\Cref{app:supn}).

\paragraph{Forward operators.}
\begin{itemize}
    \item Deblurring convolves each channel with a $9\times9$ Gaussian kernel of standard deviation 2 pixels, with zero padding.
    \item Random inpainting observes each pixel, in all channels, independently with probability $0.3$.
    \item Box inpainting observes every pixel outside a centred square, $40\times40$ pixels on CelebA and $80\times80$ on AFHQ-cat ($9.8\%$ of the image).
    \item Super-resolution downsamples by a factor of 4 with bilinear interpolation.
    \item Denoising observes the image directly (\Cref{app:denoising}).
\end{itemize}
The FastMRI operators apply the orthonormal 2D Fourier transform, followed by a $k$-space mask:
\begin{itemize}
    \item \emph{Cartesian.} The mask keeps full horizontal lines: a fully sampled centre band ($8\%$ of the lines), $25\%$ of the lines drawn with a Gaussian variable density around the centre, and a further $25\%$ drawn uniformly. Because the draws overlap, $43.6\%$ of $k$-space is observed on average ($39$--$47\%$ across the test slices).
    \item \emph{Radial.} The mask covers 32 equally spaced spokes through the centre, $26.1\%$ of $k$-space.
    \item \emph{Low-pass.} The mask observes a central square with side $\sqrt{0.2}$ of the image width ($57\times57$, $19.8\%$ of $k$-space).
\end{itemize}
Masks are drawn with the per-image observation seed. Gaussian noise with $\sigma_y=0.01$ ($0.1$ for denoising) is added to every observed value; for MRI it is added to the real and the imaginary part.

\subsection{Baselines} \label{app:baselines}
\begin{itemize}
    \item \textbf{DPS} runs the flow-matching Euler sampler for 100 steps. After each step it moves the state along the negative gradient of the residual norm $\lVert\yy-\mathbf{A}\mmu_\lambda(\xx_t,t)\rVert$, with step size $\zeta=1$, where $\mmu_\lambda(\xx_t,t)$ is the one-step denoised estimate.
    \item \textbf{D-Flow} initialises the latent by integrating the flow backwards from $\A^\top\yy$ (100 midpoint steps) and blending the result $\zz_0$ with noise, $\sqrt{0.1}\,\zz_0+\sqrt{0.9}\,\eps$. It then optimises the latent through a 5-step midpoint flow $T$ by L-BFGS~\cite{liu1989limited} with a strong Wolfe line search (20 rounds of 20 iterations), minimising $\lVert\yy-\A T(\zz)\rVert^2$ plus $0.01$ times the negative log-density of a $\chi$ prior on $\lVert\zz\rVert$.
    \item \textbf{$\boldsymbol{\beta}$-Flow} alternates 100 flow steps with a MAP update of the next state under its local Gaussian transition. 
    \item \textbf{RAM} is applied out of the box using the pretrained weights from DeepInverse~\cite{tachella2025deepinverse}. 
    \item \textbf{RAM-FT} fine-tunes these weights once for each dataset, problem and noise level, supervised with the MSE on pairs from the training split: 1000 Adam iterations at learning rate $10^{-5}$, batch size 8 (4 on AFHQ-cat) and gradient-norm clipping at 1. We keep the weights with the best PSNR on 16 validation images, evaluated every 50 iterations.
    \item \textbf{E2E and ensemble.} Each network is a residual U-Net, of the same architecture as the priors, that maps the back-projection $\mathbf{A}^\top\yy$ to the image. They are trained separately for each dataset and problem, on pairs from the training split, at learning rate $2\times10^{-4}$ and then $5\times10^{-5}$ with batch size 32: for 150 and then 50 epochs on FastMRI, 130 and 45 on AFHQ-cat, and 8 and 3 on CelebA, whose training split is far larger. E2E is trained with the MSE. The ensemble has five independently seeded members and its reconstruction is the ensemble mean.
    \item \textbf{CFM} is trained using the same set-up as E2E, on the same pairs and with the same network, but with the conditional flow-matching loss on the flow prior's path. The network takes the state $\xx_t$, $\A^\top\yy$ and a constant $\log\sigma_y$ channel, and learns the conditional velocity of the path from the image to noise. A sample is drawn by 100 Euler steps from noise.
\end{itemize}

\paragraph{Plug-in posterior.}
We use $\tau=0.5$ in every experiment except for the $\tau$ ablation (\Cref{app:tau}) and \Cref{fig:results-sample-count}. Results are given at $N=1$, $N=5$, as well as some $N$ ablations up to 100. All linear systems in $Q$ are solved by conjugate gradients to a residual norm below $10^{-6}$. 

\subsection{Metrics} \label{app:metrics}

\paragraph{Accuracy.}
PSNR, SSIM and LPIPS are computed on images mapped to $[0,1]$. For FastMRI, PSNR is computed over both channels, and SSIM and LPIPS over the real channel.

\paragraph{Uncertainty.}
Let $e=\xx-\mmu_{\text{post}}$ be the error of the plug-in posterior mean, and $s$ the pixelwise posterior standard deviation.
\begin{itemize}
    \item \emph{Coverage} at $\pm k\sigma$ is the fraction of pixel-channels with $|e|\le k\,s$, averaged over images. A calibrated Gaussian gives $0.683$ for $k=1$ and $0.954$ for $k=2$. A \emph{coverage curve} (\Cref{fig:results-coverage}) gives it at every nominal level $p$.
    \item The CRPS~\cite{gneiting2007strictly} measures the squared error between the predictive and ground-truth CDFs at $x$, equivalently written as $\mathbb{E}|X-x|-\tfrac12\mathbb{E}|X-X'|$ for independent draws $X, X'$. Averaged over pixel-channels in $[0,1]$, it is evaluated in closed form for the plug-in posterior's pixelwise Gaussians $\mathcal{N}(\mmu_{\text{post}},s^2)$ (mixtures for $N>1$)~\cite{grimit2006continuous}, and via the empirical CDF of $N$ estimates for baselines (reducing to MAE at $N=1$).
    \item \emph{Log-likelihoods} for the full posterior, $\log\mathcal{N}(\xx;\mmu_{\text{post}},Q^{-1})$ uses the exact quadratic form $e^\top Q e$, and $\log\det Q$ is estimated by stochastic Lanczos quadrature~\cite{ubaru2017fast} (32 Rademacher probes~\cite{hutchinson1989stochastic}, 64 Lanczos steps). The decorrelated alternative is $\mathcal{N}(\xx;\mmu_{\text{post}},\operatorname{diag}(s^2))$. For $N>1$, both are those of the uniform mixture of the components.
    \item The \emph{IID prior} keeps the mean of the local prior and its pixelwise variances, estimated from 128 of its samples, and drops its correlations. Its posterior mean is computed exactly, by the conjugate gradient solve of \Cref{app:conditioning_computation}.
\end{itemize}

\section{Range of the posterior correlations} \label{app:correlation-range}

The plug-in posterior is designed to capture the structure of the reconstruction error, not only its size. Here we test whether the spatial range of its correlations follows that of the actual error as a problem gets harder. We vary the difficulty of three problems: CelebA deblurring with uniform averaging kernels of size $\{3\times3,7\times7,13\times13,19\times19\}$; AFHQ-cat super-resolution at scales $\{2,3,4,6\}$ with bicubic downsampling and antialiasing; and FastMRI reconstruction with $\{20\%,10\%,5\%,2.5\%\}$ central box $k$-space observations. The baseline is RAM-FT, fine-tuned separately for each level as in \Cref{app:baselines}, and the plug-in posterior uses $\tau=0.5$ and $N=1$, on the first 50 test images of each level.

\paragraph{Measuring the range.}
To assess the posterior correlations we consider the spatial autocorrelation $\rho(\Delta)$: the correlation between pixels at offset $\Delta$, i.e.\ $\mathrm{Corr}\big(r(i),\, r(i+\Delta)\big)$, averaged over all pixel pairs and channels. We compute this identically for the errors $r = \xx_{\text{true}} - \mmu_{\text{post}}$ and for a posterior sample minus the mean, $r = \xx_\text{sample} - \mmu_\text{post}$, and compare the resulting autocorrelations and correlation lengths. We average $\rho$ over offsets of equal rounded length $\delta=|\Delta|$, and define the correlation length as the distance at which $\rho(\delta)$ falls to $1/e$, interpolating linearly. Intuitively this tells us how many pixels the average random structure spans in the posterior, or the size of the coherent structures that appear in the error map. If the posterior accurately resolves the remaining uncertainty its correlations should correspond to the structures in the error map, and these quantities should match.

\begin{figure*}[t]
    \centering
    \includegraphics[width=\linewidth]{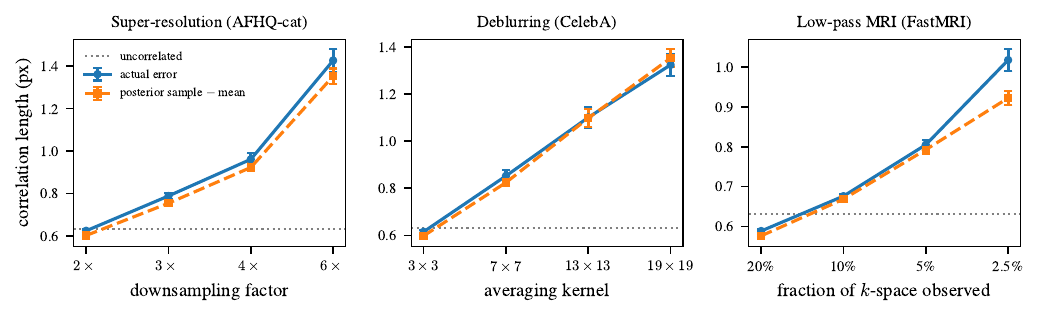}
    \caption{Correlation length of the actual error (solid) and of posterior samples minus the mean (dashed) as each problem gets harder, from left to right in each panel (RAM-FT baseline, 50 test images per level, mean $\pm$ two standard errors). The dotted line is the length for uncorrelated noise. The plug-in posterior captures the true correlation lengths at various scales.}
    \label{fig:correlation-range}
\end{figure*}

\begin{figure*}[t]
    \centering
    \includegraphics[width=\linewidth]{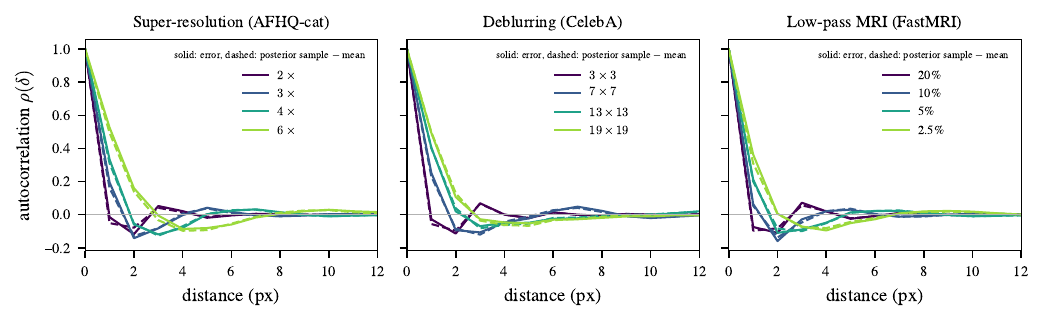}
    \caption{Radially averaged autocorrelation of the actual error (solid) and of posterior samples minus the mean (dashed), averaged over the test images, for each difficulty level. We observe strong agreement between the ground truth and modelled autocorrelation functions.}
    \label{fig:correlation-profiles}
\end{figure*}

\begin{figure*}[t]
    \centering
    \includegraphics[width=\linewidth]{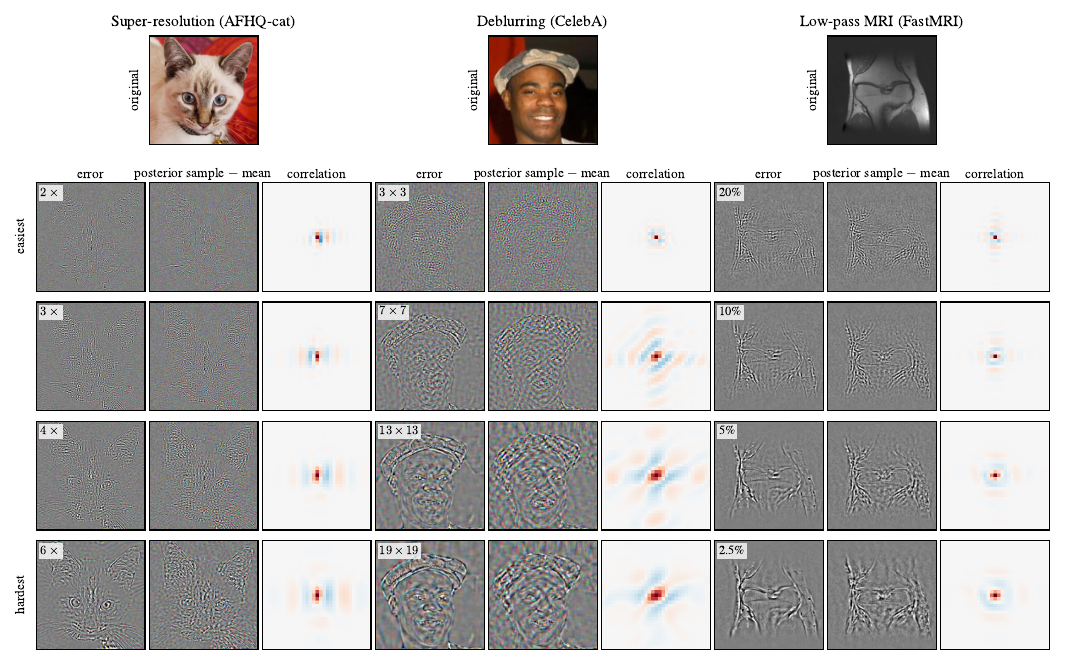}
    \caption{Visualisation of the posterior correlation structure for increasingly coarse measurements. One test image per problem (top), at each difficulty level (rows, easiest at the top). For each problem: the actual error $\xx-\mmu_{\text{post}}$, a posterior sample minus the mean, and the exact posterior correlation between the centre pixel and its neighbours within $\pm16$\,px. This is the covariance column \eqref{eq:cov_probe} computed as described in \Cref{app:conditioning_computation}, and shows how different types of measurements constrain the correlation structure.}
    \label{fig:correlation-maps}
\end{figure*}

\paragraph{Results.}
In all three problems the error's correlations reach further as the problem gets harder and these are matched by the posterior. There is strong agreement for all difficulties of these problems in autocorrelation length (\Cref{fig:correlation-range}), the full autocorrelation profile (\Cref{fig:correlation-profiles}), and the qualitative behaviour (\Cref{fig:correlation-maps}), demonstrating that the mode has indeed learned structure beyond point estimation and calibration.

\section{The noise level $\tau$} \label{app:tau}
To demonstrate the robustness and generalisability of our method, almost all of our results are computed using one configuration with $\tau=0.5$ that works as demonstrated out of the box. As an ablation, this appendix investigates what happens with other choices. We take $N=1$ to $N=100$ samples from the strongest posterior sampler (CFM), and assess the performance of the plug-in posterior at different combinations of $N$ and $\tau$. If $\tau$ is small then the local prior localises tightly around the baseline sample, and so intuitively increasing $N$ and decreasing $\tau$ can be thought of a way to anneal from a mostly plug-in-based posterior, to a mostly sample-based one with just a data consistency correction. 

\begin{figure*}[t]
    \centering
    \includegraphics[width=\linewidth]{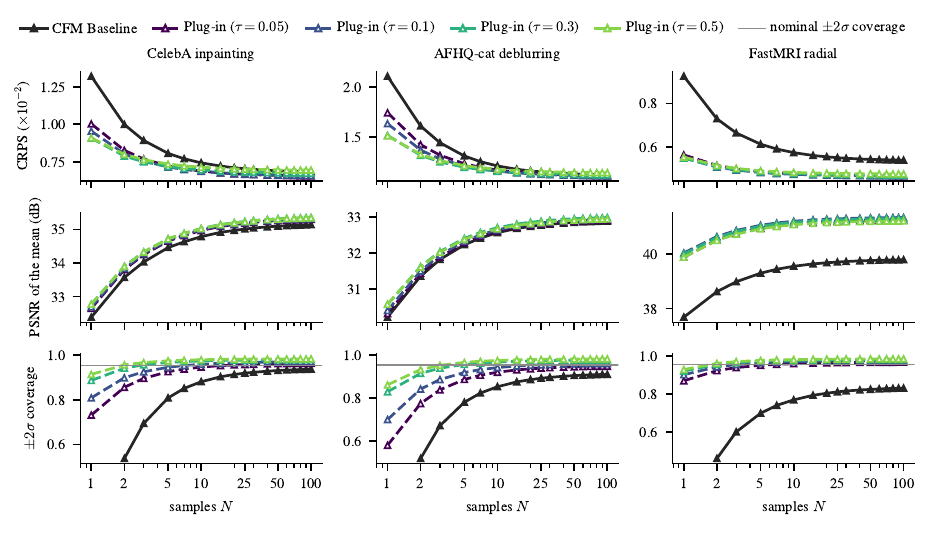}
    \caption{The plug-in posterior performance over the test sets on CFM at different combinations of $N$ and $\tau$, against CFM's own baseline $N$ samples (black), on three problems. Rows: the CRPS (for the samples, as an empirical forecast), the PSNR of the mean, and the $\pm2\sigma$ coverage (grey: nominal). As $\tau$ reduces it's estimates get closer to the baseline, except for MRI, where there is a data consistency gap in the CFM predictions that the plug-in corrects.}
    \label{fig:results-tau}
\end{figure*}

\paragraph{Results.}
Coverage results for every experiment are shown in (\Cref{tab:tau-crps,tab:tau-coverage}), confirm this, with higher $\tau$ generally being the best calibrated choice at $N=1$, moving towards lower $\tau$ when $N=100$. On the other hand accuracy results (\Cref{tab:tau-psnr}) show minimal impact of the choice of $\tau$. Visual results in \Cref{fig:results-tau} show how the plug-in approaches from baseline with decreasing $\tau$. As $\tau$ falls, the plug-in posterior moves steadily towards CFM's own samples, which it reaches in the limit $\tau\to0$, where each component's prior, and this posterior, shrinks to its sample. On every problem and at every $N$, the coverage falls with $\tau$. 

\begin{table*}[t]
\centering
\caption{The noise level $\tau$, with CFM: the CRPS ($\times10^{-2}$) of the plug-in posterior on CFM's first $N$ of 100 samples per test image at each $\tau$, and of those $N$ samples as an empirical forecast (CFM). Averaged over the test images. Bold: the lowest at each $N$.}
\label{tab:tau-crps}
\scriptsize
\setlength{\tabcolsep}{2pt}
\begin{tabular}{llrrrrr@{\hspace{7pt}}rrrrr@{\hspace{7pt}}rrrrr@{\hspace{7pt}}rrrrr}
\toprule
 &  & \multicolumn{5}{c}{$N=1$} & \multicolumn{5}{c}{$N=5$} & \multicolumn{5}{c}{$N=25$} & \multicolumn{5}{c}{$N=100$} \\
\cmidrule(lr){3-7} \cmidrule(lr){8-12} \cmidrule(lr){13-17} \cmidrule(lr){18-22}
 &  &  & \multicolumn{4}{c}{plug-in, $\tau$} &  & \multicolumn{4}{c}{plug-in, $\tau$} &  & \multicolumn{4}{c}{plug-in, $\tau$} &  & \multicolumn{4}{c}{plug-in, $\tau$} \\
\cmidrule(lr){4-7} \cmidrule(lr){9-12} \cmidrule(lr){14-17} \cmidrule(lr){19-22}
Dataset & Problem & CFM & $0.05$ & $0.1$ & $0.3$ & $0.5$ & CFM & $0.05$ & $0.1$ & $0.3$ & $0.5$ & CFM & $0.05$ & $0.1$ & $0.3$ & $0.5$ & CFM & $0.05$ & $0.1$ & $0.3$ & $0.5$ \\
\midrule
CelebA & Inpainting (70\%) & 1.320 & 1.003 & 0.954 & \textbf{0.907} & 0.909 & 0.806 & 0.722 & \textbf{0.715} & 0.718 & 0.735 & 0.704 & \textbf{0.667} & 0.668 & 0.681 & 0.701 & 0.684 & \textbf{0.656} & 0.659 & 0.674 & 0.694 \\
CelebA & Deblurring & 1.668 & 1.361 & 1.282 & \textbf{1.191} & 1.194 & 1.041 & 0.978 & 0.964 & \textbf{0.958} & 0.983 & 0.917 & 0.902 & \textbf{0.901} & 0.912 & 0.942 & 0.894 & \textbf{0.888} & 0.889 & 0.903 & 0.934 \\
CelebA & Super-res.\ $4\times$ & 2.600 & 2.248 & 2.148 & 2.001 & \textbf{1.958} & 1.591 & 1.522 & 1.505 & \textbf{1.491} & 1.506 & 1.395 & \textbf{1.381} & \textbf{1.381} & 1.393 & 1.420 & 1.357 & \textbf{1.354} & 1.357 & 1.374 & 1.403 \\
CelebA & Box inpainting & 0.799 & 0.667 & 0.656 & 0.633 & \textbf{0.621} & 0.508 & \textbf{0.489} & 0.496 & 0.504 & 0.512 & 0.450 & \textbf{0.454} & 0.464 & 0.479 & 0.491 & 0.439 & \textbf{0.448} & 0.459 & 0.474 & 0.487 \\
AFHQ-cat & Inpainting (70\%) & 1.803 & 1.347 & 1.266 & 1.190 & \textbf{1.187} & 1.105 & 0.961 & 0.942 & \textbf{0.933} & 0.943 & 0.965 & 0.883 & \textbf{0.876} & 0.881 & 0.894 & 0.938 & 0.868 & \textbf{0.864} & 0.871 & 0.885 \\
AFHQ-cat & Deblurring & 2.106 & 1.741 & 1.633 & 1.515 & \textbf{1.511} & 1.310 & 1.233 & 1.210 & \textbf{1.197} & 1.213 & 1.150 & 1.131 & \textbf{1.126} & 1.133 & 1.154 & 1.121 & 1.112 & \textbf{1.110} & 1.121 & 1.143 \\
AFHQ-cat & Super-res.\ $4\times$ & 2.864 & 2.464 & 2.339 & 2.174 & \textbf{2.144} & 1.775 & 1.694 & 1.671 & \textbf{1.654} & 1.667 & 1.555 & 1.539 & \textbf{1.537} & 1.548 & 1.570 & 1.514 & \textbf{1.510} & 1.511 & 1.528 & 1.552 \\
AFHQ-cat & Box inpainting & 1.130 & 0.980 & 0.961 & 0.917 & \textbf{0.891} & 0.771 & \textbf{0.747} & 0.750 & 0.749 & \textbf{0.747} & 0.703 & \textbf{0.704} & 0.712 & 0.718 & 0.721 & 0.690 & \textbf{0.696} & 0.705 & 0.713 & 0.717 \\
FastMRI & Cartesian (44\%) & 0.907 & 0.511 & 0.490 & \textbf{0.485} & 0.490 & 0.595 & 0.447 & 0.437 & \textbf{0.436} & 0.442 & 0.532 & 0.435 & \textbf{0.426} & \textbf{0.426} & 0.432 & 0.521 & 0.432 & \textbf{0.425} & \textbf{0.425} & 0.430 \\
FastMRI & Radial (26\%) & 0.926 & 0.562 & 0.548 & \textbf{0.547} & 0.552 & 0.612 & 0.484 & \textbf{0.480} & 0.483 & 0.489 & 0.549 & 0.469 & \textbf{0.467} & 0.471 & 0.476 & 0.537 & 0.466 & \textbf{0.465} & 0.469 & 0.474 \\
FastMRI & Low-pass (20\%) & 0.915 & 0.672 & 0.656 & \textbf{0.648} & 0.649 & 0.610 & 0.552 & \textbf{0.550} & 0.553 & 0.556 & 0.549 & \textbf{0.528} & 0.529 & 0.534 & 0.538 & 0.538 & \textbf{0.524} & 0.525 & 0.530 & 0.534 \\
\bottomrule
\end{tabular}
\end{table*}

\begin{table*}[t]
\centering
\caption{The noise level $\tau$, with CFM: the PSNR (dB) of the mean of the plug-in posterior on CFM's first $N$ of 100 samples per test image at each $\tau$, and of the mean of those $N$ samples (CFM). Averaged over the test images. Bold: the highest at each $N$.}
\label{tab:tau-psnr}
\scriptsize
\setlength{\tabcolsep}{2pt}
\begin{tabular}{llrrrrr@{\hspace{7pt}}rrrrr@{\hspace{7pt}}rrrrr@{\hspace{7pt}}rrrrr}
\toprule
 &  & \multicolumn{5}{c}{$N=1$} & \multicolumn{5}{c}{$N=5$} & \multicolumn{5}{c}{$N=25$} & \multicolumn{5}{c}{$N=100$} \\
\cmidrule(lr){3-7} \cmidrule(lr){8-12} \cmidrule(lr){13-17} \cmidrule(lr){18-22}
 &  &  & \multicolumn{4}{c}{plug-in, $\tau$} &  & \multicolumn{4}{c}{plug-in, $\tau$} &  & \multicolumn{4}{c}{plug-in, $\tau$} &  & \multicolumn{4}{c}{plug-in, $\tau$} \\
\cmidrule(lr){4-7} \cmidrule(lr){9-12} \cmidrule(lr){14-17} \cmidrule(lr){19-22}
Dataset & Problem & CFM & $0.05$ & $0.1$ & $0.3$ & $0.5$ & CFM & $0.05$ & $0.1$ & $0.3$ & $0.5$ & CFM & $0.05$ & $0.1$ & $0.3$ & $0.5$ & CFM & $0.05$ & $0.1$ & $0.3$ & $0.5$ \\
\midrule
CelebA & Inpainting (70\%) & 32.39 & 32.65 & 32.69 & \textbf{32.77} & \textbf{32.77} & 34.46 & 34.65 & 34.68 & \textbf{34.72} & \textbf{34.72} & 35.01 & 35.18 & 35.20 & \textbf{35.24} & 35.23 & 35.14 & 35.30 & 35.32 & \textbf{35.35} & 35.34 \\
CelebA & Deblurring & 31.68 & 31.80 & 31.89 & \textbf{32.08} & 32.06 & 33.65 & 33.70 & 33.74 & \textbf{33.81} & 33.75 & 34.17 & 34.20 & 34.22 & \textbf{34.26} & 34.17 & 34.28 & 34.30 & 34.32 & \textbf{34.35} & 34.26 \\
CelebA & Super-res.\ $4\times$ & 27.05 & \textbf{27.08} & \textbf{27.08} & \textbf{27.08} & \textbf{27.08} & 29.12 & \textbf{29.13} & \textbf{29.13} & 29.12 & 29.12 & 29.65 & \textbf{29.65} & \textbf{29.65} & 29.64 & 29.64 & 29.76 & \textbf{29.76} & \textbf{29.76} & 29.75 & 29.75 \\
CelebA & Box inpainting & 32.19 & \textbf{32.21} & 32.20 & 32.19 & 32.18 & 34.25 & \textbf{34.24} & 34.23 & 34.20 & 34.19 & 34.82 & \textbf{34.80} & 34.77 & 34.75 & 34.73 & 34.92 & \textbf{34.89} & 34.87 & 34.84 & 34.82 \\
AFHQ-cat & Inpainting (70\%) & 30.68 & 31.19 & 31.28 & 31.40 & \textbf{31.41} & 32.68 & 33.11 & 33.18 & 33.27 & \textbf{33.28} & 33.24 & 33.64 & 33.70 & 33.79 & \textbf{33.80} & 33.35 & 33.75 & 33.81 & \textbf{33.90} & \textbf{33.90} \\
AFHQ-cat & Deblurring & 30.21 & 30.31 & 30.40 & 30.56 & \textbf{30.57} & 32.23 & 32.28 & 32.33 & \textbf{32.41} & 32.38 & 32.78 & 32.81 & 32.84 & \textbf{32.89} & 32.85 & 32.89 & 32.92 & 32.95 & \textbf{32.99} & 32.95 \\
AFHQ-cat & Super-res.\ $4\times$ & 27.27 & \textbf{27.30} & \textbf{27.30} & 27.29 & 27.29 & 29.20 & \textbf{29.21} & \textbf{29.21} & 29.20 & 29.20 & 29.73 & \textbf{29.73} & \textbf{29.73} & 29.72 & 29.72 & 29.84 & \textbf{29.84} & 29.83 & 29.83 & 29.82 \\
AFHQ-cat & Box inpainting & 28.73 & \textbf{28.74} & \textbf{28.74} & 28.73 & 28.73 & 30.01 & \textbf{30.01} & 30.00 & 29.99 & 29.99 & 30.30 & \textbf{30.29} & 30.28 & 30.28 & 30.27 & 30.34 & \textbf{30.33} & \textbf{30.33} & 30.32 & 30.31 \\
FastMRI & Cartesian (44\%) & 37.58 & 40.77 & 41.08 & \textbf{41.13} & 41.00 & 39.22 & 41.70 & 41.95 & \textbf{42.01} & 41.90 & 39.66 & 41.91 & 42.15 & \textbf{42.20} & 42.11 & 39.73 & 41.95 & 42.19 & \textbf{42.24} & 42.15 \\
FastMRI & Radial (26\%) & 37.69 & 39.87 & \textbf{40.03} & 39.99 & 39.87 & 39.29 & 40.93 & \textbf{41.03} & 41.00 & 40.90 & 39.70 & 41.18 & \textbf{41.27} & 41.23 & 41.14 & 39.78 & 41.23 & \textbf{41.32} & 41.28 & 41.19 \\
FastMRI & Low-pass (20\%) & 37.15 & 37.31 & \textbf{37.33} & \textbf{37.33} & 37.32 & 38.70 & 38.79 & \textbf{38.81} & \textbf{38.81} & 38.80 & 39.09 & 39.16 & \textbf{39.18} & \textbf{39.18} & 39.17 & 39.17 & 39.23 & \textbf{39.25} & \textbf{39.25} & 39.24 \\
\bottomrule
\end{tabular}
\end{table*}

\begin{table*}[t]
\centering
\caption{The noise level $\tau$, with CFM: the $\pm2\sigma$ coverage of the plug-in posterior on CFM's first $N$ of 100 samples per test image at each $\tau$, and of the mean $\pm$ twice the standard deviation of those $N$ samples (CFM; none for one sample). Averaged over the test images. Bold: the closest to the nominal $0.954$ at each $N$.}
\label{tab:tau-coverage}
\scriptsize
\setlength{\tabcolsep}{2pt}
\begin{tabular}{llrrrrr@{\hspace{7pt}}rrrrr@{\hspace{7pt}}rrrrr@{\hspace{7pt}}rrrrr}
\toprule
 &  & \multicolumn{5}{c}{$N=1$} & \multicolumn{5}{c}{$N=5$} & \multicolumn{5}{c}{$N=25$} & \multicolumn{5}{c}{$N=100$} \\
\cmidrule(lr){3-7} \cmidrule(lr){8-12} \cmidrule(lr){13-17} \cmidrule(lr){18-22}
 &  &  & \multicolumn{4}{c}{plug-in, $\tau$} &  & \multicolumn{4}{c}{plug-in, $\tau$} &  & \multicolumn{4}{c}{plug-in, $\tau$} &  & \multicolumn{4}{c}{plug-in, $\tau$} \\
\cmidrule(lr){4-7} \cmidrule(lr){9-12} \cmidrule(lr){14-17} \cmidrule(lr){19-22}
Dataset & Problem & CFM & $0.05$ & $0.1$ & $0.3$ & $0.5$ & CFM & $0.05$ & $0.1$ & $0.3$ & $0.5$ & CFM & $0.05$ & $0.1$ & $0.3$ & $0.5$ & CFM & $0.05$ & $0.1$ & $0.3$ & $0.5$ \\
\midrule
CelebA & Inpainting (70\%) & -- & 0.731 & 0.808 & 0.886 & \textbf{0.913} & 0.808 & 0.925 & \textbf{0.945} & 0.966 & 0.974 & 0.919 & \textbf{0.957} & 0.966 & 0.977 & 0.981 & 0.936 & \textbf{0.962} & 0.970 & 0.979 & 0.982 \\
CelebA & Deblurring & -- & 0.618 & 0.729 & 0.858 & \textbf{0.900} & 0.780 & 0.891 & 0.922 & \textbf{0.961} & 0.975 & 0.892 & 0.939 & \textbf{0.955} & 0.976 & 0.985 & 0.910 & 0.947 & \textbf{0.960} & 0.979 & 0.987 \\
CelebA & Super-res.\ $4\times$ & -- & 0.531 & 0.641 & 0.791 & \textbf{0.855} & 0.808 & 0.884 & 0.911 & \textbf{0.951} & 0.969 & 0.918 & 0.942 & \textbf{0.954} & 0.973 & 0.983 & 0.935 & \textbf{0.952} & 0.961 & 0.977 & 0.985 \\
CelebA & Box inpainting & -- & 0.880 & 0.899 & 0.923 & \textbf{0.936} & 0.700 & 0.948 & \textbf{0.954} & 0.960 & 0.964 & 0.813 & \textbf{0.960} & 0.963 & 0.966 & 0.968 & 0.833 & \textbf{0.962} & 0.965 & 0.967 & 0.969 \\
AFHQ-cat & Inpainting (70\%) & -- & 0.678 & 0.766 & 0.852 & \textbf{0.874} & 0.807 & 0.911 & 0.933 & \textbf{0.956} & 0.962 & 0.918 & \textbf{0.950} & 0.960 & 0.971 & 0.975 & 0.935 & \textbf{0.957} & 0.965 & 0.974 & 0.977 \\
AFHQ-cat & Deblurring & -- & 0.580 & 0.699 & 0.829 & \textbf{0.861} & 0.780 & 0.886 & 0.919 & \textbf{0.956} & 0.966 & 0.892 & 0.939 & \textbf{0.954} & 0.974 & 0.980 & 0.910 & \textbf{0.948} & \textbf{0.960} & 0.977 & 0.982 \\
AFHQ-cat & Super-res.\ $4\times$ & -- & 0.504 & 0.623 & 0.782 & \textbf{0.831} & 0.799 & 0.875 & 0.905 & \textbf{0.949} & 0.962 & 0.911 & 0.938 & \textbf{0.951} & 0.972 & 0.979 & 0.928 & 0.948 & \textbf{0.959} & 0.976 & 0.982 \\
AFHQ-cat & Box inpainting & -- & 0.875 & 0.890 & 0.911 & \textbf{0.924} & 0.680 & 0.938 & 0.943 & 0.949 & \textbf{0.953} & 0.790 & 0.950 & \textbf{0.953} & 0.956 & 0.958 & 0.808 & 0.952 & \textbf{0.955} & 0.957 & 0.959 \\
FastMRI & Cartesian (44\%) & -- & 0.867 & 0.902 & 0.926 & \textbf{0.937} & 0.711 & 0.945 & \textbf{0.960} & 0.971 & 0.977 & 0.824 & \textbf{0.959} & 0.969 & 0.978 & 0.983 & 0.844 & \textbf{0.961} & 0.971 & 0.979 & 0.984 \\
FastMRI & Radial (26\%) & -- & 0.870 & 0.901 & 0.920 & \textbf{0.929} & 0.699 & \textbf{0.951} & 0.963 & 0.972 & 0.977 & 0.811 & \textbf{0.965} & 0.973 & 0.980 & 0.983 & 0.831 & \textbf{0.967} & 0.975 & 0.981 & 0.985 \\
FastMRI & Low-pass (20\%) & -- & 0.848 & 0.882 & 0.904 & \textbf{0.913} & 0.680 & \textbf{0.949} & 0.960 & 0.969 & 0.972 & 0.791 & \textbf{0.965} & 0.972 & 0.978 & 0.981 & 0.811 & \textbf{0.968} & 0.975 & 0.979 & 0.982 \\
\bottomrule
\end{tabular}
\end{table*}

\flushfloats  
\newcommand{\belowcolumns}[1]{\vskip\dbltextfloatsep\hbox to\columnwidth{#1\hss}\vfill\penalty-10000}
\newcommand{\denoisingfigure}{\begin{minipage}{\textwidth}
    \centering
    \includegraphics[width=\linewidth]{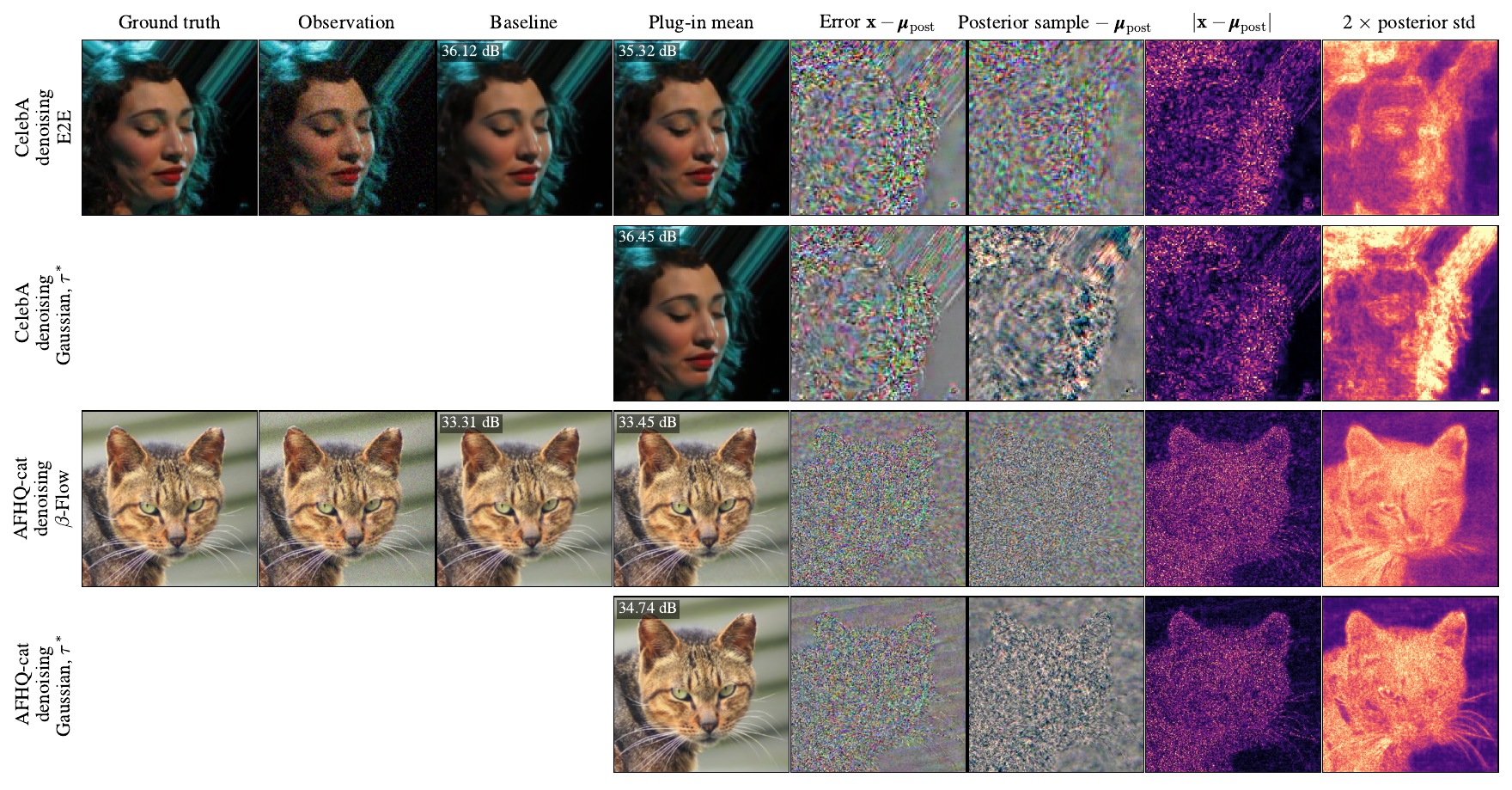}
    \captionsetup{hypcap=false}
    \captionof{figure}{Denoising examples ($\sigma_y=0.1$), with the columns as in \Cref{fig:results-qualitative}: E2E on a CelebA and $\beta$-Flow on an AFHQ-cat test image, and the plug-in posterior built on each ($\tau=0.5$). Below each plug-in estimate we show the estimate produced by the denoising Gaussian directly, which is more accurate and calibrated, but has a subtly different spatial uncertainty structure.}
    \label{fig:results-qualitative-denoising}
\end{minipage}}
\section{Denoising} \label{app:denoising}

In denoising, $\A=I$ and $\yy=\xx+\sigma_y\eps$, here with $\sigma_y=0.1$. The target posterior is therefore $p(\xx\mid\yy)\propto\exp(-\|\xx-\yy\|^2/2\sigma_y^2)\,p(\xx)$ which is \eqref{eq:local_target} with $\mathbf{c}=\yy$ and $\ell=\sigma_y$. 

Assuming without loss of generality the linear schedule $\alpha_t=1-t$, $\sigma_t=t$, this is the denoising distribution $p(\xx\mid\xx_{\tau^\ast})$ at $\tau^\ast=\sigma_y/(1+\sigma_y)$, with $\xx_{\tau^\ast}=(1-\tau^\ast)\yy$. The Gaussian model of \S\ref{sec:hierarchical-prior}, $\mathcal{N}\bigl(\mmu_\lambda(\xx_{\tau^\ast},\tau^\ast),\Sigma_\theta(\xx_{\tau^\ast},\tau^\ast)\bigr)$, therefore approximates the posterior directly. We evaluate this denoising Gaussian as the posterior (Gaussian, $\tau^*$), and we compare it with the plug-in posterior built on each of the eight baselines as in the main paper (\Cref{tab:denoising,fig:results-qualitative-denoising}). 

\begin{table*}[t]
\centering
\caption{Denoising ($\sigma_y=0.1$, \cref{app:denoising}). Top of each block: the denoising Gaussian at the observation, taken as the posterior. Below: each baseline and, after the arrow, the plug-in posterior built on it. Coverage, $\tilde z^2$ and the log-likelihood (nats per pixel-channel) are those of the posterior, and the CRPS ($\times10^{2}$) of a baseline is that of its estimate. Same test images and observations throughout. Bold: the best value in each column (for coverage and $\tilde z^2$, the closest to calibrated).}
\label{tab:denoising}
\footnotesize
\setlength{\tabcolsep}{4pt}
\begin{tabular}{lcccccc}
\toprule
Method & PSNR$\uparrow$ & LPIPS$\downarrow$ & $\pm2\sigma$ (0.954) & $\tilde z^2$ (1) & CRPS$\downarrow$ & Log-lik.$\uparrow$ \\
\midrule
\multicolumn{7}{l}{\emph{CelebA} (100 images, $\tau^\ast=0.091$)} \\
\multicolumn{7}{l}{\quad The denoising Gaussian at the observation, no baseline} \\
Gaussian, $\tau^\ast$ & \textbf{37.30} & 0.017 & 0.956 & 0.93 & \textbf{0.73} & \textbf{3.11} \\
\multicolumn{7}{l}{\quad Baseline $\to$ plug-in posterior ($\tau=0.5$, $N=1$)} \\
DPS & 33.38 $\to$ 35.35 & 0.044 $\to$ 0.022 & 0.932 & 1.16 & 1.55 $\to$ 0.92 & 2.60 \\
$\beta$-Flow & 35.82 $\to$ 35.55 & 0.014 $\to$ \textbf{0.011} & 0.943 & 1.06 & 1.21 $\to$ 0.90 & 2.58 \\
D-Flow & 26.65 $\to$ 26.68 & 0.142 $\to$ 0.142 & 0.479 & 13.33 & 3.83 $\to$ 3.16 & $-$57.12 \\
RAM & 36.71 $\to$ 35.83 & 0.018 $\to$ 0.012 & 0.952 & \textbf{0.97} & 1.08 $\to$ 0.87 & 2.75 \\
RAM-FT & 37.01 $\to$ 35.94 & 0.017 $\to$ 0.012 & \textbf{0.954} & 0.95 & 1.05 $\to$ 0.86 & 2.76 \\
E2E & 37.06 $\to$ 35.95 & 0.018 $\to$ 0.012 & 0.955 & 0.94 & 1.05 $\to$ 0.86 & 2.76 \\
Ensemble & 37.20 $\to$ 36.02 & 0.017 $\to$ 0.012 & 0.957 & 0.92 & 1.03 $\to$ 0.85 & 2.77 \\
CFM & 34.47 $\to$ 35.19 & 0.014 $\to$ 0.013 & 0.934 & 1.14 & 1.41 $\to$ 0.94 & 2.64 \\
\addlinespace
\multicolumn{7}{l}{\emph{AFHQ-cat} (50 images, $\tau^\ast=0.091$)} \\
\multicolumn{7}{l}{\quad The denoising Gaussian at the observation, no baseline} \\
Gaussian, $\tau^\ast$ & \textbf{36.34} & 0.041 & \textbf{0.950} & \textbf{0.98} & \textbf{0.82} & \textbf{2.89} \\
\multicolumn{7}{l}{\quad Baseline $\to$ plug-in posterior ($\tau=0.5$, $N=1$)} \\
DPS & 29.16 $\to$ 34.15 & 0.237 $\to$ 0.083 & 0.893 & 1.52 & 2.60 $\to$ 1.09 & 2.00 \\
$\beta$-Flow & 34.95 $\to$ 34.99 & 0.039 $\to$ \textbf{0.029} & 0.928 & 1.20 & 1.36 $\to$ 0.98 & 2.38 \\
D-Flow & 26.47 $\to$ 26.60 & 0.220 $\to$ 0.215 & 0.491 & 13.16 & 3.85 $\to$ 3.12 & $-$51.15 \\
RAM & 36.14 $\to$ 35.31 & 0.041 $\to$ \textbf{0.029} & 0.940 & 1.06 & 1.18 $\to$ 0.93 & 2.58 \\
RAM-FT & 36.28 $\to$ 35.39 & 0.042 $\to$ \textbf{0.029} & 0.942 & 1.04 & 1.16 $\to$ 0.93 & 2.61 \\
E2E & 36.04 $\to$ 35.25 & 0.043 $\to$ 0.031 & 0.936 & 1.11 & 1.20 $\to$ 0.94 & 2.49 \\
Ensemble & 36.15 $\to$ 35.27 & 0.037 $\to$ 0.030 & 0.937 & 1.11 & 1.18 $\to$ 0.94 & 2.52 \\
CFM & 33.43 $\to$ 34.40 & 0.034 $\to$ 0.031 & 0.911 & 1.33 & 1.61 $\to$ 1.04 & 2.32 \\
\bottomrule
\end{tabular}
\end{table*}

\paragraph{The denoising Gaussian at the observation.}
Taken as the posterior, the denoising Gaussian at $\tau^\ast$ is the most accurate method on both datasets, ahead of every baseline, including E2E, which has the same architecture, and of every plug-in posterior. It is also calibrated, with the lowest CRPS and the highest log-likelihood; only LPIPS favours the plug-in posteriors. Further conditioning on $\yy$  generally costs accuracy and makes it over-confident, though the impact isn't huge for accurate baselines. 

\paragraph{Plug-in posteriors built on a baseline.}
If one applies the plug-in posterior to denoising with a baseline method the performance lags behind using the denoising Gaussian directly, but is still very respectable and in line with the \vadjust{\belowcolumns{\denoisingfigure}}  
other problems covered in the main paper. Notably, the spatial structure captured by additional conditioning tends to be more accurate, which suggests that this analytic conditioning step is enforcing probabilistic consistency at a stricter level than supervised training can capture. For the strongest denoisers (RAM, RAM-FT, E2E and the ensemble), the plug-in mean is less accurate than the baseline, although LPIPS and the CRPS still improve. This is likely because the local prior has the spread of the denoising distribution at $\tau=0.5$, a much higher noise level than that of the observation the baselines work from. On baselines whose estimates are less accurate the plug-in posterior improves, most of all on DPS, whose samples fit the data loosely. These posteriors are also close to calibrated. The one exception is D-Flow, which instead produces an estimate that overfits to the noise and underestimates the remaining uncertainty as a result.

\paragraph{Summary.} 
The choice of method to use on denoising is therefore less clear. For optimal accuracy and calibration the denoising gaussian is better. For optimal spatial correlation structure, the plug in on an accurate baseline is better. A reasonable strategy might therefore be to use the denoising Gaussian to estimate the posterior mean and scale of the uncertainty, and use the plug-in posterior to derive its structure. Though any of the approaches will give strong performance by most metrics.

\flushfloats  
\newcommand{\timingtable}{\begin{minipage}{\textwidth}
    \renewenvironment{table*}[1][]{\captionsetup{type=table,hypcap=false}}{}
    \begin{table*}[t]
\centering
\caption{Mean time per test image ($\pm$ standard error), in seconds, of the single conjugate-gradient solve that gives the plug-in posterior mean from a baseline reconstruction (including the local prior's network evaluation), on an NVIDIA RTX 4090.}
\label{tab:results-timing}
\footnotesize
\setlength{\tabcolsep}{2.5pt}
\begin{tabular}{llcccccccc}
\toprule
Dataset & Problem & DPS & $\beta$-Flow & D-Flow & RAM & RAM-FT & E2E & Ensemble & CFM \\
\midrule
CelebA & Deblurring & 0.130$\pm$0.002 & 0.122$\pm$0.002 & 0.132$\pm$0.002 & 0.151$\pm$0.003 & 0.143$\pm$0.003 & 0.144$\pm$0.003 & 0.178$\pm$0.004 & 0.134$\pm$0.002 \\
CelebA & Inpainting (70\%) & 0.112$\pm$0.002 & 0.105$\pm$0.001 & 0.105$\pm$0.001 & 0.126$\pm$0.002 & 0.120$\pm$0.002 & 0.106$\pm$0.001 & 0.103$\pm$0.001 & 0.103$\pm$0.001 \\
CelebA & Box inpainting & 0.314$\pm$0.005 & 0.324$\pm$0.005 & 0.319$\pm$0.005 & 0.310$\pm$0.009 & 0.327$\pm$0.005 & 0.318$\pm$0.005 & 0.319$\pm$0.005 & 0.318$\pm$0.005 \\
CelebA & Super-res.\ $4\times$ & 0.242$\pm$0.005 & 0.241$\pm$0.005 & 0.237$\pm$0.006 & 0.274$\pm$0.008 & 0.244$\pm$0.005 & 0.243$\pm$0.006 & 0.240$\pm$0.006 & 0.232$\pm$0.005 \\
AFHQ-cat & Deblurring & 0.205$\pm$0.005 & 0.202$\pm$0.004 & 0.209$\pm$0.005 & 0.203$\pm$0.004 & 0.211$\pm$0.005 & 0.214$\pm$0.005 & 0.213$\pm$0.005 & 0.215$\pm$0.004 \\
AFHQ-cat & Inpainting (70\%) & 0.137$\pm$0.003 & 0.155$\pm$0.003 & 0.153$\pm$0.004 & 0.148$\pm$0.003 & 0.141$\pm$0.003 & 0.143$\pm$0.003 & 0.143$\pm$0.003 & 0.141$\pm$0.003 \\
AFHQ-cat & Box inpainting & 0.305$\pm$0.015 & 0.335$\pm$0.017 & 0.297$\pm$0.013 & 0.433$\pm$0.014 & 0.289$\pm$0.014 & 0.308$\pm$0.014 & 0.312$\pm$0.014 & 0.304$\pm$0.015 \\
AFHQ-cat & Super-res.\ $4\times$ & 0.249$\pm$0.009 & 0.266$\pm$0.011 & 0.263$\pm$0.008 & 0.253$\pm$0.008 & 0.260$\pm$0.008 & 0.262$\pm$0.009 & 0.260$\pm$0.008 & 0.271$\pm$0.009 \\
FastMRI & Cartesian (44\%) & 0.053$\pm$0.001 & 0.053$\pm$0.001 & 0.057$\pm$0.001 & 0.067$\pm$0.001 & 0.053$\pm$0.001 & 0.053$\pm$0.001 & 0.053$\pm$0.001 & 0.053$\pm$0.001 \\
FastMRI & Radial (26\%) & 0.044$\pm$0.000 & 0.044$\pm$0.000 & 0.044$\pm$0.000 & 0.041$\pm$0.000 & 0.044$\pm$0.000 & 0.044$\pm$0.000 & 0.044$\pm$0.000 & 0.044$\pm$0.000 \\
FastMRI & Low-pass (20\%) & 0.078$\pm$0.002 & 0.078$\pm$0.002 & 0.078$\pm$0.002 & 0.060$\pm$0.001 & 0.076$\pm$0.001 & 0.100$\pm$0.002 & 0.079$\pm$0.002 & 0.079$\pm$0.002 \\
\bottomrule
\end{tabular}
\end{table*}

\end{minipage}}
\section{Additional results} \label{app:results-full}

\begin{figure*}[p]
    \centering
    \includegraphics[width=\linewidth]{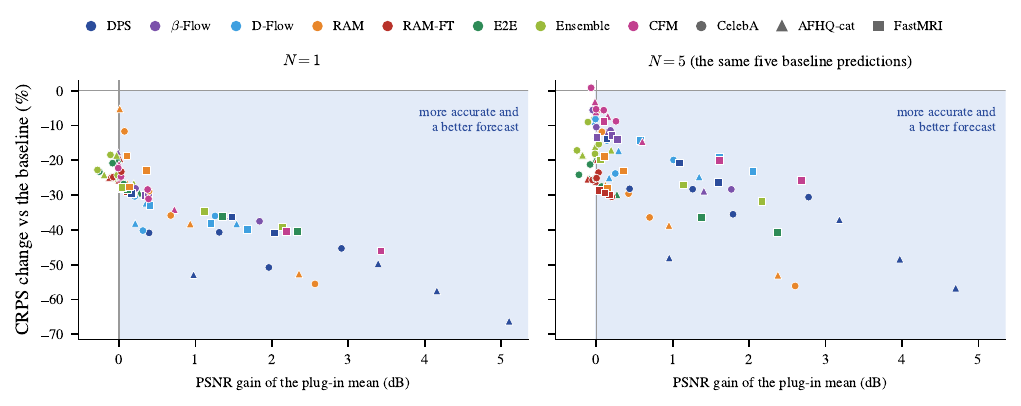}
    \caption{Accuracy against CRPS for every setting (three datasets, their problems and eight baselines). Horizontal: the PSNR gain of the plug-in posterior mean over the baseline. Vertical: the change in CRPS against the baseline's own forecast. The plug-in posterior improves pointwise accuracy in most settings and never degrades it significantly, and is the better probabilistic forecast in every setting with one component, and in all but one with $N=5$.}
    \label{fig:results-overview}

    \vspace{1.5mm}
    \includegraphics[width=\linewidth]{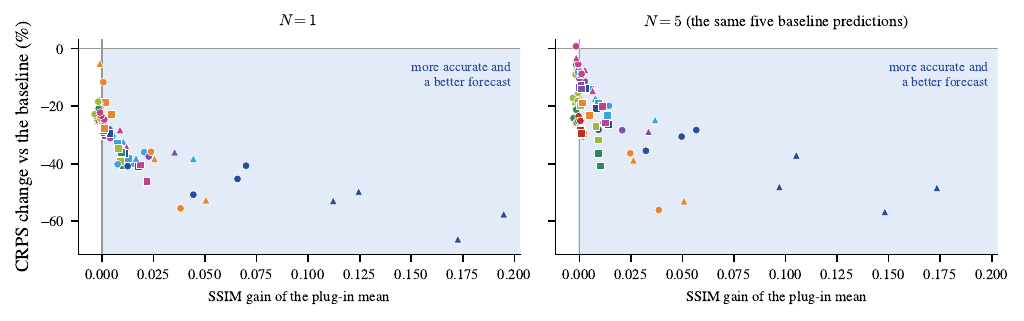}
    \caption{As \Cref{fig:results-overview}, with the SSIM gain of the plug-in posterior mean on the horizontal axis.}
    \label{fig:results-overview-ssim}

    \vspace{1.5mm}
    \includegraphics[width=\linewidth]{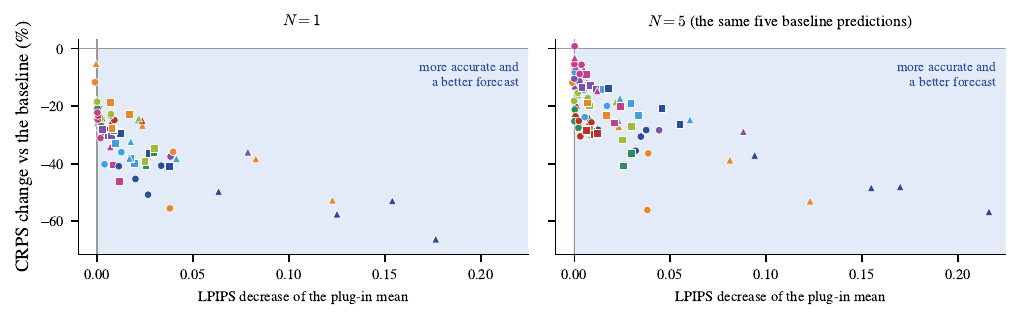}
    \caption{As \Cref{fig:results-overview}, with the LPIPS decrease of the plug-in posterior mean on the horizontal axis (lower LPIPS is better).}
    \label{fig:results-overview-lpips}
\end{figure*}

\begin{figure*}[p]
    \centering
    \includegraphics[width=\linewidth]{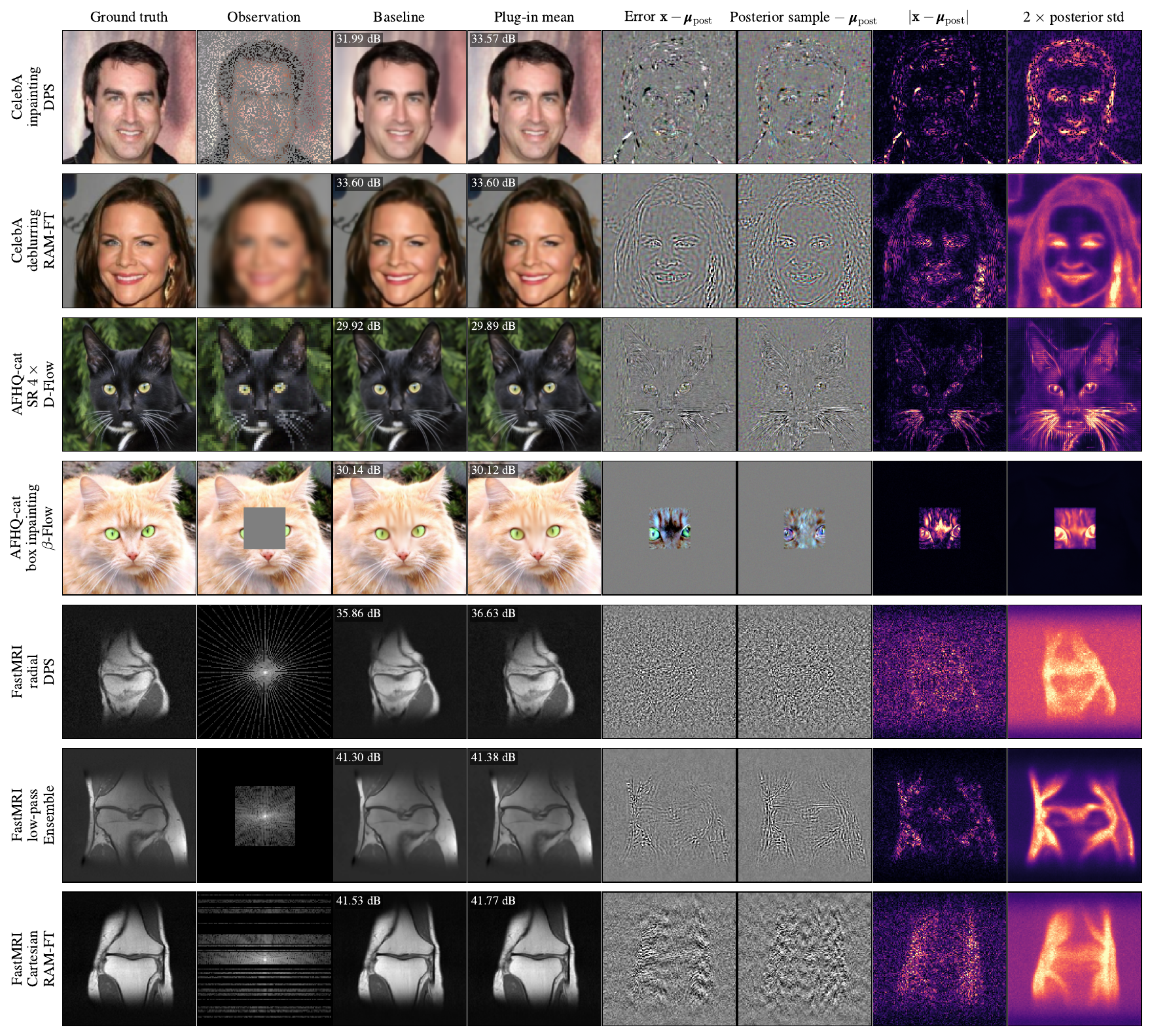}
    \caption{Further test-set examples, with the columns as in \Cref{fig:results-qualitative}.}
    \label{fig:results-qualitative-appendix}
\end{figure*}

\Cref{fig:results-overview,fig:results-overview-ssim,fig:results-overview-lpips} show the accuracy (PSNR, SSIM and LPIPS) and CRPS of every setting visually. \Cref{tab:results-uncertainty} summarises the uncertainty of the plug-in posterior for each dataset and baseline, pooled over the problems, with $N=1$ and $N=5$ components. \Cref{tab:results-full,tab:results-full-mri} give the accuracy of every baseline and plug-in posterior mean with standard errors, and \Cref{tab:results-uncertainty-full,tab:results-uncertainty-full-mri} give the uncertainty metrics for each problem. \Cref{fig:results-qualitative-appendix} shows further examples. 

\begin{figure*}[t]
    \centering
    \includegraphics[width=\linewidth]{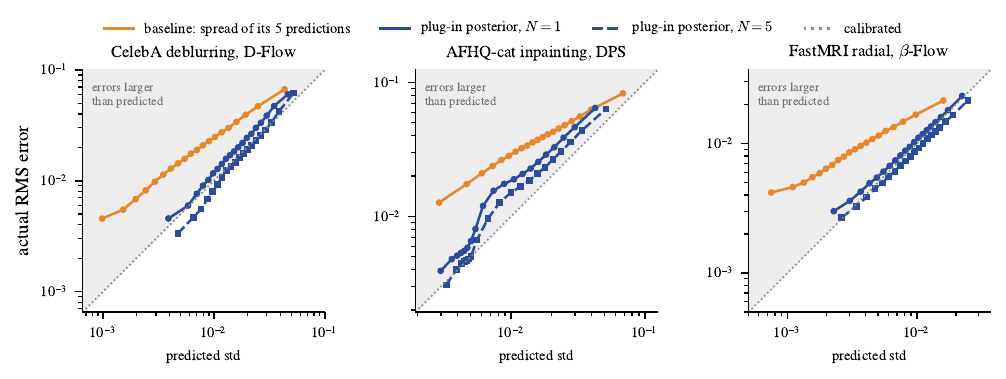}
    \caption{Predicted standard deviation against actual error, for three baselines. For DPS and $\beta$-flow we estimate the spread using 5 samples, for D-flow we use 5 initial seeds. We compare the true root-mean-square error against root-mean-square predicted standard deviation. Orange: the spread of the baseline's five predictions; blue: the plug-in posterior, with one component (solid) and $N=5$ (dashed). The plug-in posterior follows the diagonal well at $N=1$ and even more closely at $N=5$, while the baselines' own spread is too small.}
    \label{fig:results-reliability}
\end{figure*}

\paragraph{Agreement with the actual error.}
The posterior standard deviation indicates where errors occur. \Cref{fig:results-reliability} groups the pixels by their predicted standard deviation and compares, within each group, the root-mean-square of the actual error with that prediction. The spread of the baselines’ own predictions greatly underestimates the error and the plug-in posterior with just one component brings the prediction close to the actual error. With $N=5$ this calibration improves further still.
\vadjust{\belowcolumns{\begin{minipage}{\textwidth}
    \renewenvironment{table*}[1][]{\captionsetup{type=table,hypcap=false}}{}
    \begin{table*}[t]
\centering
\caption{Mean time per test image ($\pm$ standard error), in seconds, of the single conjugate-gradient solve that gives the plug-in posterior mean from a baseline reconstruction (including the local prior's network evaluation), on an NVIDIA RTX 4090.}
\label{tab:results-timing}
\footnotesize
\setlength{\tabcolsep}{2.5pt}
\begin{tabular}{llcccccccc}
\toprule
Dataset & Problem & DPS & $\beta$-Flow & D-Flow & RAM & RAM-FT & E2E & Ensemble & CFM \\
\midrule
CelebA & Deblurring & 0.130$\pm$0.002 & 0.122$\pm$0.002 & 0.132$\pm$0.002 & 0.151$\pm$0.003 & 0.143$\pm$0.003 & 0.144$\pm$0.003 & 0.178$\pm$0.004 & 0.134$\pm$0.002 \\
CelebA & Inpainting (70\%) & 0.112$\pm$0.002 & 0.105$\pm$0.001 & 0.105$\pm$0.001 & 0.126$\pm$0.002 & 0.120$\pm$0.002 & 0.106$\pm$0.001 & 0.103$\pm$0.001 & 0.103$\pm$0.001 \\
CelebA & Box inpainting & 0.314$\pm$0.005 & 0.324$\pm$0.005 & 0.319$\pm$0.005 & 0.310$\pm$0.009 & 0.327$\pm$0.005 & 0.318$\pm$0.005 & 0.319$\pm$0.005 & 0.318$\pm$0.005 \\
CelebA & Super-res.\ $4\times$ & 0.242$\pm$0.005 & 0.241$\pm$0.005 & 0.237$\pm$0.006 & 0.274$\pm$0.008 & 0.244$\pm$0.005 & 0.243$\pm$0.006 & 0.240$\pm$0.006 & 0.232$\pm$0.005 \\
AFHQ-cat & Deblurring & 0.205$\pm$0.005 & 0.202$\pm$0.004 & 0.209$\pm$0.005 & 0.203$\pm$0.004 & 0.211$\pm$0.005 & 0.214$\pm$0.005 & 0.213$\pm$0.005 & 0.215$\pm$0.004 \\
AFHQ-cat & Inpainting (70\%) & 0.137$\pm$0.003 & 0.155$\pm$0.003 & 0.153$\pm$0.004 & 0.148$\pm$0.003 & 0.141$\pm$0.003 & 0.143$\pm$0.003 & 0.143$\pm$0.003 & 0.141$\pm$0.003 \\
AFHQ-cat & Box inpainting & 0.305$\pm$0.015 & 0.335$\pm$0.017 & 0.297$\pm$0.013 & 0.433$\pm$0.014 & 0.289$\pm$0.014 & 0.308$\pm$0.014 & 0.312$\pm$0.014 & 0.304$\pm$0.015 \\
AFHQ-cat & Super-res.\ $4\times$ & 0.249$\pm$0.009 & 0.266$\pm$0.011 & 0.263$\pm$0.008 & 0.253$\pm$0.008 & 0.260$\pm$0.008 & 0.262$\pm$0.009 & 0.260$\pm$0.008 & 0.271$\pm$0.009 \\
FastMRI & Cartesian (44\%) & 0.053$\pm$0.001 & 0.053$\pm$0.001 & 0.057$\pm$0.001 & 0.067$\pm$0.001 & 0.053$\pm$0.001 & 0.053$\pm$0.001 & 0.053$\pm$0.001 & 0.053$\pm$0.001 \\
FastMRI & Radial (26\%) & 0.044$\pm$0.000 & 0.044$\pm$0.000 & 0.044$\pm$0.000 & 0.041$\pm$0.000 & 0.044$\pm$0.000 & 0.044$\pm$0.000 & 0.044$\pm$0.000 & 0.044$\pm$0.000 \\
FastMRI & Low-pass (20\%) & 0.078$\pm$0.002 & 0.078$\pm$0.002 & 0.078$\pm$0.002 & 0.060$\pm$0.001 & 0.076$\pm$0.001 & 0.100$\pm$0.002 & 0.079$\pm$0.002 & 0.079$\pm$0.002 \\
\bottomrule
\end{tabular}
\end{table*}

\end{minipage}}}

\paragraph{Mixtures of baseline samples.}
\Cref{tab:results-mixture-full,tab:results-mixture-full-mri} compare $N=1$ and $N=5$ on every problem and baseline; at $N=5$ the baseline is the average of its five estimates. For the samplers, averaging the component means smooths the mixture mean, so its LPIPS almost always rises even as its PSNR improves. The spread between the components raises coverage, lowers $\tilde z^2$ and lowers the CRPS in every setting. Where the posterior is already close to calibrated at $N=1$ (RAM-FT, E2E and the ensemble on FastMRI), the mixture is at most slightly conservative. 
\paragraph{Timing.}
\Cref{tab:results-timing} gives the mean time per test image, with its standard error, of computing the plug-in posterior mean for every problem and baseline. On average this takes $0.20$\,s on CelebA\, $0.23$,s on AFHQ-cat and $0.06$\,s on FastMRI.

\begin{table*}[t]
\centering
\caption{Uncertainty of the plug-in posterior with one component and with $N=5$ (\cref{eq:post_discrete}), pooled over each dataset's problems ($\tau=0.5$). A calibrated posterior has coverage 0.683 / 0.954 at $\pm1\sigma$ / $\pm2\sigma$ and $\tilde z^2=1$. CRPS per pixel-channel ($\times10^{2}$, images in $[0,1]$) of the baseline, whose $N$ estimates are taken as an empirical forecast (for $N=1$, its mean absolute error), and of the plug-in posterior. Log-likelihood of the ground truth in nats per pixel-channel, under the full posterior and under the decorrelated Gaussian with the same pixelwise variances (for $N>1$, the mixture of the components' decorrelated Gaussians). Bold: the better of $N=1$ and $N=5$ (for coverage and $\tilde z^2$, the closer to calibrated). Definitions in \cref{app:metrics}; per-problem values in \cref{tab:results-uncertainty-full,tab:results-uncertainty-full-mri,tab:results-mixture-full,tab:results-mixture-full-mri}.}
\label{tab:results-uncertainty}
\footnotesize
\setlength{\tabcolsep}{3.2pt}
\begin{tabular}{llrrrrrrrrrrrrrr}
\toprule
 & & \multicolumn{2}{c}{$\pm1\sigma$ (0.683)} & \multicolumn{2}{c}{$\pm2\sigma$ (0.954)} & \multicolumn{2}{c}{$\tilde z^2$ (1)} & \multicolumn{2}{c}{Baseline CRPS$\downarrow$} & \multicolumn{2}{c}{Plug-in CRPS$\downarrow$} & \multicolumn{2}{c}{Log-lik.$\uparrow$} & \multicolumn{2}{c}{Decorr.\ log-lik.$\uparrow$} \\
\cmidrule(lr){3-4} \cmidrule(lr){5-6} \cmidrule(lr){7-8} \cmidrule(lr){9-10} \cmidrule(lr){11-12} \cmidrule(lr){13-14} \cmidrule(lr){15-16}
Dataset & Method & $N{=}1$ & $5$ & $N{=}1$ & $5$ & $N{=}1$ & $5$ & $N{=}1$ & $5$ & $N{=}1$ & $5$ & $N{=}1$ & $5$ & $N{=}1$ & $5$ \\
\midrule
CelebA & DPS & 0.623 & \textbf{0.738} & 0.871 & \textbf{0.950} & 1.99 & \textbf{0.89} & 2.31 & \textbf{1.49} & 1.29 & \textbf{1.04} & 2.41 & \textbf{2.69} & 1.59 & \textbf{1.94} \\
 & $\beta$-Flow & 0.643 & \textbf{0.703} & 0.895 & \textbf{0.936} & 1.65 & \textbf{1.16} & 1.49 & \textbf{1.14} & 1.07 & \textbf{0.97} & 2.72 & \textbf{2.79} & 2.10 & \textbf{2.20} \\
 & D-Flow & \textbf{0.674} & 0.750 & 0.912 & \textbf{0.960} & 1.38 & \textbf{0.87} & 1.55 & \textbf{1.09} & 1.07 & \textbf{0.93} & 2.77 & \textbf{2.85} & 2.18 & \textbf{2.28} \\
 & RAM & 0.624 & \textbf{0.639} & 0.871 & \textbf{0.885} & 2.55 & \textbf{2.17} & 2.41 & 2.41 & 1.66 & \textbf{1.64} & 2.73 & \textbf{2.81} & 1.32 & \textbf{1.57} \\
 & RAM-FT & \textbf{0.683} & 0.697 & 0.919 & \textbf{0.930} & 1.29 & \textbf{1.17} & 1.32 & 1.32 & 0.99 & \textbf{0.98} & 2.89 & \textbf{2.94} & 2.27 & \textbf{2.32} \\
 & E2E & \textbf{0.703} & 0.716 & 0.933 & \textbf{0.943} & 1.14 & \textbf{1.03} & 1.18 & 1.18 & 0.90 & \textbf{0.89} & 2.92 & \textbf{2.96} & 2.36 & \textbf{2.40} \\
 & Ensemble & \textbf{0.714} & 0.731 & 0.936 & \textbf{0.949} & 1.08 & \textbf{0.95} & 1.15 & \textbf{1.04} & 0.88 & \textbf{0.87} & 2.93 & \textbf{2.97} & 2.38 & \textbf{2.42} \\
 & CFM & \textbf{0.657} & 0.777 & 0.901 & \textbf{0.970} & 1.51 & \textbf{0.76} & 1.60 & \textbf{0.99} & 1.17 & \textbf{0.93} & 2.80 & \textbf{2.87} & 2.11 & \textbf{2.20} \\
\addlinespace
AFHQ-cat & DPS & 0.582 & \textbf{0.661} & 0.840 & \textbf{0.905} & 2.68 & \textbf{1.28} & 3.54 & \textbf{2.53} & 1.53 & \textbf{1.32} & 2.03 & \textbf{2.27} & 0.60 & \textbf{1.19} \\
 & $\beta$-Flow & 0.628 & \textbf{0.680} & 0.886 & \textbf{0.925} & 1.80 & \textbf{1.24} & 1.74 & \textbf{1.37} & 1.26 & \textbf{1.15} & 2.45 & \textbf{2.51} & 1.63 & \textbf{1.78} \\
 & D-Flow & 0.633 & \textbf{0.708} & 0.885 & \textbf{0.942} & 1.74 & \textbf{1.07} & 1.97 & \textbf{1.42} & 1.33 & \textbf{1.16} & 2.33 & \textbf{2.39} & 1.61 & \textbf{1.71} \\
 & RAM & 0.617 & \textbf{0.627} & 0.869 & \textbf{0.879} & 2.55 & \textbf{2.34} & 2.67 & 2.67 & 1.94 & \textbf{1.93} & 2.05 & \textbf{2.17} & -9.76 & \textbf{-7.10} \\
 & RAM-FT & 0.667 & \textbf{0.676} & 0.910 & \textbf{0.918} & 1.56 & \textbf{1.38} & 1.56 & 1.56 & 1.17 & 1.17 & 2.67 & \textbf{2.69} & 1.98 & \textbf{2.01} \\
 & E2E & 0.664 & \textbf{0.674} & 0.910 & \textbf{0.919} & 1.42 & \textbf{1.32} & 1.52 & 1.52 & 1.14 & 1.14 & 2.55 & \textbf{2.68} & 1.92 & \textbf{2.02} \\
 & Ensemble & \textbf{0.677} & 0.699 & 0.917 & \textbf{0.936} & 1.33 & \textbf{1.10} & 1.44 & \textbf{1.27} & 1.10 & \textbf{1.08} & 2.57 & \textbf{2.70} & 1.95 & \textbf{2.05} \\
 & CFM & 0.611 & \textbf{0.746} & 0.873 & \textbf{0.961} & 1.90 & \textbf{0.89} & 1.98 & \textbf{1.24} & 1.43 & \textbf{1.14} & 2.40 & \textbf{2.45} & 1.66 & \textbf{1.72} \\
\addlinespace
FastMRI & DPS & \textbf{0.689} & 0.753 & \textbf{0.944} & 0.973 & \textbf{1.05} & 0.77 & 0.81 & \textbf{0.60} & 0.52 & \textbf{0.48} & 2.96 & 2.96 & 2.77 & \textbf{2.78} \\
 & $\beta$-Flow & \textbf{0.659} & 0.730 & 0.931 & \textbf{0.966} & 1.19 & \textbf{0.85} & 0.75 & \textbf{0.57} & 0.53 & \textbf{0.49} & 2.87 & \textbf{2.88} & 2.70 & \textbf{2.71} \\
 & D-Flow & \textbf{0.650} & 0.757 & 0.925 & \textbf{0.975} & \textbf{1.23} & 0.76 & 0.86 & \textbf{0.60} & 0.54 & \textbf{0.49} & 2.85 & \textbf{2.88} & 2.66 & \textbf{2.70} \\
 & RAM & 0.441 & \textbf{0.446} & 0.705 & \textbf{0.713} & 6.15 & \textbf{5.71} & 1.40 & 1.40 & 1.09 & \textbf{1.08} & 1.79 & \textbf{1.89} & -0.67 & \textbf{-0.40} \\
 & RAM-FT & \textbf{0.692} & 0.702 & 0.948 & \textbf{0.956} & \textbf{1.02} & 0.96 & 0.70 & 0.70 & 0.50 & \textbf{0.49} & 2.97 & 2.97 & 2.79 & 2.79 \\
 & E2E & \textbf{0.712} & 0.720 & \textbf{0.956} & 0.963 & \textbf{0.95} & 0.89 & 0.74 & 0.74 & 0.48 & 0.48 & 2.99 & 2.99 & 2.82 & \textbf{2.83} \\
 & Ensemble & \textbf{0.723} & 0.735 & \textbf{0.959} & 0.967 & \textbf{0.90} & 0.84 & 0.71 & \textbf{0.64} & 0.47 & 0.47 & 3.00 & 3.00 & 2.84 & 2.84 \\
 & CFM & \textbf{0.656} & 0.758 & 0.926 & \textbf{0.975} & \textbf{1.22} & 0.75 & 0.92 & \textbf{0.61} & 0.56 & \textbf{0.50} & 2.88 & \textbf{2.91} & 2.68 & \textbf{2.71} \\
\addlinespace
\bottomrule
\end{tabular}
\end{table*}

\begin{table*}[p]
\centering
\caption{Accuracy of each baseline and of the plug-in posterior mean on top of it on the natural images (mean $\pm$ standard error over the test images; $\tau=0.5$, $N=1$; FastMRI in \cref{tab:results-full-mri}). ``Impr.'' is the fraction of images whose PSNR the plug-in posterior improves. Arrows: higher ($\uparrow$) or lower ($\downarrow$) is better. Bold: the better of the baseline and the plug-in posterior mean. ``IID prior'' is the PSNR of the posterior mean when the local prior's correlations are removed, keeping its pixelwise variances (\cref{sec:results-uncertainty}).}
\label{tab:results-full}
\scriptsize
\setlength{\tabcolsep}{4pt}
\begin{tabular}{lllrrrrrrrr}
\toprule
 & & & \multicolumn{3}{c}{Baseline} & \multicolumn{3}{c}{Plug-in posterior mean} & & IID prior \\
\cmidrule(lr){4-6} \cmidrule(lr){7-9} \cmidrule(lr){11-11}
Dataset & Problem & Method & PSNR$\uparrow$ & SSIM$\uparrow$ & LPIPS$\downarrow$ & PSNR$\uparrow$ & SSIM$\uparrow$ & LPIPS$\downarrow$ & Impr.$\uparrow$ & PSNR$\uparrow$ \\
\midrule
CelebA & Deblurring & DPS & 27.89$\pm$0.27 & 0.833$\pm$0.007 & 0.092$\pm$0.007 & \textbf{30.80}$\pm$0.25 & \textbf{0.898}$\pm$0.005 & \textbf{0.072}$\pm$0.007 & 100\% & 29.97$\pm$0.25 \\
 &  & $\beta$-Flow & 31.24$\pm$0.23 & 0.918$\pm$0.003 & 0.121$\pm$0.005 & \textbf{33.08}$\pm$0.23 & \textbf{0.941}$\pm$0.002 & \textbf{0.082}$\pm$0.004 & 100\% & 32.37$\pm$0.22 \\
 &  & D-Flow & 31.72$\pm$0.22 & 0.918$\pm$0.002 & 0.060$\pm$0.003 & \textbf{32.98}$\pm$0.22 & \textbf{0.938}$\pm$0.002 & \textbf{0.047}$\pm$0.002 & 100\% & 32.47$\pm$0.22 \\
 &  & RAM & 32.73$\pm$0.20 & 0.937$\pm$0.002 & 0.076$\pm$0.003 & \textbf{33.12}$\pm$0.20 & \textbf{0.939}$\pm$0.002 & \textbf{0.067}$\pm$0.003 & 98\% & 32.76$\pm$0.19 \\
 &  & RAM-FT & \textbf{33.98}$\pm$0.21 & \textbf{0.950}$\pm$0.002 & 0.065$\pm$0.003 & 33.91$\pm$0.20 & 0.948$\pm$0.002 & \textbf{0.056}$\pm$0.002 & 28\% & 33.71$\pm$0.20 \\
 &  & E2E & \textbf{34.51}$\pm$0.22 & \textbf{0.954}$\pm$0.002 & 0.054$\pm$0.002 & 34.26$\pm$0.21 & 0.951$\pm$0.001 & \textbf{0.047}$\pm$0.002 & 1\% & 34.14$\pm$0.20 \\
 &  & Ensemble & \textbf{34.56}$\pm$0.22 & \textbf{0.955}$\pm$0.002 & 0.055$\pm$0.002 & 34.28$\pm$0.21 & 0.951$\pm$0.002 & \textbf{0.048}$\pm$0.002 & 1\% & 34.17$\pm$0.21 \\
 &  & CFM & 31.68$\pm$0.22 & 0.923$\pm$0.002 & 0.026$\pm$0.001 & \textbf{32.06}$\pm$0.22 & \textbf{0.927}$\pm$0.002 & \textbf{0.025}$\pm$0.001 & 100\% & 31.78$\pm$0.22 \\
\addlinespace
CelebA & Inpainting (70\%) & DPS & 30.87$\pm$0.31 & 0.907$\pm$0.005 & 0.048$\pm$0.003 & \textbf{32.83}$\pm$0.27 & \textbf{0.952}$\pm$0.002 & \textbf{0.021}$\pm$0.001 & 100\% & 31.19$\pm$0.30 \\
 &  & $\beta$-Flow & 32.96$\pm$0.23 & 0.949$\pm$0.002 & 0.021$\pm$0.001 & \textbf{33.18}$\pm$0.24 & \textbf{0.953}$\pm$0.002 & \textbf{0.019}$\pm$0.001 & 100\% & 32.94$\pm$0.23 \\
 &  & D-Flow & 34.03$\pm$0.28 & 0.956$\pm$0.002 & 0.019$\pm$0.001 & \textbf{34.24}$\pm$0.29 & \textbf{0.961}$\pm$0.002 & \textbf{0.015}$\pm$0.001 & 99\% & 34.10$\pm$0.28 \\
 &  & RAM & 30.49$\pm$0.19 & 0.917$\pm$0.002 & 0.063$\pm$0.002 & \textbf{33.05}$\pm$0.24 & \textbf{0.956}$\pm$0.001 & \textbf{0.025}$\pm$0.001 & 100\% & 30.94$\pm$0.19 \\
 &  & RAM-FT & 34.50$\pm$0.24 & 0.963$\pm$0.001 & 0.024$\pm$0.001 & \textbf{34.70}$\pm$0.24 & \textbf{0.965}$\pm$0.001 & \textbf{0.021}$\pm$0.001 & 97\% & 34.55$\pm$0.24 \\
 &  & E2E & 35.28$\pm$0.25 & 0.968$\pm$0.001 & 0.020$\pm$0.001 & \textbf{35.34}$\pm$0.25 & 0.968$\pm$0.001 & \textbf{0.018}$\pm$0.001 & 80\% & 35.29$\pm$0.25 \\
 &  & Ensemble & 35.41$\pm$0.26 & \textbf{0.970}$\pm$0.001 & 0.020$\pm$0.001 & \textbf{35.44}$\pm$0.25 & 0.969$\pm$0.001 & \textbf{0.018}$\pm$0.001 & 57\% & 35.38$\pm$0.25 \\
 &  & CFM & 32.39$\pm$0.26 & 0.946$\pm$0.002 & 0.016$\pm$0.001 & \textbf{32.77}$\pm$0.26 & \textbf{0.950}$\pm$0.002 & \textbf{0.014}$\pm$0.001 & 100\% & 32.47$\pm$0.26 \\
\addlinespace
CelebA & Box inpainting & DPS & 30.35$\pm$0.36 & 0.944$\pm$0.002 & 0.031$\pm$0.002 & \textbf{30.74}$\pm$0.37 & \textbf{0.956}$\pm$0.002 & \textbf{0.020}$\pm$0.002 & 100\% & 30.57$\pm$0.37 \\
 &  & $\beta$-Flow & \textbf{32.32}$\pm$0.35 & \textbf{0.965}$\pm$0.001 & 0.018$\pm$0.001 & 32.30$\pm$0.34 & 0.964$\pm$0.001 & 0.018$\pm$0.001 & 30\% & 32.25$\pm$0.34 \\
 &  & D-Flow & 32.56$\pm$0.32 & 0.959$\pm$0.001 & 0.020$\pm$0.001 & \textbf{32.87}$\pm$0.33 & \textbf{0.967}$\pm$0.001 & \textbf{0.016}$\pm$0.001 & 100\% & 32.79$\pm$0.33 \\
 &  & RAM & 19.89$\pm$0.17 & 0.894$\pm$0.001 & \textbf{0.094}$\pm$0.002 & \textbf{19.96}$\pm$0.18 & 0.894$\pm$0.001 & 0.095$\pm$0.002 & 100\% & 19.89$\pm$0.17 \\
 &  & RAM-FT & 32.24$\pm$0.29 & 0.962$\pm$0.001 & 0.033$\pm$0.002 & \textbf{32.27}$\pm$0.29 & 0.962$\pm$0.001 & \textbf{0.032}$\pm$0.002 & 70\% & 32.17$\pm$0.29 \\
 &  & E2E & \textbf{35.08}$\pm$0.30 & \textbf{0.977}$\pm$0.001 & 0.017$\pm$0.001 & 34.99$\pm$0.30 & 0.975$\pm$0.001 & 0.017$\pm$0.001 & 8\% & 34.88$\pm$0.29 \\
 &  & Ensemble & \textbf{35.31}$\pm$0.30 & \textbf{0.978}$\pm$0.001 & 0.017$\pm$0.001 & 35.20$\pm$0.29 & 0.976$\pm$0.001 & 0.017$\pm$0.001 & 1\% & 35.08$\pm$0.28 \\
 &  & CFM & \textbf{32.19}$\pm$0.30 & \textbf{0.965}$\pm$0.001 & 0.015$\pm$0.001 & 32.18$\pm$0.30 & 0.964$\pm$0.001 & \textbf{0.014}$\pm$0.001 & 39\% & 32.10$\pm$0.29 \\
\addlinespace
CelebA & Super-res.\ $4\times$ & DPS & 25.33$\pm$0.27 & 0.769$\pm$0.008 & 0.109$\pm$0.006 & \textbf{26.64}$\pm$0.23 & \textbf{0.839}$\pm$0.004 & \textbf{0.075}$\pm$0.003 & 100\% & 25.61$\pm$0.26 \\
 &  & $\beta$-Flow & 28.31$\pm$0.23 & 0.879$\pm$0.003 & 0.084$\pm$0.004 & 28.31$\pm$0.23 & \textbf{0.880}$\pm$0.003 & 0.084$\pm$0.004 & 77\% & 28.31$\pm$0.23 \\
 &  & D-Flow & 27.61$\pm$0.27 & 0.865$\pm$0.004 & 0.065$\pm$0.003 & 27.61$\pm$0.27 & 0.865$\pm$0.004 & 0.065$\pm$0.003 & 37\% & 27.61$\pm$0.27 \\
 &  & RAM & 26.10$\pm$0.20 & 0.827$\pm$0.004 & 0.185$\pm$0.004 & \textbf{26.78}$\pm$0.22 & \textbf{0.851}$\pm$0.003 & \textbf{0.145}$\pm$0.004 & 99\% & 26.27$\pm$0.20 \\
 &  & RAM-FT & 28.86$\pm$0.22 & 0.887$\pm$0.003 & 0.107$\pm$0.004 & 28.86$\pm$0.22 & 0.887$\pm$0.003 & \textbf{0.105}$\pm$0.004 & 49\% & 28.87$\pm$0.22 \\
 &  & E2E & 29.81$\pm$0.23 & \textbf{0.904}$\pm$0.003 & 0.088$\pm$0.003 & 29.81$\pm$0.23 & 0.903$\pm$0.003 & 0.088$\pm$0.003 & 40\% & 29.81$\pm$0.23 \\
 &  & Ensemble & \textbf{29.97}$\pm$0.24 & \textbf{0.907}$\pm$0.003 & 0.089$\pm$0.003 & 29.95$\pm$0.23 & 0.906$\pm$0.003 & 0.089$\pm$0.003 & 13\% & 29.96$\pm$0.24 \\
 &  & CFM & 27.05$\pm$0.23 & 0.846$\pm$0.004 & 0.052$\pm$0.002 & \textbf{27.08}$\pm$0.23 & \textbf{0.847}$\pm$0.004 & 0.052$\pm$0.002 & 84\% & 27.06$\pm$0.23 \\
\addlinespace
AFHQ-cat & Deblurring & DPS & 27.71$\pm$0.34 & 0.753$\pm$0.011 & 0.185$\pm$0.010 & \textbf{31.10}$\pm$0.36 & \textbf{0.878}$\pm$0.007 & \textbf{0.122}$\pm$0.008 & 100\% & 30.38$\pm$0.35 \\
 &  & $\beta$-Flow & 30.96$\pm$0.37 & 0.867$\pm$0.007 & 0.269$\pm$0.011 & \textbf{32.41}$\pm$0.37 & \textbf{0.902}$\pm$0.005 & \textbf{0.190}$\pm$0.009 & 100\% & 31.73$\pm$0.37 \\
 &  & D-Flow & 30.50$\pm$0.34 & 0.853$\pm$0.007 & 0.186$\pm$0.007 & \textbf{32.04}$\pm$0.36 & \textbf{0.897}$\pm$0.005 & \textbf{0.145}$\pm$0.007 & 100\% & 31.47$\pm$0.35 \\
 &  & RAM & 32.30$\pm$0.36 & 0.901$\pm$0.004 & 0.185$\pm$0.008 & \textbf{32.41}$\pm$0.35 & \textbf{0.902}$\pm$0.004 & \textbf{0.162}$\pm$0.007 & 84\% & 32.12$\pm$0.34 \\
 &  & RAM-FT & \textbf{32.98}$\pm$0.37 & \textbf{0.913}$\pm$0.004 & 0.169$\pm$0.008 & 32.86$\pm$0.36 & 0.912$\pm$0.004 & \textbf{0.145}$\pm$0.007 & 12\% & 32.70$\pm$0.35 \\
 &  & E2E & \textbf{32.91}$\pm$0.37 & \textbf{0.913}$\pm$0.004 & 0.159$\pm$0.007 & 32.80$\pm$0.36 & 0.911$\pm$0.004 & \textbf{0.138}$\pm$0.007 & 12\% & 32.64$\pm$0.35 \\
 &  & Ensemble & \textbf{33.20}$\pm$0.38 & \textbf{0.916}$\pm$0.004 & 0.163$\pm$0.008 & 33.00$\pm$0.36 & 0.914$\pm$0.004 & \textbf{0.141}$\pm$0.007 & 2\% & 32.87$\pm$0.35 \\
 &  & CFM & 30.21$\pm$0.36 & 0.859$\pm$0.006 & 0.061$\pm$0.003 & \textbf{30.57}$\pm$0.35 & \textbf{0.867}$\pm$0.006 & \textbf{0.058}$\pm$0.003 & 100\% & 30.30$\pm$0.35 \\
\addlinespace
AFHQ-cat & Inpainting (70\%) & DPS & 27.44$\pm$0.37 & 0.749$\pm$0.012 & 0.237$\pm$0.009 & \textbf{32.55}$\pm$0.38 & \textbf{0.921}$\pm$0.004 & \textbf{0.060}$\pm$0.004 & 100\% & 28.50$\pm$0.36 \\
 &  & $\beta$-Flow & 32.38$\pm$0.38 & 0.912$\pm$0.004 & 0.049$\pm$0.002 & \textbf{32.55}$\pm$0.39 & \textbf{0.916}$\pm$0.004 & \textbf{0.044}$\pm$0.002 & 100\% & 32.34$\pm$0.37 \\
 &  & D-Flow & 32.59$\pm$0.42 & 0.912$\pm$0.005 & 0.056$\pm$0.003 & \textbf{32.94}$\pm$0.46 & \textbf{0.922}$\pm$0.005 & \textbf{0.038}$\pm$0.002 & 100\% & 32.72$\pm$0.43 \\
 &  & RAM & 30.47$\pm$0.29 & 0.877$\pm$0.005 & 0.181$\pm$0.008 & \textbf{32.82}$\pm$0.38 & \textbf{0.927}$\pm$0.004 & \textbf{0.058}$\pm$0.003 & 100\% & 30.99$\pm$0.30 \\
 &  & RAM-FT & 33.97$\pm$0.40 & 0.938$\pm$0.003 & 0.052$\pm$0.002 & \textbf{34.07}$\pm$0.41 & \textbf{0.939}$\pm$0.003 & \textbf{0.045}$\pm$0.002 & 92\% & 33.99$\pm$0.40 \\
 &  & E2E & 33.70$\pm$0.39 & 0.936$\pm$0.004 & 0.055$\pm$0.003 & \textbf{33.97}$\pm$0.40 & \textbf{0.938}$\pm$0.003 & \textbf{0.046}$\pm$0.002 & 100\% & 33.78$\pm$0.39 \\
 &  & Ensemble & 33.79$\pm$0.40 & 0.938$\pm$0.004 & 0.053$\pm$0.002 & \textbf{33.98}$\pm$0.40 & \textbf{0.939}$\pm$0.004 & \textbf{0.047}$\pm$0.002 & 96\% & 33.81$\pm$0.40 \\
 &  & CFM & 30.68$\pm$0.38 & 0.889$\pm$0.006 & 0.044$\pm$0.002 & \textbf{31.41}$\pm$0.40 & \textbf{0.901}$\pm$0.005 & \textbf{0.037}$\pm$0.002 & 100\% & 30.91$\pm$0.38 \\
\addlinespace
AFHQ-cat & Box inpainting & DPS & 23.98$\pm$0.50 & 0.813$\pm$0.010 & 0.206$\pm$0.010 & \textbf{24.96}$\pm$0.57 & \textbf{0.925}$\pm$0.002 & \textbf{0.052}$\pm$0.003 & 100\% & 24.87$\pm$0.56 \\
 &  & $\beta$-Flow & \textbf{27.78}$\pm$0.51 & \textbf{0.940}$\pm$0.002 & 0.057$\pm$0.003 & 27.77$\pm$0.51 & 0.939$\pm$0.002 & 0.057$\pm$0.003 & 4\% & 27.75$\pm$0.51 \\
 &  & D-Flow & 27.73$\pm$0.40 & 0.921$\pm$0.002 & 0.051$\pm$0.002 & \textbf{27.94}$\pm$0.42 & \textbf{0.938}$\pm$0.002 & \textbf{0.034}$\pm$0.002 & 100\% & 27.92$\pm$0.42 \\
 &  & RAM & 18.53$\pm$0.58 & \textbf{0.898}$\pm$0.001 & \textbf{0.108}$\pm$0.003 & \textbf{18.54}$\pm$0.59 & 0.897$\pm$0.001 & 0.109$\pm$0.003 & 98\% & 18.52$\pm$0.58 \\
 &  & RAM-FT & 28.00$\pm$0.37 & \textbf{0.934}$\pm$0.002 & 0.079$\pm$0.002 & \textbf{28.01}$\pm$0.37 & 0.933$\pm$0.002 & \textbf{0.078}$\pm$0.002 & 68\% & 27.97$\pm$0.37 \\
 &  & E2E & \textbf{29.50}$\pm$0.38 & \textbf{0.946}$\pm$0.002 & 0.047$\pm$0.002 & 29.48$\pm$0.38 & 0.944$\pm$0.002 & 0.047$\pm$0.002 & 14\% & 29.45$\pm$0.37 \\
 &  & Ensemble & \textbf{30.21}$\pm$0.41 & \textbf{0.951}$\pm$0.002 & 0.054$\pm$0.003 & 30.18$\pm$0.41 & 0.949$\pm$0.002 & 0.054$\pm$0.003 & 0\% & 30.14$\pm$0.41 \\
 &  & CFM & 28.73$\pm$0.40 & \textbf{0.940}$\pm$0.002 & 0.026$\pm$0.001 & 28.73$\pm$0.40 & 0.939$\pm$0.002 & \textbf{0.025}$\pm$0.001 & 60\% & 28.69$\pm$0.39 \\
\addlinespace
AFHQ-cat & Super-res.\ $4\times$ & DPS & 23.34$\pm$0.32 & 0.594$\pm$0.015 & 0.307$\pm$0.012 & \textbf{27.50}$\pm$0.29 & \textbf{0.788}$\pm$0.008 & \textbf{0.182}$\pm$0.009 & 100\% & 24.15$\pm$0.31 \\
 &  & $\beta$-Flow & 28.99$\pm$0.34 & 0.828$\pm$0.008 & 0.189$\pm$0.009 & 28.99$\pm$0.34 & 0.828$\pm$0.008 & 0.189$\pm$0.009 & 62\% & 28.99$\pm$0.34 \\
 &  & D-Flow & \textbf{27.66}$\pm$0.36 & 0.785$\pm$0.011 & 0.130$\pm$0.005 & 27.65$\pm$0.36 & \textbf{0.786}$\pm$0.011 & \textbf{0.128}$\pm$0.005 & 24\% & 27.67$\pm$0.36 \\
 &  & RAM & 27.07$\pm$0.26 & 0.787$\pm$0.008 & 0.338$\pm$0.009 & \textbf{28.00}$\pm$0.31 & \textbf{0.812}$\pm$0.008 & \textbf{0.255}$\pm$0.009 & 100\% & 27.31$\pm$0.27 \\
 &  & RAM-FT & 29.46$\pm$0.34 & \textbf{0.839}$\pm$0.008 & 0.226$\pm$0.009 & 29.46$\pm$0.34 & 0.838$\pm$0.008 & \textbf{0.219}$\pm$0.009 & 44\% & 29.46$\pm$0.34 \\
 &  & E2E & 29.29$\pm$0.36 & 0.839$\pm$0.009 & 0.196$\pm$0.008 & \textbf{29.30}$\pm$0.36 & 0.839$\pm$0.009 & \textbf{0.194}$\pm$0.008 & 54\% & 29.29$\pm$0.36 \\
 &  & Ensemble & \textbf{29.88}$\pm$0.35 & \textbf{0.851}$\pm$0.008 & 0.202$\pm$0.008 & 29.87$\pm$0.35 & 0.850$\pm$0.008 & \textbf{0.200}$\pm$0.008 & 14\% & 29.88$\pm$0.35 \\
 &  & CFM & 27.27$\pm$0.34 & 0.772$\pm$0.010 & 0.093$\pm$0.004 & \textbf{27.29}$\pm$0.34 & 0.772$\pm$0.010 & \textbf{0.092}$\pm$0.004 & 78\% & 27.28$\pm$0.34 \\
\addlinespace
\bottomrule
\end{tabular}
\end{table*}

\begin{table*}[p]
\centering
\caption{Uncertainty of the plug-in posterior for each problem and baseline on the natural images ($\tau=0.5$, $N=1$; FastMRI in \cref{tab:results-uncertainty-full-mri}), as in \cref{tab:results-uncertainty}. Arrows: higher ($\uparrow$) or lower ($\downarrow$) is better; for coverage and $\tilde z^2$ the calibrated value is given in brackets. Bold entries are better in the CRPS and likelihood comparisons against baseline/IID models.}
\label{tab:results-uncertainty-full}
\scriptsize
\begin{tabular}{lllrrrrrrr}
\toprule
 & & & \multicolumn{2}{c}{Coverage} & & \multicolumn{2}{c}{CRPS$\downarrow$} & \multicolumn{2}{c}{Log-likelihood} \\
\cmidrule(lr){4-5} \cmidrule(lr){7-8} \cmidrule(lr){9-10}
Dataset & Problem & Method & $\pm1\sigma$ (0.683) & $\pm2\sigma$ (0.954) & $\tilde z^2$ (1) & Baseline & Plug-in & Decorr.$\uparrow$ & Full$\uparrow$ \\
\midrule
CelebA & Deblurring & DPS & 0.598 & 0.849 & 2.44 & 2.61 & \textbf{1.43} & 1.07 & \textbf{1.72} \\
 &  & $\beta$-Flow & 0.668 & 0.904 & 1.51 & 1.71 & \textbf{1.07} & 1.90 & \textbf{2.60} \\
 &  & D-Flow & 0.685 & 0.915 & 1.38 & 1.68 & \textbf{1.07} & 1.94 & \textbf{2.60} \\
 &  & RAM & 0.646 & 0.896 & 1.55 & 1.52 & \textbf{1.08} & 1.85 & \textbf{2.63} \\
 &  & RAM-FT & 0.714 & 0.934 & 1.10 & 1.30 & \textbf{0.98} & 2.09 & \textbf{2.72} \\
 &  & E2E & 0.730 & 0.942 & 0.99 & 1.23 & \textbf{0.94} & 2.13 & \textbf{2.74} \\
 &  & Ensemble & 0.736 & 0.943 & 0.97 & 1.21 & \textbf{0.94} & 2.14 & \textbf{2.75} \\
 &  & CFM & 0.661 & 0.900 & 1.51 & 1.67 & \textbf{1.19} & 1.84 & \textbf{2.57} \\
\addlinespace
CelebA & Inpainting (70\%) & DPS & 0.670 & 0.905 & 1.71 & 1.82 & \textbf{0.90} & 2.16 & \textbf{2.76} \\
 &  & $\beta$-Flow & 0.656 & 0.902 & 1.60 & 1.22 & \textbf{0.88} & 2.25 & \textbf{2.71} \\
 &  & D-Flow & 0.713 & 0.932 & 1.19 & 1.13 & \textbf{0.79} & 2.41 & \textbf{2.88} \\
 &  & RAM & 0.668 & 0.908 & 1.66 & 1.93 & \textbf{0.86} & 2.25 & \textbf{2.84} \\
 &  & RAM-FT & 0.709 & 0.935 & 1.19 & 1.06 & \textbf{0.74} & 2.48 & \textbf{2.93} \\
 &  & E2E & 0.721 & 0.942 & 1.07 & 0.97 & \textbf{0.71} & 2.52 & \textbf{2.94} \\
 &  & Ensemble & 0.733 & 0.945 & 1.03 & 0.92 & \textbf{0.70} & 2.54 & \textbf{2.97} \\
 &  & CFM & 0.677 & 0.913 & 1.46 & 1.32 & \textbf{0.91} & 2.29 & \textbf{2.83} \\
\addlinespace
CelebA & Box inpainting & DPS & 0.681 & 0.932 & 1.25 & 1.24 & \textbf{0.73} & 2.94 & \textbf{3.37} \\
 &  & $\beta$-Flow & 0.606 & 0.898 & 1.58 & 0.84 & \textbf{0.66} & 2.85 & \textbf{3.07} \\
 &  & D-Flow & 0.663 & 0.930 & 1.22 & 1.01 & \textbf{0.60} & 3.06 & \textbf{3.33} \\
 &  & RAM & 0.632 & 0.879 & 5.44 & 2.95 & \textbf{2.61} & 0.54 & \textbf{3.21} \\
 &  & RAM-FT & 0.661 & 0.927 & 1.29 & 0.83 & \textbf{0.64} & 3.04 & \textbf{3.36} \\
 &  & E2E & 0.675 & 0.942 & 1.11 & 0.63 & \textbf{0.50} & 3.15 & \textbf{3.38} \\
 &  & Ensemble & 0.690 & 0.947 & 1.05 & 0.59 & \textbf{0.48} & 3.18 & \textbf{3.42} \\
 &  & CFM & 0.677 & 0.936 & 1.20 & 0.80 & \textbf{0.62} & 3.09 & \textbf{3.38} \\
\addlinespace
CelebA & Super-res.\ $4\times$ & DPS & 0.544 & 0.797 & 3.55 & 3.55 & \textbf{2.11} & 0.16 & \textbf{1.80} \\
 &  & $\beta$-Flow & 0.642 & 0.876 & 2.06 & 2.20 & \textbf{1.67} & 1.39 & \textbf{2.50} \\
 &  & D-Flow & 0.633 & 0.872 & 2.19 & 2.37 & \textbf{1.81} & 1.29 & \textbf{2.27} \\
 &  & RAM & 0.550 & 0.803 & 3.65 & 3.23 & \textbf{2.07} & 0.64 & \textbf{2.24} \\
 &  & RAM-FT & 0.647 & 0.882 & 1.95 & 2.11 & \textbf{1.59} & 1.48 & \textbf{2.54} \\
 &  & E2E & 0.685 & 0.906 & 1.55 & 1.90 & \textbf{1.44} & 1.64 & \textbf{2.59} \\
 &  & Ensemble & 0.696 & 0.910 & 1.50 & 1.86 & \textbf{1.41} & 1.67 & \textbf{2.60} \\
 &  & CFM & 0.610 & 0.855 & 2.35 & 2.60 & \textbf{1.96} & 1.21 & \textbf{2.43} \\
\addlinespace
AFHQ-cat & Deblurring & DPS & 0.612 & 0.863 & 1.94 & 2.82 & \textbf{1.42} & 0.84 & \textbf{1.72} \\
 &  & $\beta$-Flow & 0.669 & 0.903 & 1.43 & 1.91 & \textbf{1.22} & 1.35 & \textbf{2.24} \\
 &  & D-Flow & 0.667 & 0.902 & 1.55 & 2.04 & \textbf{1.26} & 1.42 & \textbf{2.22} \\
 &  & RAM & 0.638 & 0.887 & 1.73 & 1.69 & \textbf{1.24} & 1.56 & \textbf{2.34} \\
 &  & RAM-FT & 0.689 & 0.919 & 1.25 & 1.55 & \textbf{1.16} & 1.79 & \textbf{2.43} \\
 &  & E2E & 0.688 & 0.918 & 1.26 & 1.55 & \textbf{1.17} & 1.59 & \textbf{2.18} \\
 &  & Ensemble & 0.697 & 0.922 & 1.21 & 1.51 & \textbf{1.14} & 1.62 & \textbf{2.20} \\
 &  & CFM & 0.600 & 0.861 & 1.99 & 2.11 & \textbf{1.51} & 1.27 & \textbf{2.00} \\
\addlinespace
AFHQ-cat & Inpainting (70\%) & DPS & 0.610 & 0.868 & 1.85 & 3.12 & \textbf{1.06} & 1.54 & \textbf{2.30} \\
 &  & $\beta$-Flow & 0.617 & 0.880 & 1.72 & 1.46 & \textbf{1.06} & 1.76 & \textbf{2.35} \\
 &  & D-Flow & 0.657 & 0.901 & 1.48 & 1.51 & \textbf{1.02} & 1.76 & \textbf{2.27} \\
 &  & RAM & 0.644 & 0.895 & 1.81 & 2.10 & \textbf{0.99} & 1.87 & \textbf{2.53} \\
 &  & RAM-FT & 0.681 & 0.920 & 1.30 & 1.24 & \textbf{0.89} & 2.20 & \textbf{2.70} \\
 &  & E2E & 0.667 & 0.914 & 1.30 & 1.28 & \textbf{0.90} & 1.96 & \textbf{2.45} \\
 &  & Ensemble & 0.679 & 0.919 & 1.25 & 1.22 & \textbf{0.89} & 2.01 & \textbf{2.54} \\
 &  & CFM & 0.614 & 0.874 & 1.97 & 1.80 & \textbf{1.19} & 1.68 & \textbf{2.37} \\
\addlinespace
AFHQ-cat & Box inpainting & DPS & 0.636 & 0.890 & 2.98 & 3.15 & \textbf{1.48} & 0.70 & \textbf{2.90} \\
 &  & $\beta$-Flow & 0.594 & 0.882 & 2.13 & 1.28 & \textbf{1.05} & 2.32 & \textbf{2.98} \\
 &  & D-Flow & 0.634 & 0.903 & 1.67 & 1.62 & \textbf{1.00} & 2.71 & \textbf{3.19} \\
 &  & RAM & 0.622 & 0.868 & 57.45 & 3.76 & \textbf{3.57} & -42.87 & \textbf{1.46} \\
 &  & RAM-FT & 0.646 & 0.909 & 1.83 & 1.24 & \textbf{1.00} & 2.67 & \textbf{3.25} \\
 &  & E2E & 0.647 & 0.918 & 1.47 & 1.04 & \textbf{0.84} & 2.89 & \textbf{3.28} \\
 &  & Ensemble & 0.661 & 0.926 & 1.35 & 0.96 & \textbf{0.78} & 2.95 & \textbf{3.32} \\
 &  & CFM & 0.661 & 0.924 & 1.45 & 1.13 & \textbf{0.89} & 2.91 & \textbf{3.29} \\
\addlinespace
AFHQ-cat & Super-res.\ $4\times$ & DPS & 0.470 & 0.739 & 4.54 & 5.08 & \textbf{2.16} & -0.68 & \textbf{1.22} \\
 &  & $\beta$-Flow & 0.633 & 0.880 & 1.83 & 2.31 & \textbf{1.72} & 1.10 & \textbf{2.22} \\
 &  & D-Flow & 0.575 & 0.834 & 2.61 & 2.72 & \textbf{2.06} & 0.55 & \textbf{1.66} \\
 &  & RAM & 0.564 & 0.827 & 3.41 & 3.15 & \textbf{1.94} & 0.40 & \textbf{1.89} \\
 &  & RAM-FT & 0.650 & 0.890 & 1.66 & 2.20 & \textbf{1.64} & 1.27 & \textbf{2.31} \\
 &  & E2E & 0.655 & 0.892 & 1.64 & 2.22 & \textbf{1.66} & 1.22 & \textbf{2.29} \\
 &  & Ensemble & 0.670 & 0.901 & 1.53 & 2.10 & \textbf{1.57} & 1.23 & \textbf{2.24} \\
 &  & CFM & 0.567 & 0.831 & 2.49 & 2.86 & \textbf{2.14} & 0.77 & \textbf{1.93} \\
\addlinespace
\bottomrule
\end{tabular}
\end{table*}
\begin{table*}[t]
\centering
\caption{As \cref{tab:results-full}, on FastMRI.}
\label{tab:results-full-mri}
\scriptsize
\setlength{\tabcolsep}{4pt}
\begin{tabular}{lllrrrrrrrr}
\toprule
 & & & \multicolumn{3}{c}{Baseline} & \multicolumn{3}{c}{Plug-in posterior mean} & & IID prior \\
\cmidrule(lr){4-6} \cmidrule(lr){7-9} \cmidrule(lr){11-11}
Dataset & Problem & Method & PSNR$\uparrow$ & SSIM$\uparrow$ & LPIPS$\downarrow$ & PSNR$\uparrow$ & SSIM$\uparrow$ & LPIPS$\downarrow$ & Impr.$\uparrow$ & PSNR$\uparrow$ \\
\midrule
FastMRI & Cartesian (44\%) & DPS & 39.67$\pm$0.27 & 0.948$\pm$0.003 & 0.051$\pm$0.003 & \textbf{41.70}$\pm$0.26 & \textbf{0.966}$\pm$0.002 & \textbf{0.014}$\pm$0.001 & 100\% & 41.11$\pm$0.24 \\
 &  & $\beta$-Flow & 40.84$\pm$0.25 & 0.960$\pm$0.002 & 0.017$\pm$0.001 & \textbf{41.19}$\pm$0.25 & \textbf{0.962}$\pm$0.002 & \textbf{0.011}$\pm$0.001 & 99\% & 41.08$\pm$0.25 \\
 &  & D-Flow & 39.69$\pm$0.30 & 0.946$\pm$0.004 & 0.030$\pm$0.002 & \textbf{41.37}$\pm$0.27 & \textbf{0.962}$\pm$0.003 & \textbf{0.010}$\pm$0.000 & 100\% & 40.91$\pm$0.25 \\
 &  & RAM & 32.73$\pm$0.26 & 0.871$\pm$0.005 & 0.118$\pm$0.005 & \textbf{32.83}$\pm$0.28 & \textbf{0.872}$\pm$0.005 & \textbf{0.111}$\pm$0.006 & 59\% & 32.82$\pm$0.27 \\
 &  & RAM-FT & 41.50$\pm$0.25 & 0.966$\pm$0.002 & 0.024$\pm$0.001 & \textbf{41.67}$\pm$0.25 & \textbf{0.967}$\pm$0.002 & \textbf{0.014}$\pm$0.001 & 98\% & 41.45$\pm$0.23 \\
 &  & E2E & 39.64$\pm$0.26 & 0.957$\pm$0.002 & 0.040$\pm$0.002 & \textbf{41.97}$\pm$0.26 & \textbf{0.968}$\pm$0.002 & \textbf{0.014}$\pm$0.001 & 100\% & 41.46$\pm$0.24 \\
 &  & Ensemble & 40.06$\pm$0.27 & 0.960$\pm$0.002 & 0.039$\pm$0.002 & \textbf{42.21}$\pm$0.27 & \textbf{0.969}$\pm$0.002 & \textbf{0.014}$\pm$0.001 & 100\% & 41.69$\pm$0.25 \\
 &  & CFM & 37.58$\pm$0.26 & 0.937$\pm$0.004 & 0.020$\pm$0.001 & \textbf{41.00}$\pm$0.29 & \textbf{0.959}$\pm$0.003 & \textbf{0.009}$\pm$0.000 & 100\% & 40.40$\pm$0.27 \\
\addlinespace
FastMRI & Radial (26\%) & DPS & 38.99$\pm$0.26 & 0.943$\pm$0.004 & 0.049$\pm$0.003 & \textbf{40.46}$\pm$0.27 & \textbf{0.954}$\pm$0.003 & \textbf{0.022}$\pm$0.001 & 100\% & 39.93$\pm$0.25 \\
 &  & $\beta$-Flow & 39.84$\pm$0.25 & 0.950$\pm$0.003 & 0.028$\pm$0.001 & \textbf{40.22}$\pm$0.26 & \textbf{0.951}$\pm$0.003 & \textbf{0.021}$\pm$0.001 & 100\% & 40.14$\pm$0.26 \\
 &  & D-Flow & 39.10$\pm$0.32 & 0.937$\pm$0.006 & 0.036$\pm$0.003 & \textbf{40.30}$\pm$0.29 & \textbf{0.949}$\pm$0.004 & \textbf{0.019}$\pm$0.001 & 100\% & 39.83$\pm$0.28 \\
 &  & RAM & 34.05$\pm$0.29 & 0.864$\pm$0.006 & 0.157$\pm$0.006 & \textbf{34.40}$\pm$0.31 & \textbf{0.869}$\pm$0.006 & \textbf{0.140}$\pm$0.007 & 96\% & 34.32$\pm$0.30 \\
 &  & RAM-FT & 40.97$\pm$0.27 & 0.958$\pm$0.003 & 0.042$\pm$0.003 & \textbf{41.08}$\pm$0.27 & \textbf{0.959}$\pm$0.003 & \textbf{0.031}$\pm$0.002 & 97\% & 40.89$\pm$0.26 \\
 &  & E2E & 39.72$\pm$0.26 & 0.949$\pm$0.003 & 0.059$\pm$0.004 & \textbf{41.07}$\pm$0.28 & \textbf{0.958}$\pm$0.003 & \textbf{0.030}$\pm$0.002 & 100\% & 40.72$\pm$0.25 \\
 &  & Ensemble & 40.12$\pm$0.27 & 0.951$\pm$0.003 & 0.060$\pm$0.003 & \textbf{41.24}$\pm$0.28 & \textbf{0.959}$\pm$0.003 & \textbf{0.030}$\pm$0.002 & 100\% & 40.89$\pm$0.26 \\
 &  & CFM & 37.69$\pm$0.26 & 0.926$\pm$0.005 & 0.021$\pm$0.001 & \textbf{39.87}$\pm$0.30 & \textbf{0.944}$\pm$0.004 & \textbf{0.013}$\pm$0.001 & 100\% & 39.43$\pm$0.28 \\
\addlinespace
FastMRI & Low-pass (20\%) & DPS & 37.02$\pm$0.26 & 0.935$\pm$0.004 & 0.041$\pm$0.002 & \textbf{37.18}$\pm$0.26 & \textbf{0.939}$\pm$0.004 & \textbf{0.029}$\pm$0.002 & 100\% & 37.13$\pm$0.25 \\
 &  & $\beta$-Flow & 37.88$\pm$0.26 & 0.943$\pm$0.003 & 0.039$\pm$0.002 & \textbf{37.91}$\pm$0.25 & 0.943$\pm$0.003 & \textbf{0.037}$\pm$0.002 & 95\% & 37.89$\pm$0.25 \\
 &  & D-Flow & 37.20$\pm$0.29 & 0.932$\pm$0.004 & 0.042$\pm$0.002 & \textbf{37.60}$\pm$0.26 & \textbf{0.939}$\pm$0.004 & \textbf{0.033}$\pm$0.001 & 100\% & 37.53$\pm$0.27 \\
 &  & RAM & 35.89$\pm$0.22 & 0.931$\pm$0.003 & 0.123$\pm$0.004 & \textbf{36.03}$\pm$0.23 & \textbf{0.933}$\pm$0.003 & \textbf{0.116}$\pm$0.003 & 100\% & 35.97$\pm$0.23 \\
 &  & RAM-FT & 38.47$\pm$0.25 & 0.950$\pm$0.003 & 0.074$\pm$0.004 & \textbf{38.50}$\pm$0.25 & 0.950$\pm$0.003 & \textbf{0.068}$\pm$0.004 & 95\% & 38.48$\pm$0.25 \\
 &  & E2E & 38.91$\pm$0.27 & 0.951$\pm$0.003 & 0.063$\pm$0.004 & \textbf{39.02}$\pm$0.27 & \textbf{0.952}$\pm$0.003 & \textbf{0.054}$\pm$0.003 & 98\% & 38.99$\pm$0.26 \\
 &  & Ensemble & 39.51$\pm$0.27 & 0.953$\pm$0.003 & 0.065$\pm$0.004 & \textbf{39.55}$\pm$0.27 & \textbf{0.954}$\pm$0.003 & \textbf{0.058}$\pm$0.003 & 88\% & 39.53$\pm$0.27 \\
 &  & CFM & 37.15$\pm$0.27 & 0.930$\pm$0.005 & 0.019$\pm$0.001 & \textbf{37.32}$\pm$0.27 & \textbf{0.931}$\pm$0.004 & \textbf{0.016}$\pm$0.001 & 100\% & 37.28$\pm$0.27 \\
\addlinespace
\bottomrule
\end{tabular}
\end{table*}

\begin{table*}[t]
\centering
\caption{As \cref{tab:results-uncertainty-full}, on FastMRI.}
\label{tab:results-uncertainty-full-mri}
\scriptsize
\begin{tabular}{lllrrrrrrr}
\toprule
 & & & \multicolumn{2}{c}{Coverage} & & \multicolumn{2}{c}{CRPS$\downarrow$} & \multicolumn{2}{c}{Log-likelihood} \\
\cmidrule(lr){4-5} \cmidrule(lr){7-8} \cmidrule(lr){9-10}
Dataset & Problem & Method & $\pm1\sigma$ (0.683) & $\pm2\sigma$ (0.954) & $\tilde z^2$ (1) & Baseline & Plug-in & Decorr.$\uparrow$ & Full$\uparrow$ \\
\midrule
FastMRI & Cartesian (44\%) & DPS & 0.710 & 0.956 & 0.95 & 0.75 & \textbf{0.45} & 2.87 & \textbf{3.08} \\
 &  & $\beta$-Flow & 0.654 & 0.929 & 1.20 & 0.69 & \textbf{0.48} & 2.73 & \textbf{2.91} \\
 &  & D-Flow & 0.661 & 0.933 & 1.14 & 0.79 & \textbf{0.48} & 2.76 & \textbf{2.96} \\
 &  & RAM & 0.355 & 0.602 & 11.29 & 1.68 & \textbf{1.37} & -3.20 & \textbf{1.22} \\
 &  & RAM-FT & 0.688 & 0.948 & 1.02 & 0.64 & \textbf{0.45} & 2.83 & \textbf{3.05} \\
 &  & E2E & 0.718 & 0.960 & 0.91 & 0.73 & \textbf{0.44} & 2.88 & \textbf{3.08} \\
 &  & Ensemble & 0.730 & 0.964 & 0.86 & 0.70 & \textbf{0.43} & 2.90 & \textbf{3.09} \\
 &  & CFM & 0.672 & 0.937 & 1.13 & 0.91 & \textbf{0.49} & 2.78 & \textbf{3.01} \\
\addlinespace
FastMRI & Radial (26\%) & DPS & 0.694 & 0.948 & 1.03 & 0.79 & \textbf{0.50} & 2.78 & \textbf{2.94} \\
 &  & $\beta$-Flow & 0.660 & 0.932 & 1.19 & 0.75 & \textbf{0.52} & 2.69 & \textbf{2.85} \\
 &  & D-Flow & 0.649 & 0.924 & 1.20 & 0.86 & \textbf{0.54} & 2.63 & \textbf{2.81} \\
 &  & RAM & 0.385 & 0.647 & 7.70 & 1.51 & \textbf{1.17} & -1.01 & \textbf{1.56} \\
 &  & RAM-FT & 0.704 & 0.954 & 0.97 & 0.68 & \textbf{0.48} & 2.80 & \textbf{2.96} \\
 &  & E2E & 0.716 & 0.958 & 0.92 & 0.75 & \textbf{0.48} & 2.82 & \textbf{2.97} \\
 &  & Ensemble & 0.724 & 0.961 & 0.89 & 0.72 & \textbf{0.47} & 2.84 & \textbf{2.98} \\
 &  & CFM & 0.659 & 0.929 & 1.18 & 0.93 & \textbf{0.55} & 2.68 & \textbf{2.87} \\
\addlinespace
FastMRI & Low-pass (20\%) & DPS & 0.664 & 0.929 & 1.22 & 0.89 & \textbf{0.62} & 2.66 & \textbf{2.85} \\
 &  & $\beta$-Flow & 0.662 & 0.931 & 1.19 & 0.83 & \textbf{0.59} & 2.67 & \textbf{2.85} \\
 &  & D-Flow & 0.640 & 0.917 & 1.32 & 0.93 & \textbf{0.62} & 2.60 & \textbf{2.79} \\
 &  & RAM & 0.582 & 0.865 & 1.87 & 1.01 & \textbf{0.73} & 2.19 & \textbf{2.58} \\
 &  & RAM-FT & 0.685 & 0.942 & 1.09 & 0.78 & \textbf{0.56} & 2.73 & \textbf{2.90} \\
 &  & E2E & 0.701 & 0.949 & 1.01 & 0.75 & \textbf{0.54} & 2.76 & \textbf{2.91} \\
 &  & Ensemble & 0.713 & 0.954 & 0.96 & 0.72 & \textbf{0.52} & 2.79 & \textbf{2.93} \\
 &  & CFM & 0.636 & 0.913 & 1.36 & 0.92 & \textbf{0.65} & 2.59 & \textbf{2.77} \\
\addlinespace
\bottomrule
\end{tabular}
\end{table*}

\begin{table*}[p]
\centering
\caption{$N=1$ against $N=5$ components for each problem and baseline on the natural images ($\tau=0.5$; FastMRI in \cref{tab:results-mixture-full-mri}). Baseline: the average of the $N$ baseline estimates. LPIPS, coverage, $\tilde z^2$ and CRPS ($\times10^{2}$, as in \cref{tab:results-uncertainty}) are those of the plug-in posterior. Bold: the better of $N=1$ and $N=5$ (for coverage and $\tilde z^2$, the closer to calibrated).}
\label{tab:results-mixture-full}
\scriptsize
\begin{tabular}{lllrrrrrrrrrrrr}
\toprule
 & & & \multicolumn{2}{c}{Baseline PSNR$\uparrow$} & \multicolumn{2}{c}{Plug-in PSNR$\uparrow$} & \multicolumn{2}{c}{LPIPS$\downarrow$} & \multicolumn{2}{c}{$\pm2\sigma$ (0.954)} & \multicolumn{2}{c}{$\tilde z^2$ (1)} & \multicolumn{2}{c}{CRPS$\downarrow$} \\
\cmidrule(lr){4-5} \cmidrule(lr){6-7} \cmidrule(lr){8-9} \cmidrule(lr){10-11} \cmidrule(lr){12-13} \cmidrule(lr){14-15}
Dataset & Problem & Method & $N{=}1$ & $5$ & $N{=}1$ & $5$ & $N{=}1$ & $5$ & $N{=}1$ & $5$ & $N{=}1$ & $5$ & $N{=}1$ & $5$ \\
\midrule
CelebA & Deblurring & DPS & 27.89 & \textbf{29.95} & 30.80 & \textbf{32.73} & 0.072 & 0.072 & 0.849 & \textbf{0.960} & 2.44 & \textbf{0.76} & 1.43 & \textbf{1.10} \\
 &  & $\beta$-Flow & 31.24 & \textbf{31.56} & 33.08 & \textbf{33.33} & \textbf{0.082} & 0.090 & 0.904 & \textbf{0.930} & 1.51 & \textbf{1.17} & 1.07 & \textbf{1.03} \\
 &  & D-Flow & 31.72 & \textbf{32.79} & 32.98 & \textbf{33.80} & \textbf{0.047} & 0.063 & 0.915 & \textbf{0.959} & 1.38 & \textbf{0.81} & 1.07 & \textbf{0.97} \\
 &  & RAM & 32.73 & 32.73 & 33.12 & \textbf{33.15} & 0.067 & 0.067 & 0.896 & \textbf{0.912} & 1.55 & \textbf{1.35} & 1.08 & \textbf{1.07} \\
 &  & RAM-FT & 33.98 & 33.98 & 33.91 & \textbf{33.93} & 0.056 & 0.056 & 0.934 & \textbf{0.945} & 1.10 & \textbf{0.93} & 0.98 & \textbf{0.96} \\
 &  & E2E & 34.51 & 34.51 & 34.26 & \textbf{34.29} & 0.047 & 0.047 & 0.942 & \textbf{0.952} & \textbf{0.99} & 0.88 & 0.94 & \textbf{0.93} \\
 &  & Ensemble & 34.56 & 34.56 & 34.28 & \textbf{34.31} & 0.048 & 0.048 & 0.943 & \textbf{0.955} & \textbf{0.97} & 0.84 & 0.94 & \textbf{0.93} \\
 &  & CFM & 31.68 & \textbf{33.65} & 32.06 & \textbf{33.75} & \textbf{0.025} & 0.038 & 0.900 & \textbf{0.975} & 1.51 & \textbf{0.63} & 1.19 & \textbf{0.98} \\
\addlinespace
CelebA & Inpainting (70\%) & DPS & 30.87 & \textbf{32.34} & 32.83 & \textbf{34.13} & \textbf{0.021} & 0.022 & 0.905 & \textbf{0.957} & 1.71 & \textbf{0.86} & 0.90 & \textbf{0.77} \\
 &  & $\beta$-Flow & 32.96 & \textbf{34.03} & 33.18 & \textbf{34.22} & \textbf{0.019} & 0.021 & 0.902 & \textbf{0.952} & 1.60 & \textbf{0.93} & 0.88 & \textbf{0.77} \\
 &  & D-Flow & 34.03 & \textbf{35.04} & 34.24 & \textbf{35.18} & \textbf{0.015} & 0.017 & 0.932 & \textbf{0.966} & \textbf{1.19} & 0.78 & 0.79 & \textbf{0.70} \\
 &  & RAM & 30.49 & 30.49 & 33.05 & \textbf{33.09} & 0.025 & 0.025 & 0.908 & \textbf{0.922} & 1.66 & \textbf{1.40} & 0.86 & \textbf{0.85} \\
 &  & RAM-FT & 34.50 & 34.50 & 34.70 & \textbf{34.71} & 0.021 & 0.021 & 0.935 & \textbf{0.946} & 1.19 & \textbf{1.02} & 0.74 & 0.74 \\
 &  & E2E & 35.28 & 35.28 & 35.34 & \textbf{35.35} & 0.018 & 0.018 & 0.942 & \textbf{0.951} & 1.07 & \textbf{0.94} & 0.71 & \textbf{0.70} \\
 &  & Ensemble & 35.41 & 35.41 & 35.44 & 35.44 & 0.018 & 0.018 & 0.945 & \textbf{0.957} & \textbf{1.03} & 0.87 & 0.70 & \textbf{0.69} \\
 &  & CFM & 32.39 & \textbf{34.46} & 32.77 & \textbf{34.72} & \textbf{0.014} & 0.016 & 0.913 & \textbf{0.974} & 1.46 & \textbf{0.69} & 0.91 & \textbf{0.74} \\
\addlinespace
CelebA & Box inpainting & DPS & 30.35 & \textbf{32.67} & 30.74 & \textbf{33.10} & 0.020 & 0.020 & 0.932 & \textbf{0.965} & 1.25 & \textbf{0.86} & 0.73 & \textbf{0.56} \\
 &  & $\beta$-Flow & 32.32 & \textbf{33.52} & 32.30 & \textbf{33.47} & \textbf{0.018} & 0.019 & 0.898 & \textbf{0.924} & 1.58 & \textbf{1.26} & 0.66 & \textbf{0.57} \\
 &  & D-Flow & 32.56 & \textbf{33.70} & 32.87 & \textbf{33.95} & \textbf{0.016} & 0.019 & 0.930 & \textbf{0.960} & 1.22 & \textbf{0.93} & 0.60 & \textbf{0.53} \\
 &  & RAM & 19.89 & 19.89 & 19.96 & \textbf{19.97} & 0.095 & 0.095 & 0.879 & \textbf{0.886} & 5.44 & \textbf{5.10} & 2.61 & \textbf{2.60} \\
 &  & RAM-FT & 32.24 & 32.24 & 32.27 & 32.27 & 0.032 & 0.032 & 0.927 & \textbf{0.936} & 1.29 & \textbf{1.20} & 0.64 & 0.64 \\
 &  & E2E & 35.08 & 35.08 & 34.99 & \textbf{35.00} & 0.017 & 0.017 & 0.942 & \textbf{0.950} & 1.11 & \textbf{1.04} & 0.50 & \textbf{0.49} \\
 &  & Ensemble & 35.31 & 35.31 & 35.20 & 35.20 & 0.017 & 0.017 & 0.947 & \textbf{0.957} & 1.05 & \textbf{0.96} & 0.48 & 0.48 \\
 &  & CFM & 32.19 & \textbf{34.25} & 32.18 & \textbf{34.19} & 0.014 & 0.014 & 0.936 & \textbf{0.964} & 1.20 & \textbf{0.90} & 0.62 & \textbf{0.51} \\
\addlinespace
CelebA & Super-res.\ $4\times$ & DPS & 25.33 & \textbf{26.74} & 26.64 & \textbf{28.00} & \textbf{0.075} & 0.085 & 0.797 & \textbf{0.917} & 3.55 & \textbf{1.39} & 2.11 & \textbf{1.72} \\
 &  & $\beta$-Flow & 28.31 & \textbf{29.10} & 28.31 & \textbf{29.10} & \textbf{0.084} & 0.099 & 0.876 & \textbf{0.936} & 2.06 & \textbf{1.10} & 1.67 & \textbf{1.49} \\
 &  & D-Flow & 27.61 & \textbf{29.05} & 27.61 & \textbf{29.03} & \textbf{0.065} & 0.072 & 0.872 & \textbf{0.955} & 2.19 & \textbf{0.87} & 1.81 & \textbf{1.50} \\
 &  & RAM & 26.10 & 26.10 & 26.78 & \textbf{26.80} & \textbf{0.145} & 0.146 & 0.803 & \textbf{0.820} & 3.65 & \textbf{3.01} & 2.07 & \textbf{2.06} \\
 &  & RAM-FT & 28.86 & 28.86 & 28.86 & \textbf{28.87} & 0.105 & 0.105 & 0.882 & \textbf{0.895} & 1.95 & \textbf{1.62} & 1.59 & \textbf{1.58} \\
 &  & E2E & 29.81 & 29.81 & 29.81 & 29.81 & 0.088 & 0.088 & 0.906 & \textbf{0.918} & 1.55 & \textbf{1.38} & 1.44 & \textbf{1.42} \\
 &  & Ensemble & 29.97 & 29.97 & 29.95 & 29.95 & 0.089 & 0.089 & 0.910 & \textbf{0.927} & 1.50 & \textbf{1.27} & 1.41 & \textbf{1.39} \\
 &  & CFM & 27.05 & \textbf{29.12} & 27.08 & \textbf{29.12} & \textbf{0.052} & 0.063 & 0.855 & \textbf{0.969} & 2.35 & \textbf{0.73} & 1.96 & \textbf{1.51} \\
\addlinespace
AFHQ-cat & Deblurring & DPS & 27.71 & \textbf{28.89} & 31.10 & \textbf{32.07} & \textbf{0.122} & 0.163 & 0.863 & \textbf{0.928} & 1.94 & \textbf{1.12} & 1.42 & \textbf{1.25} \\
 &  & $\beta$-Flow & 30.96 & \textbf{31.13} & 32.41 & \textbf{32.54} & \textbf{0.190} & 0.200 & 0.903 & \textbf{0.921} & 1.43 & \textbf{1.19} & 1.22 & \textbf{1.20} \\
 &  & D-Flow & 30.50 & \textbf{31.25} & 32.04 & \textbf{32.60} & \textbf{0.145} & 0.173 & 0.902 & \textbf{0.937} & 1.55 & \textbf{1.03} & 1.26 & \textbf{1.18} \\
 &  & RAM & 32.30 & 32.30 & 32.41 & \textbf{32.42} & 0.162 & 0.162 & 0.887 & \textbf{0.897} & 1.73 & \textbf{1.54} & 1.24 & \textbf{1.23} \\
 &  & RAM-FT & 32.98 & 32.98 & 32.86 & \textbf{32.87} & \textbf{0.145} & 0.146 & 0.919 & \textbf{0.928} & 1.25 & \textbf{1.12} & 1.16 & \textbf{1.15} \\
 &  & E2E & 32.91 & 32.91 & 32.80 & \textbf{32.82} & 0.138 & 0.138 & 0.918 & \textbf{0.927} & 1.26 & \textbf{1.11} & 1.17 & \textbf{1.16} \\
 &  & Ensemble & 33.20 & 33.20 & 33.00 & \textbf{33.02} & \textbf{0.141} & 0.142 & 0.922 & \textbf{0.934} & 1.21 & \textbf{1.02} & 1.14 & \textbf{1.13} \\
 &  & CFM & 30.21 & \textbf{32.23} & 30.57 & \textbf{32.38} & \textbf{0.058} & 0.098 & 0.861 & \textbf{0.966} & 1.99 & \textbf{0.78} & 1.51 & \textbf{1.21} \\
\addlinespace
AFHQ-cat & Inpainting (70\%) & DPS & 27.44 & \textbf{28.46} & 32.55 & \textbf{33.16} & 0.060 & 0.060 & 0.868 & \textbf{0.910} & 1.85 & \textbf{1.32} & 1.06 & \textbf{0.98} \\
 &  & $\beta$-Flow & 32.38 & \textbf{33.30} & 32.55 & \textbf{33.44} & \textbf{0.044} & 0.050 & 0.880 & \textbf{0.937} & 1.72 & \textbf{1.10} & 1.06 & \textbf{0.94} \\
 &  & D-Flow & 32.59 & \textbf{33.50} & 32.94 & \textbf{33.80} & \textbf{0.038} & 0.042 & 0.901 & \textbf{0.948} & 1.48 & \textbf{0.99} & 1.02 & \textbf{0.91} \\
 &  & RAM & 30.47 & 30.47 & 32.82 & \textbf{32.84} & 0.058 & 0.058 & 0.895 & \textbf{0.906} & 1.81 & \textbf{1.61} & 0.99 & 0.99 \\
 &  & RAM-FT & 33.97 & 33.97 & 34.07 & 34.07 & 0.045 & 0.045 & 0.920 & \textbf{0.929} & 1.30 & \textbf{1.18} & 0.89 & \textbf{0.88} \\
 &  & E2E & 33.70 & 33.70 & 33.97 & 33.97 & 0.046 & 0.046 & 0.914 & \textbf{0.923} & 1.30 & \textbf{1.26} & 0.90 & 0.90 \\
 &  & Ensemble & 33.79 & 33.79 & 33.98 & 33.98 & 0.047 & 0.047 & 0.919 & \textbf{0.937} & 1.25 & \textbf{1.07} & 0.89 & 0.89 \\
 &  & CFM & 30.68 & \textbf{32.68} & 31.41 & \textbf{33.28} & \textbf{0.037} & 0.038 & 0.874 & \textbf{0.962} & 1.97 & \textbf{0.84} & 1.19 & \textbf{0.94} \\
\addlinespace
AFHQ-cat & Box inpainting & DPS & 23.98 & \textbf{25.20} & 24.96 & \textbf{26.15} & \textbf{0.052} & 0.056 & 0.890 & \textbf{0.935} & 2.98 & \textbf{1.10} & 1.48 & \textbf{1.15} \\
 &  & $\beta$-Flow & 27.78 & \textbf{28.95} & 27.77 & \textbf{28.94} & \textbf{0.057} & 0.061 & 0.882 & \textbf{0.913} & 2.13 & \textbf{1.43} & 1.05 & \textbf{0.87} \\
 &  & D-Flow & 27.73 & \textbf{28.67} & 27.94 & \textbf{28.84} & \textbf{0.034} & 0.047 & 0.903 & \textbf{0.942} & 1.67 & \textbf{1.11} & 1.00 & \textbf{0.85} \\
 &  & RAM & 18.53 & 18.53 & 18.54 & 18.54 & 0.109 & 0.109 & 0.868 & \textbf{0.875} & 57.45 & \textbf{51.23} & 3.57 & 3.57 \\
 &  & RAM-FT & 28.00 & 28.00 & 28.01 & 28.01 & 0.078 & 0.078 & 0.909 & \textbf{0.916} & 1.83 & \textbf{1.71} & 1.00 & 1.00 \\
 &  & E2E & 29.50 & 29.50 & 29.48 & 29.48 & 0.047 & 0.047 & 0.918 & \textbf{0.925} & 1.47 & \textbf{1.37} & 0.84 & \textbf{0.83} \\
 &  & Ensemble & 30.21 & 30.21 & 30.18 & 30.18 & 0.054 & 0.054 & 0.926 & \textbf{0.946} & 1.35 & \textbf{1.09} & 0.78 & \textbf{0.74} \\
 &  & CFM & 28.73 & \textbf{30.01} & 28.73 & \textbf{29.99} & \textbf{0.025} & 0.030 & 0.924 & \textbf{0.953} & 1.45 & \textbf{1.01} & 0.89 & \textbf{0.75} \\
\addlinespace
AFHQ-cat & Super-res.\ $4\times$ & DPS & 23.34 & \textbf{24.31} & 27.50 & \textbf{28.28} & \textbf{0.182} & 0.200 & 0.739 & \textbf{0.847} & 4.54 & \textbf{2.23} & 2.16 & \textbf{1.90} \\
 &  & $\beta$-Flow & 28.99 & \textbf{29.57} & 28.99 & \textbf{29.56} & \textbf{0.189} & 0.221 & 0.880 & \textbf{0.929} & 1.83 & \textbf{1.18} & 1.72 & \textbf{1.59} \\
 &  & D-Flow & 27.66 & \textbf{29.01} & 27.65 & \textbf{28.99} & \textbf{0.128} & 0.138 & 0.834 & \textbf{0.942} & 2.61 & \textbf{1.04} & 2.06 & \textbf{1.70} \\
 &  & RAM & 27.07 & 27.07 & 28.00 & \textbf{28.02} & \textbf{0.255} & 0.257 & 0.827 & \textbf{0.840} & 3.41 & \textbf{2.80} & 1.94 & \textbf{1.93} \\
 &  & RAM-FT & 29.46 & 29.46 & 29.46 & 29.46 & 0.219 & 0.219 & 0.890 & \textbf{0.900} & 1.66 & \textbf{1.53} & 1.64 & \textbf{1.63} \\
 &  & E2E & 29.29 & 29.29 & 29.30 & 29.30 & 0.194 & 0.194 & 0.892 & \textbf{0.902} & 1.64 & \textbf{1.44} & 1.66 & \textbf{1.65} \\
 &  & Ensemble & 29.88 & 29.88 & 29.87 & 29.87 & \textbf{0.200} & 0.201 & 0.901 & \textbf{0.925} & 1.53 & \textbf{1.18} & 1.57 & \textbf{1.54} \\
 &  & CFM & 27.27 & \textbf{29.20} & 27.29 & \textbf{29.20} & \textbf{0.092} & 0.121 & 0.831 & \textbf{0.962} & 2.49 & \textbf{0.83} & 2.14 & \textbf{1.67} \\
\bottomrule
\end{tabular}
\end{table*}

\begin{table*}[t]
\centering
\caption{As \cref{tab:results-mixture-full}, on FastMRI.}
\label{tab:results-mixture-full-mri}
\scriptsize
\begin{tabular}{lllrrrrrrrrrrrr}
\toprule
 & & & \multicolumn{2}{c}{Baseline PSNR$\uparrow$} & \multicolumn{2}{c}{Plug-in PSNR$\uparrow$} & \multicolumn{2}{c}{LPIPS$\downarrow$} & \multicolumn{2}{c}{$\pm2\sigma$ (0.954)} & \multicolumn{2}{c}{$\tilde z^2$ (1)} & \multicolumn{2}{c}{CRPS$\downarrow$} \\
\cmidrule(lr){4-5} \cmidrule(lr){6-7} \cmidrule(lr){8-9} \cmidrule(lr){10-11} \cmidrule(lr){12-13} \cmidrule(lr){14-15}
Dataset & Problem & Method & $N{=}1$ & $5$ & $N{=}1$ & $5$ & $N{=}1$ & $5$ & $N{=}1$ & $5$ & $N{=}1$ & $5$ & $N{=}1$ & $5$ \\
\midrule
FastMRI & Cartesian (44\%) & DPS & 39.67 & \textbf{40.78} & 41.70 & \textbf{42.38} & \textbf{0.014} & 0.016 & \textbf{0.956} & 0.977 & \textbf{0.95} & 0.73 & 0.45 & \textbf{0.42} \\
 &  & $\beta$-Flow & 40.84 & \textbf{41.79} & 41.19 & \textbf{41.99} & \textbf{0.011} & 0.014 & 0.929 & \textbf{0.968} & 1.20 & \textbf{0.83} & 0.48 & \textbf{0.44} \\
 &  & D-Flow & 39.69 & \textbf{39.99} & 41.37 & \textbf{42.04} & \textbf{0.010} & 0.015 & \textbf{0.933} & 0.979 & \textbf{1.14} & 0.72 & 0.48 & \textbf{0.44} \\
 &  & RAM & 32.73 & 32.73 & 32.83 & \textbf{32.84} & 0.111 & 0.111 & 0.602 & \textbf{0.609} & 11.29 & \textbf{10.80} & 1.37 & \textbf{1.36} \\
 &  & RAM-FT & 41.50 & 41.50 & 41.67 & 41.67 & 0.014 & 0.014 & 0.948 & \textbf{0.956} & \textbf{1.02} & 0.96 & 0.45 & 0.45 \\
 &  & E2E & 39.64 & 39.64 & 41.97 & \textbf{42.00} & 0.014 & 0.014 & \textbf{0.960} & 0.967 & \textbf{0.91} & 0.85 & 0.44 & \textbf{0.43} \\
 &  & Ensemble & 40.06 & 40.06 & 42.21 & \textbf{42.23} & 0.014 & 0.014 & \textbf{0.964} & 0.971 & \textbf{0.86} & 0.81 & 0.43 & \textbf{0.42} \\
 &  & CFM & 37.58 & \textbf{39.22} & 41.00 & \textbf{41.90} & \textbf{0.009} & 0.012 & \textbf{0.937} & 0.977 & \textbf{1.13} & 0.74 & 0.49 & \textbf{0.44} \\
\addlinespace
FastMRI & Radial (26\%) & DPS & 38.99 & \textbf{40.16} & 40.46 & \textbf{41.24} & \textbf{0.022} & 0.030 & \textbf{0.948} & 0.975 & \textbf{1.03} & 0.76 & 0.50 & \textbf{0.47} \\
 &  & $\beta$-Flow & 39.84 & \textbf{40.72} & 40.22 & \textbf{40.99} & \textbf{0.021} & 0.030 & 0.932 & \textbf{0.969} & 1.19 & \textbf{0.82} & 0.52 & \textbf{0.48} \\
 &  & D-Flow & 39.10 & \textbf{39.46} & 40.30 & \textbf{41.07} & \textbf{0.019} & 0.028 & 0.924 & \textbf{0.976} & \textbf{1.20} & 0.75 & 0.54 & \textbf{0.48} \\
 &  & RAM & 34.05 & 34.05 & 34.40 & 34.40 & 0.140 & 0.140 & 0.647 & \textbf{0.656} & 7.70 & \textbf{7.08} & 1.17 & \textbf{1.16} \\
 &  & RAM-FT & 40.97 & 40.97 & 41.08 & 41.08 & 0.031 & 0.031 & \textbf{0.954} & 0.962 & \textbf{0.97} & 0.90 & 0.48 & 0.48 \\
 &  & E2E & 39.72 & 39.72 & 41.07 & \textbf{41.09} & 0.030 & 0.030 & \textbf{0.958} & 0.965 & \textbf{0.92} & 0.87 & 0.48 & \textbf{0.47} \\
 &  & Ensemble & 40.12 & 40.12 & 41.24 & \textbf{41.26} & 0.030 & 0.030 & \textbf{0.961} & 0.969 & \textbf{0.89} & 0.83 & 0.47 & 0.47 \\
 &  & CFM & 37.69 & \textbf{39.29} & 39.87 & \textbf{40.90} & \textbf{0.013} & 0.024 & 0.929 & \textbf{0.977} & \textbf{1.18} & 0.74 & 0.55 & \textbf{0.49} \\
\addlinespace
FastMRI & Low-pass (20\%) & DPS & 37.02 & \textbf{38.51} & 37.18 & \textbf{38.65} & \textbf{0.029} & 0.055 & 0.929 & \textbf{0.968} & 1.22 & \textbf{0.82} & 0.62 & \textbf{0.55} \\
 &  & $\beta$-Flow & 37.88 & \textbf{38.77} & 37.91 & \textbf{38.78} & \textbf{0.037} & 0.058 & 0.931 & \textbf{0.962} & 1.19 & \textbf{0.88} & 0.59 & \textbf{0.55} \\
 &  & D-Flow & 37.20 & \textbf{38.16} & 37.60 & \textbf{38.73} & \textbf{0.033} & 0.058 & 0.917 & \textbf{0.969} & 1.32 & \textbf{0.81} & 0.62 & \textbf{0.55} \\
 &  & RAM & 35.89 & 35.89 & 36.03 & 36.03 & 0.116 & 0.116 & 0.865 & \textbf{0.875} & 1.87 & \textbf{1.76} & 0.73 & 0.73 \\
 &  & RAM-FT & 38.47 & 38.47 & 38.50 & 38.50 & 0.068 & 0.068 & 0.942 & \textbf{0.951} & 1.09 & \textbf{0.99} & 0.56 & 0.56 \\
 &  & E2E & 38.91 & 38.91 & 39.02 & 39.02 & 0.054 & 0.054 & 0.949 & \textbf{0.956} & \textbf{1.01} & 0.94 & 0.54 & 0.54 \\
 &  & Ensemble & 39.51 & 39.51 & 39.55 & \textbf{39.56} & 0.058 & 0.058 & \textbf{0.954} & 0.963 & \textbf{0.96} & 0.87 & 0.52 & 0.52 \\
 &  & CFM & 37.15 & \textbf{38.70} & 37.32 & \textbf{38.80} & \textbf{0.016} & 0.041 & 0.913 & \textbf{0.972} & 1.36 & \textbf{0.78} & 0.65 & \textbf{0.56} \\
\bottomrule
\end{tabular}
\end{table*}

\flushfloats
%\appendixbibliography

\end{document}